\documentclass{article}
\usepackage[T1]{fontenc}

\usepackage{microtype}
\usepackage{graphicx}
\usepackage{subcaption}
\usepackage{booktabs} 
\usepackage{multirow}
\usepackage{array}
\usepackage{enumitem}
\usepackage{tikz}
\usetikzlibrary{arrows.meta,positioning,calc}
\usepackage{pgfplots}
\pgfplotsset{compat=1.18}

\usepackage{hyperref}

\usepackage[preprint]{icml2026}

\usepackage{amsmath}
\usepackage{amssymb}
\usepackage{mathtools}
\usepackage{amsthm}

\usepackage[capitalize,noabbrev]{cleveref}

\theoremstyle{plain}
\newtheorem{theorem}{Theorem}[section]
\newtheorem{proposition}[theorem]{Proposition}
\newtheorem{lemma}[theorem]{Lemma}
\newtheorem{corollary}[theorem]{Corollary}
\theoremstyle{definition}
\newtheorem{definition}[theorem]{Definition}

\newtheorem{assumption}[theorem]{Assumption}
\theoremstyle{remark}
\newtheorem{remark}[theorem]{Remark}

\usepackage[textsize=tiny]{todonotes}

\newcommand{\R}{\mathbb{R}}
\newcommand{\T}{^{\top}}
\newcommand{\ip}[2]{\langle #1,#2\rangle}
\newcommand{\norm}[1]{\lVert #1\rVert}
\DeclareMathOperator{\tr}{tr}
\DeclareMathOperator{\rank}{rank}
\DeclareMathOperator{\diag}{diag}
\DeclareMathOperator{\im}{im}
\DeclareMathOperator{\rowsp}{row}
\DeclareMathOperator{\spn}{span}
\DeclareMathOperator{\supp}{supp}

\newcommand{\one}{\mathbf{1}}
\newcommand{\Zs}{\mathcal{Z}}           
\newcommand{\Vs}{\mathcal{V}}           
\newcommand{\Mf}{\mathcal{M}}           
\newcommand{\So}{\mathcal{S}_0}         
\newcommand{\Dn}{\mathcal{D}_n}         
\newcommand{\Pj}{\Pi}                   
\newcommand{\E}{\mathbb{E}}
\newcommand{\Gr}{\mathrm{Gr}}           
\newcommand{\Hom}{\mathrm{Hom}}
\newcommand{\zb}{Full GGCA}
\newcommand{\ggca}{GGCA}                

\newcommand{\family}[1]{GGCA\,V#1}          

\definecolor{cZB}{HTML}{2A78D6}
\definecolor{cXS}{HTML}{EB6834}
\definecolor{cGP}{HTML}{1BAF7A}
\definecolor{cGC}{HTML}{EDA100}
\definecolor{grid}{HTML}{E1E0D9}
\definecolor{inkmuted}{HTML}{52514E}

\tikzset{
  frz/.style={draw=black!60,fill=black!12,line width=0.4pt},   
  trn/.style={draw=cZB!80!black,fill=cZB!35,line width=0.4pt}, 
  task/.style={fill=#1!20,draw=#1!75!black,line width=0.6pt},  
  arr/.style={-{Stealth[length=1.8mm]},line width=0.6pt},
}
\newcommand{\thinplane}[4][]{%
  \path[#1] ($(0,0)!#3!(#2)+(D)$) -- ($(0,0)!#4!(#2)+(D)$)
         -- ($(0,0)!#4!(#2)-(D)$) -- ($(0,0)!#3!(#2)-(D)$) -- cycle;}
\newcommand{\gainmat}[2]{%
  \draw[black!60,fill=white,line width=0.4pt] (#1,#2) rectangle ++(0.9,0.9);
  \foreach \gi in {0,...,5}{\fill[cZB!45] ($(#1,#2)+(0.15*\gi,0.75-0.15*\gi)$) rectangle ++(0.15,0.15);}}

\icmltitlerunning{Planeswalkers: Grassmannian Learning for Parameter-Efficient Fine-Tuning}

\begin{document}

\twocolumn[
  \icmltitle{Planeswalkers: Grassmannian Learning for Parameter-Efficient Fine-Tuning}

  \icmlsetsymbol{equal}{*}

  \begin{icmlauthorlist}
    \icmlauthor{Pawel Olszowiec}{equal,comp}
    \icmlauthor{Michal Byra}{equal,comp,yyy}
    \icmlauthor{Grzegorz Gruszczynski}{comp} 
    \icmlauthor{Maciej Zelaszczyk}{comp} \\ 
    \icmlauthor{Michal Karpowicz}{comp}
    \icmlauthor{Neo Christopher Chung}{comp,zzz}
  \end{icmlauthorlist}

  \icmlaffiliation{comp}{Samsung AI Center, Warsaw, Poland}
  \icmlaffiliation{yyy}{IFTR, Polish Academy of Sciences, Warsaw, Poland}
  \icmlaffiliation{zzz}{University of Warsaw, Poland}

  \icmlcorrespondingauthor{Pawel Olszowiec}{p.olszowiec@samsung.com}

  \icmlkeywords{Parameter-efficient fine-tuning, Grassmannian, subspace reachability, LoRA, LoRA-FA, VeRA, low-rank adaptation, model editing}

  \vskip 0.3in
]

\printAffiliationsAndNotice{~}  

\begin{abstract}
Each task occupies its own region of weight space. A low-rank adapter searches for that region within a subspace of updates. 
A subspace fixed before training or a frozen output side can miss the region, while a freely learned output subspace (LoRA-FA) costs $nr$ numbers per layer. 
We formalize the question between these alternatives as a \emph{subspace reachability problem}: given a frozen output subspace, represented by a point on the Grassmannian, and a frozen input window, which updates can inexpensive
perturbations of the fixed subspace reach and at what cost?

We solve this problem for \emph{Grassmannian Gain-Core Adapters} (\ggca{}), $\Delta W=\diag(d)BMA$, obtained by perturbing a frozen factor with a diagonal-plus-low-rank operator. 
The $n$ gains move $\im(B)$ along an orbit of the Grassmannian that has dimension $n-1$ in generic position, while a core
$M$ chooses the map into the moved subspace. 
We characterize the reachable output factors, degrees of freedom, rank-one updates and the error outside the window that neither gains nor the core can remove. 
Our family of adapters contains VeRA and yields \family1--V4 and \zb{}. 
The parameter budget can be spent on a wide frozen window or on coupling within it. 
Across vision, language understanding, reasoning with models of up to 14B parameters and editing we investigate various trade-offs between different adapters. 
Those which move their output subspace and read a wide window are competitive with LoRA, while adapters with a narrow frozen window or a frozen output subspace perform worse.
\end{abstract}

\section{Introduction}
\label{sec:main-intro}

\begin{figure*}[!ht]
\centering
\begin{minipage}[b]{0.47\textwidth}\centering
\begin{tikzpicture}[x=0.86cm,y=0.76cm,font=\scriptsize,
  every node/.style={inner sep=1.5pt},
  resid/.style={densely dashed,line width=0.8pt,black!80}]
  \coordinate (W0) at (0,0);
  \coordinate (D) at (-0.13,0.2);
  \draw[task=cXS] plot[smooth cycle,tension=0.8] coordinates {(4.55,2.45) (4.95,3.15) (5.75,3.3) (6.2,2.85) (5.95,2.2) (5.15,2.0)};
  \draw[task=cGP] plot[smooth cycle,tension=0.8] coordinates {(1.8,3.4) (2.05,4.0) (2.75,4.1) (3.05,3.65) (2.75,3.1) (2.1,3.05)};
  \draw[task=cGC] plot[smooth cycle,tension=0.8] coordinates {(5.55,-0.75) (5.95,-0.35) (6.75,-0.4) (7.05,-0.95) (6.6,-1.4) (5.85,-1.3)};
  \node[cXS!70!black] at (5.75,3.6) {task 1};
  \node[cGP!70!black] at (3.7,4.05) {task 2};
  \node[cGC!60!black] at (6.45,-1.65) {task 3};
  \coordinate (Fend) at (7.4,1.31);
  \coordinate (T1) at (5.2,2.5);
  \coordinate (T2) at (2.4,3.6);
  \coordinate (T3) at (6.3,-0.9);
  \thinplane[fill=cGP!14,draw=cGP!70!black,densely dashed,line width=0.5pt]{T2}{-0.08}{1.16}
  \thinplane[fill=black!20,draw=black!60,line width=0.5pt,opacity=0.9]{Fend}{-0.1}{1}
  \thinplane[fill=cZB!20,draw=cZB!80!black,line width=0.5pt,opacity=0.9]{T1}{-0.08}{1.18}
  \thinplane[fill=cZB!20,draw=cZB!80!black,line width=0.5pt,opacity=0.9]{T3}{-0.08}{1.12}
  \node[cGP!55!black,rotate=53,font=\tiny] at ($(W0)!0.62!(T2)$) {fully moving: LoRA-FA};
  \node[black!80,rotate=8.9,font=\tiny] at ($(W0)!0.53!(Fend)$) {fixed: LoRA-FB, LoRA-XS};
  \node[cZB!70!black,rotate=-7.2,font=\tiny] at ($(W0)!0.6!(T3)$) {moved by $n$ gains: \ggca{}};
  \coordinate (P1) at ($(W0)!(T1)!(Fend)$);
  \draw[resid] (T1) -- (P1);
  \node[anchor=west,black!80] at (5.5,1.62) {residual};
  \draw[{Stealth[length=1.8mm]}-{Stealth[length=1.8mm]},cZB!85!black,line width=0.8pt] (-13:2.3) arc[start angle=-13,end angle=29,radius=2.3];
  \node[cZB!85!black,anchor=east] at (25:2.3) {gains $d$};
  \fill (T1) circle (1.6pt) node[above left=0pt] {$T$};
  \fill[black!65] (P1) circle (1.4pt) node[below right=0pt,black!80] {$\Pj_{\So}T$};
  \fill (W0) circle (1.6pt) node[below left=0pt] {$W_0$};
  \node[anchor=north west,font=\small\bfseries] at (-0.6,4.35) {(a)};
\end{tikzpicture}
\end{minipage}\hfill
\begin{minipage}[b]{0.51\textwidth}\centering
\begin{tikzpicture}[font=\scriptsize,x={(1cm,0cm)},y={(0.42cm,0.3cm)},z={(0cm,0.82cm)},
  every node/.style={inner sep=1.5pt}]
  \def\cc{0.574}\def\ss{0.819}
  \fill[black!14,draw=black!55,line width=0.5pt] (-1.1,-1.2,0) -- (3.9,-1.2,0) -- (3.9,1.8,0) -- (-1.1,1.8,0) -- cycle;
  \fill[cZB!16,draw=cZB!80!black,line width=0.5pt,opacity=0.9] (-1.1,0,0) -- (3.9,0,0) -- (3.9,{1.9*\cc},{1.9*\ss}) -- (-1.1,{1.9*\cc},{1.9*\ss}) -- cycle;
  \foreach \xx in {-0.1,0.9,1.9,2.9}{\draw[cZB!40,line width=0.3pt] (\xx,0,0) -- (\xx,{1.9*\cc},{1.9*\ss});}
  \foreach \yy in {0.5,1.0,1.5}{\draw[cZB!40,line width=0.3pt] (-1.1,{\yy*\cc},{\yy*\ss}) -- (3.9,{\yy*\cc},{\yy*\ss});}
  \draw[cZB!60!black,line width=1.1pt,densely dotted] (0,0,0) -- (3.8,{1.14*\cc},{1.14*\ss});
  \node[cZB!60!black,anchor=north east] at (2.55,{0.42*\cc},{0.42*\ss}) {VeRA: $r$ dims};
  \coordinate (T) at (2.6,{1.25*\cc},{1.25*\ss});
  \begin{scope}[shift={(T)},x={(1cm,0cm)},y={(0cm,1cm)}]
    \draw[task=cXS,opacity=0.85] plot[smooth cycle,tension=0.8] coordinates {(-0.5,0.05) (-0.28,0.33) (0.22,0.38) (0.55,0.12) (0.36,-0.24) (-0.22,-0.24)};
  \end{scope}
  \coordinate (PT) at (2.6,{1.25*\cc},0);
  \draw[densely dashed,line width=0.7pt,black!75] (T) -- (PT);
  \fill[black!60] (PT) circle (1.3pt) node[anchor=west,black!75] {$\Pj_{\So}T$};
  \draw[arr,cZB!85!black,line width=0.9pt] (0,0,0) -- (T);
  \fill (T) circle (1.6pt) node[above=1pt] {$T$};
  \node[cZB!85!black,anchor=south east,align=right] at (1.4,{0.95*\cc},{0.95*\ss}) {core $M$: what\\(map, $r^2$ dims)};
  \draw[arr,cZB!85!black,line width=0.9pt] (4.0,1.8,0) to[bend right=35] (4.0,{1.9*\cc},{1.9*\ss});
  \node[cZB!85!black,anchor=west,align=left] at (4.15,1.6,0.75) {gains $d$:\\where\\($n{-}1$ dims)};
  \fill (0,0,0) circle (1.6pt) node[below left=0pt] {$W_0$};
  \node[black!65,anchor=north west] at (-1.1,-1.2,0) {$\So=\{BMA\}$: fixed};
  \node[cZB!85!black,anchor=south west] at (-1.1,{1.9*\cc},{1.9*\ss}) {$Z\So=\{ZBMA:M\}$: moved};
  \node[anchor=south west,font=\small\bfseries] at (-1.6,{1.9*\cc},{2.35*\ss}) {(b)};
\end{tikzpicture}
\end{minipage}
\caption{Why each task requires learning a suitable subspace (a), the roles of the gains and core (b). 
\emph{(a)} Weight space around $W_0$. 
Each thin plane represents a subspace of updates and each shaded region represents weights that are around best weight for a task~\cite{gueta2023knowledge}. 
A subspace fixed before training (in grey), e.g. $\{BX\}$ for LoRA-FB and $\So=\{BMA\}$ for LoRA-XS and FFC misses the regions. 
LoRA-FA (green) can write into any output subspace using $nr$ numbers. 
In \ggca{} (blue), gains $d$ move the frozen subspace along its $(n-1)$-dimensional orbit (\cref{lem:orbitdim,prop:moving}). 
\emph{(b)} The gains $d$ determine \emph{where} the update writes: for an invertible core, the reached subspace is $Z\im(B)$ (\cref{lem:CB,prop:image}). 
The core determines \emph{what} is written: a point in the linear $r^2$-dimensional subspace $Z\So$ (\cref{prop:moving}). 
Within this subspace, VeRA's diagonal core reaches $r$ dimensions, while \family1--V4 reach $r+P$, $r+K$, $2r$ and $3r-1$ dimensions, respectively (\cref{prop:ext-structure}).}
\label{fig:fixed-subspace}
\end{figure*}
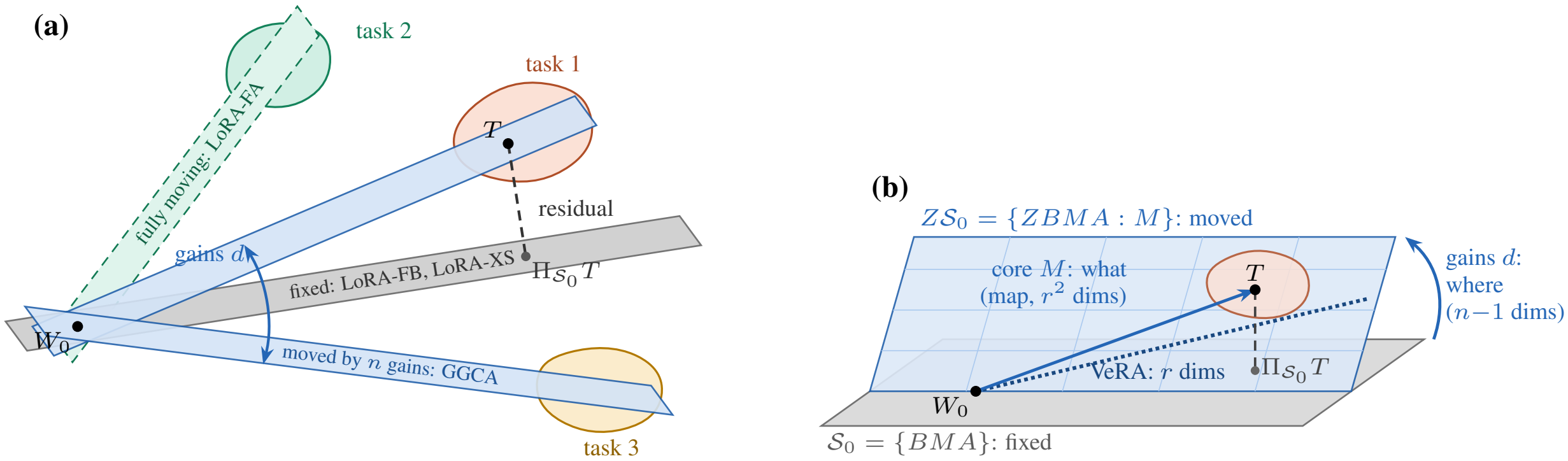

\paragraph{A task is a region in weight space.}
LoRA~\cite{hu2022lora} trains a rank-$r$ update $BA$ of
$W\in\R^{n\times m}$. Methods that freeze parts of the update train far fewer
numbers~\cite{zhang2023lorafa,zhu2024asymmetry,kopiczko2024vera,balazy2025loraxs,koohpayegani2024nola,renduchintala2024tiedlora,li2024vblora,albert2025randlora}.
Fully fine-tuned models for a task lie in a region of weight space around the pretrained $W_0$, with different tasks occupying different regions~\cite{gueta2023knowledge,ilharco2023task}. 
An adapter searches for such a region within the set of updates it can reach. 
If this set is a linear subspace fixed before training, its best update is the projection of the target $T$ (but not necessarily orthogonal projection), leaving a residual (\cref{fig:fixed-subspace}a). 
A random subspace~\cite{li2018intrinsic,aghajanyan-etal-2021-intrinsic,larsen2022degrees}:
e.g. the frozen-factor core (FFC), $\So=\{BMA\}$ with random orthonormal factors $B$ and $A$, has a projector $X\mapsto BB\T XA\T A$, with $\E[BB\T]=\tfrac rnI$ and
$\E[A\T A]=\tfrac rmI$. 
It therefore retains, on average, only $r^2/(nm)$ part 
of $\norm{T}_F^2$ for an unrelated target. A good subspace exists for each task, but it differs from one task to another, so it must be found cheaply during training.

\paragraph{Subspaces are points of Grassmannians.~\cite{edelman1998geometry,absil2008optimization}}
The image $\im(\Delta W)$, where a rank-$r$ update writes, is a point of $\Gr(r,n)$. 
Its row space, the input window it reads, is a point of $\Gr(r,m)$. 
Adapters differ in: which point they learn and at what cost (\cref{sec:main-background}). 
LoRA-FA~\cite{zhang2023lorafa} trains $F$ in $\Delta W=FA$~\cite{hao2024flora,tian2024hydralora} and can place its output subspace anywhere in the $r(n-r)$-dimensional $\Gr(r,n)$. 
However it has to train $nr$ numbers, so its frozen window is very narrow at small parameter budgets. 
LoRA-FB~\cite{zhu2024asymmetry} and LoRA-XS~\cite{balazy2025loraxs} fix the output subspace, while VeRA~\cite{kopiczko2024vera} rescales it with $n$ gains~\cite{albert2025randlora}. 
This leads to the \emph{subspace reachability problem}, which to our knowledge has not been posed explicitly: for a frozen output subspace $\im(B)$ and window $\rowsp(A)$, which updates can inexpensive \emph{perturbations} of this fixed subspace reach and at what cost? 
The answer separates the error outside the window from the error the output side cannot reach.

\paragraph{Grassmannian Gain-Core Adapters.}
Perturbing $B$ with the cheapest operator that can move its column space
(\cref{sec:main-method}) gives
\begin{equation}
  \boxed{\Delta W=ZBMA,\qquad Z=\diag(d),}
  \label{eq:zbitka}
\end{equation}
where $A\in\R^{r\times m}$ and $B\in\R^{n\times r}$ are frozen and shared, and the \emph{gains} $d\in\R^n$ and \emph{core} $M\in\R^{r\times r}$ (full or structured) are trained. 
The gains decide \emph{where} the update writes by moving
$\im(B)$ to $Z\im(B)$, while the core decides \emph{what} it writes (\cref{fig:fixed-subspace}b). 
We call these \emph{Grassmannian Gain-Core Adapters} (\ggca{}). 
We will call learning the movement of a point on a Grassmannian
through inexpensive perturbations as \emph{Grassmannian learning}, a term also used for learning on Grassmann
manifolds~\cite{zhang2018grassmannian,hamm2008grassmann,huang2018grassmann}.

\paragraph{Contributions.}
\begin{itemize}[leftmargin=1.2em,itemsep=0pt,topsep=2pt,parsep=0pt]
  \item \emph{A formalisation} of subspace reachability, which \ggca{} splits
  into where the update writes (gains) and what it writes (core).
  \item \emph{A solution} describing the reachable output factors, an exact
  split of the degrees of freedom into $n-1$ directions of subspace motion and
  the map dimension, the span, rank-one reach, and the error outside the
  window.
  \item \emph{New adapters} \family1--V4 and \zb{} sitting between VeRA and LoRA-FA. Expressed as orbits of one frozen   subspace together with FFC, LoRA-XS, VeRA, LoRA-FA and LoRA.
  \item \emph{One family across scales,} tested at matched budgets on a vision transformer, small and large language models (up to 14B) and single-fact knowledge editing. Suitable for on-device deployment with low storage costs due to factors $B$, $A$ shared across layers and kept as single seed number.
  \item \emph{A theoretical analysis of when LoRA-FA, VeRA and \ggca{} succeed or fail.} 
  A budget can buy a wide window or coupling inside it. 
  A narrow frozen window or frozen output subspace sets an error floor that training cannot remove (\cref{sec:main-when}).
\end{itemize}

\section{Subspaces of Updates and the Grassmannian}\label{sec:main-background}
\paragraph{Subspaces as points.}
At first let us recall theoretical basics behind Grassmannians. 
Near a subspace $V$, every subspace that meets $V^\perp$ only at $0$ is the
graph of a unique linear map $V\to V^\perp$
(\cref{lem:chart})~\cite{absil2008optimization,lee2012smooth}. The velocities
of moving subspaces form group of linear homomorphisms $\Hom(V,V^\perp)$, which has dimension $r(n-r)$ for
$V\in\Gr(r,n)$. Only the part of a change of basis that leaves $V$ moves the
subspace (\cref{def:velocity,lem:grass}). The dimension of a family of
subspaces is the largest rank of the map from parameters to subspace velocities
(\cref{rem:famdim}). It counts the directions of motion provided by the
trainable numbers.

\paragraph{Which subspaces are moved by which adapters.}
Suppose $B$ and $A$ are frozen and orthonormal. 
FFC, LoRA-XS and LoRA-SB~\cite{ponkshe2024lorasb} train only an $r\times r$
core~\cite{lingam2024svft,han2023svdiff,wu2024moslora}. 
Both subspaces ($\im(B)$ and $\rowsp(A)$) are therefore fixed, and their updates remain in the linear subspace $\So$, onto which their first gradient step already projects (\cref{prop:first}). 
LoRA-FB trains $A$ but always writes into $\im(B)$. 
On the other side, LoRA-FA moves its output subspace freely while keeping a fixed input window~\cite{hayou2024loraplus,hayou2024impact}, whereas LoRA moves both $\im(B)$ and $\rowsp(A)$.
VeRA's gains move the output subspace~\cite{liu2022ia3,lian2022scaling}, but its diagonal core ties each frozen input direction $A_{j:}$ to the $j$-th column of $B$. 
All aforementioned are orbits of $\So$ under different groups (\cref{prop:orbits}): $\Dn\cdot\So$ (gains) gives \zb{}, $\R^{n\times n}\cdot\So$ gives LoRA-FA, $\R^{n\times n}\cdot\So\cdot\R^{m\times m}$ gives LoRA, and gains on diagonal cores give VeRA. 
Furthermore we show that \zb{} is the smallest set of adapters containing $\So$ that is closed under per-neuron rescaling, the cheapest way to let the FFC subspace move (\cref{fig:p-orbits}).

\section{Fixed Subspace Perturbation: \ggca{} origin}
\label{sec:main-method}

\paragraph{The perturbation operator.}
Instead of training $B$ factor, which requires $nr$ numbers, we apply an inexpensive trainable operator $C$~\cite{qiu2023oft} to $B$ and $A$, both frozen and isometric, i.e. $B\T B=I_r$, $AA\T=I_r$. 
The operator $C$ is diagonal times the identity plus a rank-$r$ term perturbation with factors in $\im(B)$ (see also \cref{app:zbitka_origin}):
\begin{equation}
  C=Z\big(I_n+BKB\T\big),\qquad Z=\diag(d),\quad K\in\R^{r\times r}.
  \label{eq:operator-main}
\end{equation}
Then, with $M=I_r+K$, the update is: 
$\Delta W = CBA=Z\big(I_n+BKB\T\big)BA = ZB(I_r+K)A = ZBMA$ . 
This gives \eqref{eq:zbitka}, and we train $M$ directly (\cref{lem:CB}). 
Since $I_n+BKB\T$ maps $\im(B)$ into itself, only $Z$ moves $\im(B)$.

\paragraph{The GGCA family.}
Let $A\in\R^{w\times m}$, where $w$ is the window width, and let $\Mf\subseteq\R^{r\times w}$ be a linear core space. 
A member $\{\diag(d)BMA:d\in\R^n,M\in\Mf\}$ trains $n+\dim\Mf$ numbers (\cref{def:family}). 
The FFC uses constant gains $d=\one$, while VeRA uses a diagonal core and \zb{} uses a full dense core. 
We also study the cores $\diag(\lambda)+S$ in \cref{def:family_members} (lying between VeRA and \zb{}): \family1 ties off-diagonal entries into $P$ groups, using the tying of Uni-LoRA~\cite{unilora,renduchintala2024tiedlora}; 
\family2 learns $K$ entries on a fixed support, as in LoRI~\cite{zhang2025lori,lingam2024svft}; 
\family3 adds $c_0q\T$ with fixed $c_0$; 
and \family4 adds $cq\T$, forming a union of \family3 members (\cref{tab:members}).

\paragraph{Cost and assumptions.}
A forward pass $\Delta Wx=d\odot(B(M(Ax)))$ has computational complexity $O(mr+r^2+nr)$ (\cref{fig:diagram}), while the backward pass stores only $z_t=Ax_t$ (\cref{prop:grad}). 
The frozen factors are regenerated from a seed~\cite{mangrulkar2022peft,sheng2024slora} and the initialization $d=\one$, $M=0$ gives $\Delta W=0$. 
The analysis assumes orthonormal factors $B$ in generic position, i.e among diagonal matrices, only multiples of $I$ map vector space $\im(B)$ into itself (Assumption~\ref{ass:G}), which holds with probability one for orthonormalized Gaussian factors
(\cref{lem:generic})~\cite{mezzadri2007random}.

\begin{table}[t]
\caption{Comparison of adapters for one $n\times m$ layer with a frozen window $A$. 
 $P$ is the number of tied off-diagonal groups in \family1, and $K$ is the number of learned sparse entries in \family2. 
 Parameter counts include trainable parameters and exclude the frozen factors. 
 Map dimensions are given for generic full-rank cores (see \cref{prop:ext-structure}). 
 The ``Rank-one reach'' column lists the input directions (inside the window $\rowsp(A)$) i.e. $v\in\rowsp(A)$ for which every $uv\T$, with $u\in\R^n$, is reachable (\cref{prop:ext-rankone}). $^\dagger$: depends on the tie structure (\family1) or on the support (\family2).
 A VeRA rank-one update along any other direction changes a single neuron (\cref{prop:vera-rankone}). 
 }
\label{tab:members}
\centering
\small
\setlength{\tabcolsep}{3pt}
\begin{tabular}{@{}lllll@{}}
\toprule
Method & Core & Trained & \begin{tabular}[b]{@{}l@{}}Rank-one\\reach\end{tabular} & \begin{tabular}[b]{@{}l@{}}Map\\dim.\end{tabular} \\
\midrule
LoRA-FA & $F$ free & $nr$ & all $v$ & $r^2$ \\
VeRA & diagonal & $n+r$ & $r$ atoms $A_{j:}$ & $r$ \\
\family1 & tied ($P$) & $n+r+P$ & varies$^\dagger$ & $r+P$ \\
\family2 & sparse ($K$) & $n+r+K$ & varies$^\dagger$ & $r+K$ \\
\family3 & $c_0q\T$ & $n+2r$ & all $v$ & $2r$ \\
\family4 & $cq\T$ & $n+3r$ & all $v$ & $3r-1$ \\
\zb{} & full $M$ & $n+r^2$ & all $v$ & $r^2$ \\
\bottomrule
\end{tabular}
\end{table}


\begin{table*}[!ht]
\caption{GLUE validation results for RoBERTa models. 
Ranks are chosen with reference to the trainable budget of \zb{} ($r{=}32$ on base and $r{=}16$ on large, excluding the classifier head). 
``\# Params'' is the exact number of trainable adapter parameters. 
Rows below the second rule of each block are members of the \ggca{} family: VeRA is a prior work and \family1--V4 and \zb{} are ours.
We report Matthews correlation for CoLA, Pearson correlation for STS-B and accuracy for the other tasks.
Bold marks the best result per model among the ranked rows and underlining marks the second best.
LoRA ($r{=}8$) is a standard reference with far more parameters and is not ranked.}
\label{tab:main-glue}
\centering
\small
\resizebox{0.95\textwidth}{!}{%
\begin{tabular}{lllcccccccc}
\toprule
Model & Method & Rank & \# Params & CoLA & SST-2 & MRPC & STS-B & QNLI & RTE & Avg. \\
\midrule
\multirow{12}{*}{\rotatebox[origin=c]{90}{RoBERTa-Base}}
& LoRA ($r{=}8$) & $r{=}8$ & 295K & 61.12 & 94.04 & 88.24 & 90.56 & 92.88 & 74.37 & 83.53 \\
\cmidrule(lr){2-11}
 & LoRA & $r{=}1$ & 37K & \textbf{62.16} & 93.58 & 87.75 & 90.20 & \textbf{92.37} & \underline{75.09} & \textbf{83.52} \\
 & LoRA-FA & $r{=}2$ & 37K & 59.32 & 93.46 & 87.75 & 90.75 & 91.40 & \textbf{76.90} & \underline{83.26} \\
 & LoRA-FB & $r{=}2$ & 37K & 52.65 & 92.55 & 85.54 & 88.83 & 89.40 & 68.23 & 79.53 \\
 & LoRA-XS & $r{=}42$ & 42K & 55.53 & 92.66 & 87.01 & 90.20 & 89.11 & 74.01 & 81.42 \\
 \cmidrule(lr){2-11}
 & VeRA & $r{=}1024$ & 43K & 58.55 & 93.46 & 86.03 & \textbf{90.89} & \underline{92.00} & 74.01 & 82.49 \\
 & \family1 & $r{=}512$ & 43K & 59.56 & 93.58 & \textbf{88.73} & 90.55 & 91.76 & 73.29 & 82.91 \\
 & \family2 & $r{=}512$ & 43K & \underline{60.41} & \underline{93.69} & \underline{87.99} & 90.73 & 91.58 & 71.84 & 82.71 \\
 & \family3 & $r{=}512$ & 43K & 60.34 & \textbf{94.15} & 86.76 & 90.70 & 91.76 & 74.01 & 82.95 \\
 & \family4 & $r{=}512$ & 55K & 60.07 & 93.58 & \underline{87.99} & \underline{90.76} & 91.56 & \underline{75.09} & 83.17 \\
 & \zb{}  & $r{=}32$ & 43K & 60.32 & 93.35 & 86.03 & \textbf{90.89} & 90.94 & 74.01 & 82.59 \\
\midrule
\multirow{12}{*}{\rotatebox[origin=c]{90}{RoBERTa-Large}}
& LoRA ($r{=}8$) & $r{=}8$ & 786K & 66.78 & 95.30 & 87.99 & 91.84 & 94.49 & 86.28 & 87.11 \\
\cmidrule(lr){2-11}
 & LoRA & $r{=}1$ & 98K & 65.05 & 95.41 & 88.48 & 91.79 & 94.31 & \underline{85.56} & 86.77 \\
 & LoRA-FA & $r{=}2$ & 98K & 65.49 & \textbf{96.10} & 88.73 & \textbf{92.07} & 94.31 & \textbf{85.92} & 87.10 \\
 & LoRA-FB & $r{=}2$ & 98K & 58.47 & 94.50 & 86.27 & 91.37 & 92.59 & 75.81 & 83.17 \\
 & LoRA-XS & $r{=}36$ & 62K & 59.41 & \underline{95.99} & 85.29 & 91.05 & 92.71 & 78.34 & 83.80 \\
 \cmidrule(lr){2-11}
 & VeRA & $r{=}256$ & 61K & 66.52 & 95.87 & \textbf{89.46} & 91.62 & 94.05 & 85.20 & \underline{87.12} \\
 & \family1 & $r{=}128$ & 61K & \underline{66.71} & 95.76 & \underline{89.22} & 91.57 & \textbf{94.55} & 83.75 & 86.93 \\
 & \family2 & $r{=}128$ & 61K & 63.32 & 95.87 & 88.24 & 91.36 & 94.31 & 80.87 & 85.66 \\
 & \family3 & $r{=}128$ & 61K & 66.52 & 94.95 & \textbf{89.46} & 91.53 & 94.12 & 82.67 & 86.54 \\
 & \family4 & $r{=}128$ & 68K & \textbf{67.49} & 95.64 & 87.99 & \underline{91.96} & \underline{94.40} & \underline{85.56} & \textbf{87.17} \\
 & \zb{}  & $r{=}16$ & 61K & 65.11 & 95.41 & 87.50 & 91.63 & 94.03 & 84.48 & 86.36 \\
\bottomrule
\end{tabular}%
}
\end{table*}

\begin{table*}[!ht]
\caption{Single-fact knowledge editing on CounterFact, with $19{,}696$ edits. 
Metrics: $ES$ denotes edit success, $PS$ paraphrase success, $NS$ neighbourhood score and $S$ the harmonic mean of the three - higher is better. 
For each method, we report the full run of the setting with the highest $S$ among those with $\mathrm{ES}\ge0.95$, selected on a separate $394$-edit split. 
``\# Params'' is the number of trained numbers in the edited matrix: for Qwen2.5-0.5B \texttt{layers.11.mlp.down\_proj} ($4864\to896$) and for GPT-2 XL \texttt{h.17.mlp.c\_proj} ($6400\to1600$). 
The lower block lists members of the \ggca{} family: VeRA is a prior work and \family1--V4 and \zb{} are ours.
Bold marks the best $S$ and underlining marks the second best. 
On Qwen2.5-0.5B, VeRA and LoRA-FA tie at three decimal places.}
\label{tab:main-counterfact}
\centering
\small
\setlength{\tabcolsep}{4pt}
\begin{tabular}{llrccccllrcccc}
\toprule
& \multicolumn{6}{c}{Qwen2.5-0.5B} && \multicolumn{6}{c}{GPT-2 XL} \\
\cmidrule(lr){2-7}\cmidrule(lr){9-14}
Method & Rank & \# Params & ES & PS & NS & S && Rank & \# Params & ES & PS & NS & S \\
\midrule
LoRA & $r{=}1$ & 5{,}760 & 1.000 & 0.773 & 0.331 & 0.565 &  & $r{=}1$ & 8{,}000 & 1.000 & 0.928 & 0.272 & 0.521 \\
LoRA-FA & $r{=}8$ & 7{,}168 & 0.992 & 0.624 & 0.548 & \textbf{0.676} &  & $r{=}64$ & 102{,}400 & 0.979 & 0.706 & 0.627 & \textbf{0.744} \\
LoRA-FB & $r{=}8$ & 38{,}912 & 1.000 & 0.659 & 0.508 & 0.669 &  & $r{=}8$ & 51{,}200 & 0.957 & 0.727 & 0.573 & 0.720 \\
LoRA-XS & $r{=}16$ & 256 & 0.990 & 0.609 & 0.554 & 0.673 &  & $r{=}16$ & 256 & 0.993 & 0.741 & 0.507 & 0.693 \\

\midrule
VeRA & $r{=}16$ & 912 & 0.990 & 0.645 & 0.534 & \textbf{0.676} &  & $r{=}256$ & 1{,}856 & 1.000 & 0.841 & 0.527 & \underline{0.734} \\
\family1 & $r{=}16$ & 928 & 0.999 & 0.719 & 0.457 & 0.655 &  & $r{=}16$ & 1{,}632 & 0.945 & 0.695 & 0.602 & 0.721 \\
\family2 & $r{=}16$ & 928 & 0.999 & 0.716 & 0.468 & 0.661 &  & $r{=}16$ & 1{,}632 & 0.954 & 0.745 & 0.541 & 0.708 \\
\family3 & $r{=}2$ & 900 & 0.991 & 0.792 & 0.421 & 0.645 &  & $r{=}16$ & 1{,}632 & 0.993 & 0.777 & 0.502 & 0.700 \\
\family4 & $r{=}2$ & 902 & 0.994 & 0.833 & 0.356 & 0.598 &  & $r{=}16$ & 1{,}648 & 1.000 & 0.887 & 0.309 & 0.559 \\
\zb{}  & $r{=}2$ & 900 & 0.987 & 0.790 & 0.426 & 0.648 &  & $r{=}16$ & 1{,}856 & 1.000 & 0.856 & 0.444 & 0.678 \\
\bottomrule
\end{tabular}
\end{table*}
\begin{table}[!htb]
\caption{Mathematical reasoning: test accuracy (\%) on GSM8K and MATH after fine-tuning on MetaMathQA. 
``\# Params'' range from $0.75$ to $2$ times the budget. Rows below the second rule of each block are members of the \ggca{} family: VeRA is a prior work and \family1--V4 and \zb{} are ours. 
The learning rate is selected on a $500$-example held-out set, after which the model is retrained once on the
full training set. 
Bold marks the best result per model among the ranked rows and underlining marks the second best.
LoRA ($r{=}8$) is an unranked reference.}
\label{tab:main-math}
\centering
\small
\setlength{\tabcolsep}{4pt}
\resizebox{\columnwidth}{!}{%
\begin{tabular}{lllrcc}
\toprule
Model & Method & Rank & \# Params & GSM8K & MATH \\
\midrule
\multirow{12}{*}{\rotatebox[origin=c]{90}{Qwen2.5-0.5B}}
& LoRA ($r{=}8$) & $r{=}8$ & 1.1M & 48.45 & 19.24 \\
\cmidrule(lr){2-6}
 & LoRA & $r{=}1$ & 135K & 45.94 & 18.62 \\
 & LoRA-FA & $r{=}3$ & 147K & 45.94 & \textbf{19.96} \\
 & LoRA-FB & $r{=}2$ & 172K & 45.26 & 18.96 \\
 & LoRA-XS & $r{=}39$ & 146K & \underline{46.17} & 19.22 \\
 \cmidrule(lr){2-6}
 & VeRA & $r{=}1024$ & 147K & \textbf{46.40} & 18.96 \\
 & \family2 & $r{=}512$ & 147K & 43.52 & \underline{19.54} \\
 & \family3 & $r{=}512$ & 147K & 45.72 & 19.32 \\
 & \family4 & $r{=}512$ & 197K & 45.72 & 19.14 \\
 & \zb{}  & $r{=}32$ & 147K & 44.73 & 18.80 \\
\midrule
\multirow{12}{*}{\rotatebox[origin=c]{90}{Qwen2.5-3B}}
& LoRA ($r{=}8$) & $r{=}8$ & 3.7M & 78.17 & 38.66 \\
\cmidrule(lr){2-6}
 & LoRA & $r{=}1$ & 461K & 77.71 & \textbf{38.70} \\
 & LoRA-FA & $r{=}2$ & 332K & 77.18 & 37.76 \\
 & LoRA-FB & $r{=}1$ & 295K & 78.39 & \underline{38.64} \\
 & LoRA-XS & $r{=}47$ & 318K & 78.17 & 38.18 \\
 \cmidrule(lr){2-6}
 & VeRA & $r{=}1024$ & 313K & \underline{78.62} & 38.00 \\
 & \family2 & $r{=}512$ & 313K & \textbf{79.23} & 37.60 \\
 & \family3 & $r{=}512$ & 313K & 77.94 & 38.30 \\
 & \zb{}  & $r{=}32$ & 313K & 78.54 & 38.30 \\
 \midrule
\multirow{12}{*}{\rotatebox[origin=c]{90}{Gemma-2B}}
& LoRA ($r{=}8$) & $r{=}8$ & 1.8M & 45.41 & 14.62 \\
\cmidrule(lr){2-6}
 & LoRA & $r{=}2$ & 461K & 40.03 & 13.14 \\
 & LoRA-FA & $r{=}4$ & 332K & 37.68 & 12.72 \\
 & LoRA-FB & $r{=}4$ & 590K & 35.03 & 12.06 \\
 & LoRA-XS & $r{=}68$ & 333K & 39.42 & 12.20 \\
 \cmidrule(lr){2-6}
 & VeRA & $r{=}3456$ & 332K & \underline{42.00} & 13.02 \\
 & \family1 & $r{=}1728$ & 332K & \textbf{43.59} & 13.58 \\
 & \family2 & $r{=}1728$ & 332K & 41.77 & \textbf{14.14} \\
 & \family4 & $r{=}1152$ & 332K & 40.18 & \underline{13.80} \\
 & \zb{}  & $r{=}59$ & 334K & 41.17 & 13.48 \\
\midrule
\multirow{12}{*}{\rotatebox[origin=c]{90}{Mistral-7B-v0.1}}
& LoRA ($r{=}8$) & $r{=}8$ & 6.8M & 68.54 & 18.04 \\
\cmidrule(lr){2-6}
 & LoRA & $r{=}2$ & 1.7M & 65.13 & \textbf{16.82} \\
 & LoRA-FA & $r{=}4$ & 1.3M & 62.70 & 14.80 \\
 & LoRA-FB & $r{=}4$ & 2.1M & 55.72 & 14.76 \\
 & LoRA-XS & $r{=}101$ & 1.3M & 62.09 & 13.68 \\
 \cmidrule(lr){2-6}
 & VeRA & $r{=}7680$ & 1.3M & \textbf{66.03} & 15.90 \\
 & \family2 & $r{=}3840$ & 1.3M & 65.20 & 15.76 \\
 & \family4 & $r{=}2560$ & 1.3M & \underline{65.58} & 16.26 \\
 & \zb{}  & $r{=}88$ & 1.3M & 65.35 & \underline{16.60} \\
\bottomrule
\end{tabular}%
}
\end{table}

\begin{table*}[!ht]
\caption{Commonsense reasoning: accuracy (\%) on eight benchmarks. 
``\# Params'' is the number of trainable parameters.
Rows below the second rule of each block are members of the \ggca{} family:
VeRA is a prior work and \family1--V4 and \zb{} are ours. For Qwen2.5-3B, ranks are chosen with reference to the budget of \zb{} with $r{=}32$. 
LoRA with $r{=}1$ is $1.5$ times larger. 
The learning rate is selected on a $1$K development split after training on $14$K examples. 
The model is retrained once on Commonsense170K and $3$ epochs. 
Bold marks the best result per model and underlining marks the second best.
LoRA ($r{=}8$) is an unranked reference.
}
\label{tab:main-commonsense}
\centering
\small
\resizebox{0.95\textwidth}{!}{%
\begin{tabular}{lllrccccccccc}
\toprule
Model & Method & Rank & \# Params & BoolQ & PIQA & SIQA & HS & WG & ARC-e & ARC-c & OBQA & Avg. \\
\midrule
\multirow{12}{*}{\rotatebox[origin=c]{90}{Qwen2.5-3B}}
& LoRA ($r{=}8$) & $r{=}8$ & 3.7M & 70.83 & 83.90 & 70.06 & 87.89 & 75.69 & 74.41 & 68.43 & 67.00 & 74.78 \\
\cmidrule(lr){2-13}
 & LoRA & $r{=}1$ & 461K & 72.17 & 80.58 & \textbf{76.05} & \underline{84.89} & 68.90 & \textbf{86.07} & \textbf{77.99} & 74.00 & \textbf{77.58} \\
 & LoRA-FA & $r{=}2$ & 332K & 72.57 & 75.30 & 70.01 & 76.43 & 68.27 & 71.55 & 63.48 & 61.00 & 69.83 \\
 & LoRA-XS & $r{=}47$ & 318K & \textbf{74.19} & \underline{82.21} & 49.54 & 76.58 & 68.43 & 62.42 & 53.50 & 65.00 & 66.48 \\
 & LoRA-FB & $r{=}1$ & 295K & \underline{72.75} & 76.66 & 68.73 & 74.68 & 60.22 & 48.78 & 41.98 & 35.20 & 59.87 \\
 \cmidrule(lr){2-13}
 & VeRA & $r{=}1024$ & 313K & 38.01 & 78.07 & 74.51 & 59.94 & 70.80 & \underline{83.50} & 74.57 & \underline{78.40} & 69.73 \\
 & \family1 & $r{=}512$ & 313K & 52.81 & 72.74 & 51.28 & 84.35 & \underline{72.14} & 49.49 & 52.90 & 55.40 & 61.39 \\
 & \family2 & $r{=}512$ & 313K & 65.81 & 76.99 & 55.12 & 76.06 & 69.93 & 76.35 & 68.17 & \textbf{79.20} & 70.95 \\
 & \family3 & $r{=}512$ & 313K & 61.77 & 82.10 & \underline{75.08} & \textbf{85.23} & 71.98 & 76.94 & \underline{75.26} & 72.80 & \underline{75.14} \\
 & \family4 & $r{=}512$ & 387K & 62.63 & 76.88 & 72.16 & 79.80 & 65.75 & 82.87 & 72.44 & 74.00 & 73.32 \\
 & \zb{}  & $r{=}32$ & 313K & 68.65 & \textbf{82.86} & 70.27 & 84.17 & \textbf{72.30} & 74.54 & 67.58 & 70.40 & 73.84 \\
\midrule
\multirow{12}{*}{\rotatebox[origin=c]{90}{Mistral-7B-v0.1}}
& LoRA ($r{=}8$) & $r{=}8$ & 6.8M & 75.54 & 86.51 & 74.56 & 92.77 & 82.87 & 82.62 & 70.90 & 80.80 & 80.82 \\
\cmidrule(lr){2-13}
 & LoRA & $r{=}1$ & 852K & 56.64 & 80.47 & 73.18 & \underline{89.52} & 66.30 & 79.38 & \textbf{70.73} & \underline{77.40} & \underline{74.20} \\
 & LoRA-FA & $r{=}1$ & 328K & 25.75 & 22.03 & 60.24 & 73.52 & 14.68 & 76.09 & 63.40 & 66.40 & 50.26 \\
 & LoRA-XS & $r{=}60$ & 461K & 43.70 & 73.29 & 65.97 & 71.45 & 62.35 & 69.53 & 54.44 & 58.40 & 62.39 \\
 & LoRA-FB & $r{=}1$ & 524K & 47.98 & 70.78 & 37.87 & 36.16 & 47.75 & 45.79 & 37.80 & 34.40 & 44.82 \\
 \cmidrule(lr){2-13}
 & VeRA & $r{=}1024$ & 459K & 65.60 & 76.17 & 69.04 & 54.39 & 63.85 & 78.54 & 66.13 & 68.80 & 67.81 \\
 & \family1 & $r{=}512$ & 459K & 61.90 & 61.43 & \underline{73.34} & 47.59 & 63.69 & \textbf{81.14} & 68.94 & \textbf{78.20} & 67.03 \\
 & \family2 & $r{=}512$ & 459K & \underline{70.28} & \textbf{84.00} & 66.79 & 88.10 & \underline{71.59} & \underline{80.22} & 68.52 & 72.80 & \textbf{75.29} \\
 & \family3 & $r{=}512$ & 459K & 45.90 & 80.36 & \textbf{74.92} & \textbf{89.66} & 67.96 & 78.87 & \underline{70.14} & 74.40 & 72.78 \\
 & \family4 & $r{=}512$ & 524K & 45.57 & \underline{82.10} & 69.34 & 81.14 & 70.09 & 57.66 & 56.48 & 37.80 & 62.52 \\
 & \zb{}  & $r{=}32$ & 459K & \textbf{71.38} & 66.81 & 71.24 & 86.54 & \textbf{73.32} & 73.44 & 67.66 & 66.60 & 72.12 \\ 
\midrule
\multirow{12}{*}{\rotatebox[origin=c]{90}{Qwen2.5-14B}}
& LoRA ($r{=}8$) & $r{=}8$ & 12.6M & 88.08 & 91.41 & 79.22 & 93.23 & 79.28 & 90.76 & 88.31 & 91.40 & 87.72 \\
\cmidrule(lr){2-13}
 & LoRA & $r{=}2$ & 3.1M & 82.22 & \textbf{91.59} & 80.50 & \textbf{93.01} & \textbf{80.23} & 90.62 & 89.47 & 91.50 & 87.39 \\
 & LoRA-FA & $r{=}16$ & 9.4M & 85.81 & 91.03 & 78.94 & \underline{92.64} & \underline{79.28} & 91.69 & 89.59 & 91.50 & 87.56 \\
 & LoRA-FB & $r{=}16$ & 15.7M & 86.97 & 90.45 & 79.50 & 92.59 & 79.09 & 88.23 & 82.09 & 86.80 & 85.72 \\
 \cmidrule(lr){2-13}
 & VeRA & $r{=}1024$ & 0.8M & 77.59 & \underline{91.29} & \underline{81.09} & 92.20 & 76.36 & \underline{92.58} & 89.42 & 92.70 & 86.66 \\
 & \family1 & $r{=}128$ & 639K & 80.16 & 91.19 & 80.57 & 92.34 & 74.47 & \textbf{92.74} & \textbf{90.02} & 92.70 & 86.77 \\
 & \family2 & $r{=}128$ & 639K & 86.53 & 91.27 & \textbf{81.25} & 92.50 & 77.15 & 88.16 & 87.46 & 93.60 & 87.23 \\
 & \family3 & $r{=}128$ & 639K & \textbf{88.36} & 90.97 & 80.22 & 90.18 & 78.61 & 90.22 & 88.14 & \underline{94.10} & \underline{87.60} \\
 & \family4 & $r{=}128$ & 664K & \underline{88.02} & 90.78 & 80.99 & 91.98 & 77.55 & 92.17 & \underline{89.81} & \textbf{94.40} & \textbf{88.21} \\
 & \zb{}  & $r{=}32$ & 0.8M & 87.63 & 90.64 & 81.01 & 91.75 & 75.69 & 92.10 & 89.33 & 92.10 & 87.53 \\
\bottomrule
\end{tabular}%
}
\end{table*}

\begin{table*}[!ht]
\caption{VTAB results for ViT-B/16, pretrained on
ImageNet-21k~\cite{deng2009imagenet}, with adapters containing $18$K to $100$K trainable parameters, excluding the classifier head. 
For each method, we list the five configurations in this range with the highest 21-task average, or all configurations if there are fewer than five, ordered by that average. 
``\# Params'' is the exact number of trainable adapter parameters. 
We report test accuracy (\%). 
The learning rate is selected from a 5-point grid on the validation split. 
The selected setting is then retrained once and evaluated on the test split, using $100$ epochs, a
batch size of $64$. 
Natural, Specialized and Structured report the mean over the tasks in each group. 
Natural includes CIFAR-100, Caltech101, DTD, Flowers102, Pets, SVHN, Sun397 and CIFAR-10$^\ast$.
Specialized includes Camelyon, EuroSAT, Resisc45 and Retinopathy.
Structured includes Clevr-Count, Clevr-Dist, DMLab, KITTI-Dist, dSprites location, dSprites location $y^\ast$, dSprites orientation, smallNORB azimuth and smallNORB elevation. 
Avg.\ is the mean over the 21 tasks. 
VTAB-19 is the mean over the 19 standard tasks, excluding CIFAR-10 and dSprites location $y$.
Rows below the middle rule are members of the \ggca{} family: VeRA is a prior work and \family1--V4 and \zb{} are ours.
Bold marks the best result per column and underlining marks the second best.
}
\label{ref:ViT-base}
\centering
\small
\setlength{\tabcolsep}{4pt}
\begin{tabular}{llrccccc}
\toprule
Method & Rank & \# Params & Natural & Specialized & Structured & VTAB-19 & Avg. \\
\midrule
LoRA ($r{=}8$) & $r{=}8$ & 294{,}912 & 84.47 & 84.83 & 60.74 & 72.79 & 74.37 \\
LoRA-FA ($r{=}16$) & $r{=}16$ & 294{,}912 & 84.94 & 84.87 & 55.27 & 71.00 & 72.21 \\
LoRA-FB ($r{=}16$) & $r{=}16$ & 294{,}912 & 85.41 & 84.25 & 56.52 & 71.22 & 72.81 \\
\cmidrule(lr){1-8}
\multirow{2}{*}{LoRA} & $r{=}2$ & 73{,}728 & 85.56 & 83.58 & \textbf{61.52} & \textbf{73.08} & \textbf{74.88} \\
 & $r{=}1$ & 36{,}864 & 85.05 & 83.25 & \underline{59.56} & \underline{72.13} & \underline{73.78} \\
\addlinespace[3pt]
\multirow{2}{*}{LoRA-FA} & $r{=}4$ & 73{,}728 & 83.65 & 80.33 & 53.98 & 68.99 & 70.30 \\
 & $r{=}2$ & 36{,}864 & 83.52 & 81.75 & 51.38 & 67.90 & 69.41 \\
\addlinespace[3pt]
\multirow{2}{*}{LoRA-FB} & $r{=}4$ & 73{,}728 & 82.92 & 82.97 & 54.23 & 68.92 & 70.64 \\
 & $r{=}2$ & 36{,}864 & 80.44 & 81.28 & 51.64 & 66.59 & 68.26 \\
\addlinespace[3pt]
\multirow{2}{*}{LoRA-XS} & $r{=}64$ & 98{,}304 & 84.61 & 82.95 & 55.46 & 70.25 & 71.80 \\
 & $r{=}32$ & 24{,}576 & 82.56 & 80.93 & 49.43 & 66.89 & 68.05 \\
\midrule
\multirow{2}{*}{VeRA} & $r{=}512$ & 30{,}720 & 84.80 & 83.38 & 55.50 & 70.49 & 71.97 \\
 & $r{=}32$ & 19{,}200 & 83.82 & 82.40 & 53.38 & 69.05 & 70.51 \\
\addlinespace[3pt]
\multirow{2}{*}{\family1 } & $r{=}512$ & 43{,}008 & \underline{85.85} & \underline{83.80} & 55.94 & 70.99 & 72.64 \\
& $r{=}256$ & 30{,}720 & 84.84 & 83.17 & 55.22 & 70.39 & 71.83 \\
\addlinespace[3pt]
\multirow{2}{*}{\family2 } & $r{=}512$ & 43{,}008 & \textbf{86.10} & \textbf{83.82} & 56.74 & 71.70 & 73.09 \\
 & $r{=}256$ & 30{,}720 & 85.39 & 83.60 & 56.81 & 71.16 & 72.80 \\
\addlinespace[3pt]
\multirow{2}{*}{\family3 } & $r{=}512$ & 43{,}008 & 84.64 & \underline{83.80} & 57.03 & 71.37 & 72.65 \\
 & $r{=}256$ & 30{,}720 & 84.49 & 83.30 & 57.36 & 71.13 & 72.63 \\
\addlinespace[3pt]
\multirow{2}{*}{\family4 } & $r{=}512$ & 55{,}296 & 83.74 & 82.17 & 57.38 & 70.75 & 72.14 \\
 & $r{=}256$ & 36{,}864 & 84.49 & 82.52 & 56.98 & 70.82 & 72.32 \\
\addlinespace[3pt]
\multirow{2}{*}{\zb{} } & $r{=}32$ & 43{,}008 & 84.83 & 82.48 & 55.17 & 70.13 & 71.67 \\
 & $r{=}16$ & 24{,}576 & 84.50 & 83.28 & 52.81 & 69.47 & 70.69 \\
\bottomrule
\end{tabular}
\end{table*}


\section{What the Gains and the Core Can Reach}
\label{sec:main-theory}
In this section we provide main theory behind \ggca{}. Proofs are provided in the appendix.

\subsection{Where the update lands: the role of the gains}\label{sec:main-where}

\paragraph{The gains alone set the output subspace.}
For an invertible core $M$: $\im(\Delta W)=Z\im(B)$. If $\rank(ZB)=r$, then $\rowsp(\Delta W)=\rowsp(A)$ as well (\cref{prop:image}). 
In generic position, $Z\im(B)=\im(B)$ only when $d\propto\one$ (Lemma~\ref{lem:generic}). 
The orbit of group action $Z \mapsto Z\im(B)$ has dimension $n$ minus the dimension of the stabilizer of $\im(B)$, in particular $n-1$ (\cref{lem:orbitdim}) if $d\propto\one$. 
Thus, $n$ inexpensive numbers move the subspace in $n-1$ directions (\cref{fig:p-image}). 
For fixed gains $d$ the updates form the linear $r^2$-dimensional subspace $Z\So$. 
This subspace is $\So$ when $d=\one$, and $Z\So=cZ\So$. 
The set $\Zs$ is the union of all such subspaces $Z\So$ (\cref{prop:moving}) and an $(n-1)$-dimensional family as discussed in the remarks following that proposition. 
Training \zb{} therefore combines a linear fit, as in FFC, with a search over $n-1$ directions of subspace motion (\cref{fig:p-moving}).

\paragraph{Comparison at exact parameter budget.}
At regular points, where $d_i\neq0$ and the core $M$ is invertible, the only redundancy in \zb{} is $(d,M)\mapsto(cd,M/c)$. 
The \zb{} therefore has $n+r^2-1$ degrees of freedom and regular parameters that produce the same update differ only by this rescaling (\cref{thm:dof}). 
\family{}1-V4 members have $n+\dim\Mf-1$ degrees of freedom and VeRA has $n+r-1$ (\cref{cor:member-dof}). 
The trained $n+\dim\Mf$ numbers split then exactly into $n-1$ directions of subspace motion, $\dim\Mf$ map directions and one for scaling.
LoRA-FA for comparison, uses $r(n-r)$ of its $nr$ numbers on motion in $\Gr(r,n)$~\cite{zhang2024riemannian} (\cref{lem:grass}). 
The gains $d$ thus move a subspace at the lowest possible cost but over a smaller family (\cref{fig:p-dof}).

\subsection{What the update can modify}
\label{sec:main-write}

\paragraph{Output factors and containment.}
Every \ggca{} family member makes an update $\Delta W=FA$ with $F=ZBM$, with unique output factor $F=\Delta WA\T$. 
LoRA-FA allows every form of $F$, while \zb{} allows only those $F$ for which $\im(F)\subseteq Z\im(B)$ for some diagonal $Z$. 
VeRA additionally ties column $k$ of $F$ to column $k$ of $ZB$, while $\im(F)\subseteq\im(B)$ for FFC (\cref{prop:outputfactor}). 
In consequence we have inclusions: FFC $\subseteq$ \zb{}, VeRA $\subseteq$ \family$j$ $\subseteq$ \zb{} $\subseteq$ LoRA-FA, and additionally \family3 $\subseteq$ \family4 (\cref{prop:ext-structure}(a)). 
Furthermore we show that the gains do not reach every rank-$r$ output subspace (\cref{prop:outputfactor},\cref{fig:p-outputfactor}).

\paragraph{The width--coupling trade-off~\cite{albert2025randlora,koohpayegani2024nola}.}
In \cref{prop:vera} we show that VeRA is a \zb{} method with a diagonal core. 
Any VeRA, including one with non-orthogonal factors, is a \ggca{} family member with orthonormalized factors and a restricted core, so the presented theory covers VeRA.
Conversely, we show that also \zb{} is a VeRA with $r^2$ atoms of rank $r$ (\cref{prop:vera}). 
However, the distinction between \zb{} and VeRA is that at the same parameter count of $n+r^2$ numbers, \zb{} uses all $r^2$ pairings $M_{kj}(d\odot B_{:k})A_{j:}$ of $r$ input and $r$ output directions, whereas VeRA with $r^2$ random atoms instead reads $r^2$ input directions but scales each pair separately (\cref{fig:p-vera}). Core's parameter budget can therefore be used either for widening the window or coupling inputs within the window $\rowsp(A)$.

\paragraph{\ggca{} members are not confined to a linear subspace~\cite{albert2025randlora}.}
Span of image of any \ggca{} member contains the updates whose $i$-th row lies in $L_iA$, where $L_i=\{B_{i:}M:M\in\Mf\} \subseteq \R^{1\times w}$. 
This span is the LoRA-FA space if and only if every $L_i$ is a full space $\R^{1\times w}$ (\cref{thm:minimal}). 
That requires $\dim\Mf\ge w$, which is attained by VeRA when $B$ has no zero entries, by the rank-one core (\cref{thm:minimal}), and by \family1--V4 (\cref{prop:ext-structure}(b)). 
Thus, FFC, LoRA-XS are confined to a smaller linear subspace $\So$ within LoRA-FA space.  
LoRA-FB and LoRA-FA are linear as well, with a frozen output subspace and with a frozen window, respectively. 
Each loses the part of the target outside its frozen side.  
The other adapters span the whole LoRA-FA space and lack only reaching an update with one choice of gains and core (\cref{fig:p-minimal}). 

\subsection{Coupling inside the window}
\label{sec:main-coupling}

\paragraph{Maps~\cite{zhang2023adalora,wu2024moslora}.}
All \ggca{} members have the same full-rank images i.e. $Z\im(B)$. 
Extra core parameters increase only the dimension of the maps inside an image (but do not widen the window nor move the image, \cref{prop:ext-structure}(d), \cref{fig:p-ext-structure}): 
$r$ for VeRA; $r+P$, $r+K$, $2r$, 
and $3r-1$ for \family1--V4; 
and $r^2$ for \zb{}. 
\family1--V3 have $n+\dim\Mf-1$ degrees of freedom, while V4 has $n+3r-2$, since its factors can be rescaled as $(\alpha c,q/\alpha)$ (\cref{prop:ext-structure}(c)). 
The \ggca{} V4 count rests on \cref{lem:tworankone} for $r\ge3$, because if $r=2$, \ggca{} V4 contains every full core $M$.

\paragraph{Anatomy of rank-one updates.}
Reachability of rank-one updates matters for editing~\cite{meng2022rome,mitchell2022mend,fang2025alphaedit}.
If there is some vector $c$ for which $Bc$ has no zero entry, then \zb{} contains every $uv\T$ with $u\in\R^n$ and $v\in\rowsp(A)$, i.e. the rank-one updates of LoRA-FA. 
The core $M=cq\T$ can select $v\T=q\T A$ while the gains $d=u\oslash(Bc)$ select any $u$ (\cref{prop:rankone}, \cref{fig:p-rankone}). 
From \cref{lem:reach} it follows that the reach of any scale-invariant core set is determined by its rank-one elements $xy\T$ for which $Bx$ has no zero entries. 
In particular: VeRA reaches only its atoms $A_{j:}$, \family2 reaches a union of coordinate subspaces $\spn\{A_{j:}:j\in\{k\}\cup\Omega_k\}$, \family1 reaches the atoms $A_{j:}$ and $\one\T A$, while \family3, \family4 and \zb{} reach the whole window $\rowsp(A)$ (\cref{prop:ext-rankone}, \cref{fig:p-ext-rankone}). 
For generic factors $B$ and $A$, whether orthonormal or not, a VeRA update has the rank of the submatrix $B_{J,S}$ selected by its non-zero gains and core entries, so rank-one VeRA update therefore changes one neuron or reads one atom (\cref{prop:vera-rankone}, \cref{fig:p-vera-rankone}). 
The results above concern expressivity, not optimization or locality (see also ~\cref{tab:main-counterfact}).

\subsection{Narrow input window: how \ggca{} widens it}
\label{sec:main-window}

\paragraph{Lower bound on the error.}
Every row of every update in the family and in LoRA-FA lies in $\rowsp(A)$.
Moreover, (\cref{prop:bottleneck})
\begin{equation}
\begin{aligned}
 \norm{T-ZBMA}_F^2
 &\ge \norm{T(I_m-A\T A)}_F^2
\end{aligned}
 \label{eq:window-bound-main}
\end{equation}
which gives a lower bound independent of the gains and the core. 
Since $\E[A\T A]=\tfrac wmI$ for a random window of width $w$, it means that the window retains, on average, only $w/m$ of an unrelated target~\cite{li2018intrinsic} (\cref{fig:p-bottleneck}). 
Therefore, in some practical scenarios the window must be wide or be trained (see also~\cref{ref:ViT-base}).

\paragraph{How to widen the frozen window at a fixed parameter budget~\cite{hao2024flora,lialin2024relora}.}
LoRA-FA uses $n$ trainable parameters per each window direction. 
In the \ggca{} family, the gains use $n$ parameters independently of the width and the size (parameter count) of the cores of VeRA and \family1--V3 are linear in the width. 
At a budget of $p$ numbers per matrix $W \in \R^{n\times n}$, the width of the input window is $p/n$ for LoRA-FA, $p-n$ for VeRA, $(p-n)/2$ for V1--V3 ($P=K=r$, as in our runs), $(p-n)/3$ for V4, and $\sqrt{p-n}$ for \zb{}. 
On RoBERTa-base at $\approx1.8$K numbers per matrix (\cref{tab:main-glue}), LoRA-FA reads $2$ of
$768$ input directions, \zb{} reads $32$, and \family1--V3 read $512$. 
VeRA reads $1024$ overcomplete directions that span the input space, so the lower bound (see Equation~\eqref{eq:window-bound-main}) vanishes. 
A rectangular core $M\in\R^{r\times w}$ also widens narrow input window of \zb{} (see \cref{prop:rect}, \cref{fig:p-rect}).

\subsection{Training dynamics}
\label{sec:main-dynamics}
Let $G=\nabla_WL$ be the loss gradient at $W$.  
Then the gradients $\nabla_ML=B\T ZGA\T$ and $\partial L/\partial d_i=\ip{G_{i:}}{X_{i:}}$ (where $X=BMA$), require only $z_t=Ax_t$ per token (see \cref{prop:grad}, \cref{lem:trace}). 
Each gain follows the alignment between its neuron's gradient and what it writes (\cref{fig:p-grad}). 
At $d=\one$, $M=0$, the gains $d$ gradient is 0 and the first step is $-\eta\Pj_{\So}G$~\cite{hayou2024impact,wang2024loraga}, i.e. exactly the FFC step (\cref{prop:first}). 
Thus, \ggca{} starts as a fixed-subspace method and then moves its subspace, while FFC, LoRA-XS, LoRA-FB remain in $\So$ (\cref{fig:p-first}).

\subsection{When the adapters succeed and when they fail~\texorpdfstring{\cite{zeng2024expressive,biderman2024lora}}{[Zeng et al., Biderman et al.]}}
\label{sec:main-when}

\emph{LoRA-FA} moves its output subspace freely and has all $r^2$ maps. 
It therefore wins whenever its window contains the task's input directions, but fails when the budget forces $r$ to be small e.g. $r=1-4$.  
In such case, lower bound~\eqref{eq:window-bound-main} retains all but $r/m$ of an unrelated target.
\emph{VeRA} moves the output subspace and reads the widest window, but might fail when the task needs coupling: its maps are $r$-dimensional and its rank-one updates are restricted.
\emph{\zb{}} provides full coupling at width $\sqrt{p-n}$, while \emph{\family1--V4} retain width $(p-n)/2$ or $(p-n)/3$ and add $P$, $K$, $r$, or $2r-1$ map dimensions. \emph{LoRA-FB, LoRA-XS, and FFC} cannot move the subspace where they write updates (\cref{prop:image}, $d=\one$). 
We conclude that the choice of the most suitable adapter depends on whether the task learning is limited by the width of input windows or by coupling inside the subspace.

\section{Experiments}\label{sec:main-experiments}

\paragraph{Protocol.}
Our baselines adapters cover all combinations of output/input windows training/freezing. We take LoRA~\cite{hu2022lora} (train output and input windows), LoRA-FA~\cite{zhang2023lorafa} (train output, freeze input), LoRA-FB~\cite{zhu2024asymmetry} (freeze output, train input) and LoRA-XS~\cite{balazy2025loraxs} (freeze output and input windows, train core). 
We represent the \ggca{} family of adapters with VeRA~\cite{kopiczko2024vera}, and ours \family 1--V4 and \zb{}.
For frozen factors $B$, $A$, the \family 1--V4 and \zb{} use seeded orthonormal factors, while LoRA-XS uses truncated-SVD factors of $W$. 
VeRA uses Kaiming-uniform factors~\cite{he2015delving}, including overcomplete factors covered by \cref{prop:vera}(b). 
We match the parameter budget to \zb{} at a reference rank.

\paragraph{Mathematical reasoning.}
We evaluate Qwen2.5-0.5B and 3B~\cite{qwen2.5}, Gemma-2B~\cite{gemma_2024} and
Mistral-7B-v0.1~\cite{jiang2023mistral}, finetuned on
MetaMathQA~\cite{yu2024metamath} and tested on GSM8K~\cite{cobbe2021gsm8k}
and MATH~\cite{hendrycksmath2021} (\cref{tab:main-math}). All adapters perform similarly on the small Qwen models. 
On Gemma and Mistral, the \ggca{} family is superior on GSM8K and MATH, at comparable parameter budget, while LoRA-FA, LoRA-XS and LoRA-FB fall $3$--$10$ points behind.

\paragraph{Commonsense reasoning.}
We evaluate Qwen2.5-3B, Mistral-7B and Qwen2.5-14B on Commonsense170K~\cite{hu2023llmadapters,clark-etal-2019-boolq,bisk2020piqa,sap-etal-2019-social,zellers2019hellaswag,sakaguchi2020winogrande,clark2018arc,mihaylov2018obqa}
(\cref{tab:main-commonsense}). 
On Qwen2.5-14B, \ggca{} family members with $0.64$--$0.8$M parameters match LoRA-FA ($9.4$M) and LoRA ($3.1$M), while LoRA-FB, with a frozen output subspace, ranks last despite having $15.7$M parameters. In this exploratory protocol, an adaptable subspace matters more than the number of parameters in a fixed subspace (see \cref{tab:main-commonsense}). 
On the smaller models, the best family members are within $2.5$ points of LoRA or outperform it while LoRA-FB ranks last. 

\paragraph{Vision.}
We evaluate ViT-B/16~\cite{dosovitskiy2021vit} on the 21 VTAB tasks~\cite{zhai2019vtab} (\cref{ref:ViT-base}). 
We find that an adapter must either train its small window as LoRA does with the best result or read from a wide frozen window, as VeRA and \family1--V4 with $r=256$--$512$. 
Methods with narrow frozen windows or frozen output subspaces fall behind: LoRA-FA and LoRA-FB with $r\le4$, and LoRA-XS. 
Even LoRA-FA with $r=16$ and seven times the parameters remains below \family2 ($72.21$ vs.\ $73.09$). 
At the same width, $r=512$, every structured core outperforms VeRA's diagonal core.

\paragraph{Language understanding.}
We evaluate RoBERTa-base and RoBERTa-large~\cite{liu2019roberta} on GLUE~\cite{wang2019glue} (\cref{tab:main-glue}). 
All adapters that move their output subspace are within $1.5$ points of the best result, while LoRA-FB and LoRA-XS, whose output subspaces are frozen, lose $2$--$4$ points. 
For GLUE finetuning a movable output subspace is beneficial, but it also tolerates a narrow input window.

\paragraph{Knowledge editing.}
We evaluate Qwen2.5-0.5B and GPT-2 XL~\cite{radford2019gpt2} on CounterFact~\cite{meng2022rome}, adapting one MLP projection for $19{,}696$ edits. 
Our experiments on this dataset are motivated by Propositions~\ref{prop:rankone},~\ref{prop:ext-rankone}.
Configurations were chosen on a disjoint $394$-edit split using metric $S$, the score combining edit success $ES$, paraphrase $PS$ and neighbourhood success $NS$ (\cref{tab:main-counterfact}). 
VeRA, with $\sim$$1$--$2$K numbers is within $0.01$ of the best $S$ achieved by LoRA-FA with $7$K and $102$K. 
LoRA and the members with full in-window rank-one reach (V3, V4 and \zb{}) have the four lowest NS scores and mostly the highest PS scores. 
On the other hand, VeRA, V1 and V2 edit more locally.

\section{Related Work}
\label{sec:main-related}

\paragraph{Frozen and shared factors~\cite{tian2024hydralora,hao2024flora,hayou2024loraplus,lingam2024svft,han2023svdiff}.}
LoRA-FA~\cite{zhang2023lorafa} freezes the input factor to save memory.
\citet{zhu2024asymmetry} find that the output factor matters more, which is in line with our analysis. 
LoRA-XS~\cite{balazy2025loraxs} and LoRA-SB~\cite{ponkshe2024lorasb} train a core between SVD or
update-approximating factors, giving the fixed-gain form $BMA$. 
VeRA~\cite{kopiczko2024vera}, a \ggca{} member with diagonal core trains two scaling vectors. 
LoRI~\cite{zhang2025lori} freezes $A$ and sparsifies $B$, while our \family2 moves that sparsity into the core.

\paragraph{Vector-based and subspace methods~\cite{koohpayegani2024nola,li2024vblora,gao2024fourierft,renduchintala2024tiedlora,albert2025randlora}.}
Uni-LoRA~\cite{unilora} projects one vector into LoRA's factors. 
Our \family1 applies Uni-LoRA's tying to the core. OSoRA~\cite{osora} and DoRA~\cite{liu2024dora} add per-neuron magnitudes. 
GaLore~\cite{zhao2024galore} projects gradients onto a refreshed subspace, PiSSA~\cite{meng2024pissa} starts from principal singular vectors and MoRA~\cite{jiang2024mora} trains a core between fixed operators.
The subspaces reachable by the gains form the orbit of $\im(B)$ under the torus of invertible diagonal matrices acting on the Grassmannian (\cref{prop:orbits}); torus orbits on Grassmannians and their closures were studied by \citet{ggms1987}, who related them to matroid polytopes. Optimisation on the Grassmannian itself is standard~\citep{edelman1998geometry,absil2008optimization}, and ``Grassmannian learning'' also names learning with subspace-valued data~\citep{zhang2018grassmannian}; in our setting the Grassmannian point is part of the adapter, not of the data.

\paragraph{Editing.}
ROME~\cite{meng2022rome} edits a fact with a rank-one update, while MEMIT~\cite{meng2023memit} edits many facts over several layers.

\section{Conclusions}\label{sec:main-conclusion}
We formulated fine-tuning with a tiny adapter as the problem of cheaply moving a frozen point on a Grassmannian. 
We solved this problem for \ggca{}, $\diag(d)BMA$, derived from a diagonal-plus-low-rank perturbation of a frozen factor. 
The gains $d$ determine where the update writes, moving the subspace in $n-1$ directions using $n$ numbers. 
The core determines what is written: its map dimension ranges from $r$ for VeRA, through $r+P$, $r+K$, $2r$ and $3r-1$ for \family1--V4, to $r^2$ for \zb{}. 
VeRA is a minimal member of our \ggca{} family. 
Moreover, \family1-V4 $\subseteq$ \zb{} $\subseteq$ LoRA-FA, and V3, V4 and \zb{} reach every in-window rank-one update. 
The frozen input window sets a lower bound, so a parameter budget can be used used on widening the window or coupling inside the core.

\clearpage


\section*{Impact Statement}

This paper presents work whose goal is to advance the field of Machine Learning. Smaller adapters lower the cost of personalising and serving large models~\cite{sheng2024slora}. Knowledge editing can be used to correct or remove facts, but also to insert false ones. Our editing experiments use the public CounterFact benchmark. We do not see other consequences that must be specifically highlighted.

\bibliography{zbitka}
\bibliographystyle{icml2026}

\newpage
\appendix
\onecolumn

\paragraph{Overview of the appendix.} The appendix retains the definitions
and proofs needed for the comparison in the main text: 
the common adapter
family, containment and rank-one reach, why a fixed subspace is weak and how the
gains move the frozen subspace (\cref{sec:grassmann}), the input-window
limitation, and the structure of family members GGCA\,V1--V4.

\paragraph{Notation.} Consider one linear layer $y=Wx$ with $W\in\R^{n\times m}$: $m$ inputs and $n$ outputs, which we call \emph{neurons}. Let $L(W)$ be the training loss. Its gradient with respect to $W$ is
\begin{equation}\label{eq:grad}
G=\nabla_WL=\sum_t \frac{\partial L}{\partial y_t} \,x_t\T,
\end{equation}
a sum of outer products over all tokens $t$ of a batch. 
\newline 
With frozen factors $B$ (orthonormal columns) and $A$ (orthonormal rows), the frozen-factor core (FFC) trains only a core
 $M\in\R^{r\times r}$ and its reachable set is the linear subspace
\begin{equation}\label{eq:S0}
\So=\{BMA:\ M\in\R^{r\times r}\}.
\end{equation}
VeRA~\cite{kopiczko2024vera} adapts a layer by
\begin{equation}\label{eq:vera}
\Delta W=\diag(d)\,B_V\,\diag(\lambda)\,A_V,\qquad B_V\in\R^{n\times r_V},\quad A_V\in\R^{r_V\times m},\quad d\in\R^n,\quad \lambda\in\R^{r_V},
\end{equation}
with random frozen factors and trained vectors $d$ and $\lambda$.

\section{The Grassmannian Gain-Core Adapters (\ggca{}) family}
\label{sec:method}

\subsection{From an operator acting on a frozen factor to the update}\label{app:zbitka_origin}
We start from a frozen pair $B\in\R^{n\times r}$, $A\in\R^{r\times m}$ with $B\T B=I_r$ and $AA\T=I_r$.
Their product $BA$ is a fixed rank-$r$ matrix. Instead of training $B$ as LoRA-FA does ($nr$ numbers), we apply to it a trainable $n\times n$ perturbation operator $C$ 
that is cheap to store: a diagonal matrix $Z=\diag(d)$ times the identity plus a term of rank at most $r$, $C=Z(I_n+UV\T)$ with $U,V\in\R^{n\times r}$. We take $U=BK$ and $V=B$, so that only $d$ and $K\in\R^{r\times r}$ are trained:
\begin{equation}\label{eq:C}
C=Z\big(I_n+BKB\T\big)=Z+ZBKB\T .
\end{equation}
\begin{lemma}\label{lem:CB}
$CB=ZB(I_r+K)$, hence $\Delta W:=CBA=ZB(I_r+K)A$. If $I_r+K$ is invertible, then $\im(CB)=Z\,\im(B)$ and $\im(\Delta W)=Z\,\im(B)$.
\end{lemma}
\begin{proof}
$CB=ZB+ZBK(B\T B)=ZB+ZBK=ZB(I_r+K)$. If $I_r+K$ is invertible, $\im(CB)=\im(ZB(I_r+K))=\im(ZB)=Z\im(B)$, and $\im(\Delta W)=\im(CBA)=\im(CB)$ because $A$ has full row rank.
\end{proof}
Writing $M=I_r+K$ gives~\eqref{eq:zbitka}. In practice we train $M$ directly. The lemma already shows the division of labour that the rest of the paper makes precise: 
the factor $I_n+BKB\T$ maps $\im(B)$ into itself, and only the diagonal factor $Z$ moves $\im(B)$ to a new subspace.

\subsection{The family}
The core does not have to be square or full. From now on $A\in\R^{w\times m}$ has orthonormal rows, where the \emph{window width} $w$ may differ from $r$, and $\rowsp(A)$ is the \emph{input window}.
\begin{definition}[The \ggca{} family]\label{def:family}
Let $B\in\R^{n\times r}$ have orthonormal columns, $A\in\R^{w\times m}$ orthonormal rows, and let $\Mf\subseteq\R^{r\times w}$ be a linear subspace, the \emph{core space}. The \emph{member} with core space $\Mf$ is the set of updates
\[
\Zs_{\Mf}=\{\diag(d)\,B\,M\,A:\ d\in\R^n,\ M\in\Mf\}.
\]
It trains $n+\dim\Mf$ numbers.
\end{definition}

\begin{figure}[!htbp]
\centering
\begin{tikzpicture}[font=\scriptsize,every node/.style={inner sep=1.5pt}]
  \node[anchor=west] at (0,0.85) {all members: $\Delta W=F\,A$ with the same frozen window $A$};
  \node[anchor=west] at (0,0) {LoRA-FA};
  \node at (1.8,0) {$F=$};
  \draw[trn] (2.1,-0.45) rectangle (2.46,0.45);
  \node[anchor=west,align=left] at (4.1,0) {any $F$: writes into any\\output subspace ($nr$)};
  \node[anchor=west] at (0,-1.15) {\zb{}};
  \node at (1.8,-1.15) {$F=$};
  \gainmat{2.1}{-1.6}
  \draw[frz] (3.1,-1.6) rectangle (3.46,-0.7);
  \draw[trn] (3.56,-1.33) rectangle (3.92,-0.97);
  \node[anchor=west,align=left] at (4.1,-1.15) {$\im F\subseteq Z\im(B)$: a gain-\\rescaled copy of $\im(B)$ ($n{+}r^2$)};
  \node[anchor=west] at (0,-2.3) {VeRA};
  \node at (1.8,-2.3) {$F=$};
  \gainmat{2.1}{-2.75}
  \draw[frz] (3.1,-2.75) rectangle (3.46,-1.85);
  \draw[black!60,fill=white,line width=0.4pt] (3.56,-2.48) rectangle (3.92,-2.12);
  \foreach \gi in {0,1,2}{\fill[cZB!45] ($(3.56,-2.48)+(0.12*\gi,0.24-0.12*\gi)$) rectangle ++(0.12,0.12);}
  \node[anchor=west,align=left] at (4.1,-2.3) {$F_{:k}\parallel ZB_{:k}$: columns tied\\to the columns of $ZB$ ($n{+}r$)};
  \node[anchor=west] at (0,-3.45) {FFC};
  \node at (1.8,-3.45) {$F=$};
  \draw[frz] (2.1,-3.9) rectangle (2.46,-3.0);
  \draw[trn] (2.56,-3.63) rectangle (2.92,-3.27);
  \node[anchor=west,align=left] at (4.1,-3.45) {$\im F\subseteq\im(B)$: one fixed\\output subspace ($r^2$)};
  \draw[frz] (0,-4.4) rectangle ++(0.2,0.2); \node[anchor=west] at (0.22,-4.3) {frozen};
  \draw[trn] (1.15,-4.4) rectangle ++(0.2,0.2); \node[anchor=west] at (1.37,-4.3) {trained};
  \node[anchor=west] at (2.35,-4.3) {$Z$ diagonal, $B$: $n\times r$, core: $r\times r$};
\end{tikzpicture}
\caption{\Cref{prop:outputfactor} (members through their output factor).
Every member factors as $\Delta W=FA$ with the same frozen window. 
Members therefore differ only in the output factors $F$ they allow, since $F=\Delta WA\T$ is unique per adapter. 
LoRA-FA allows every $F$ using $nr$ numbers.
\zb{} allows exactly those factors whose image lies in a gain-rescaled copy $Z\im(B)$ of the frozen subspace, using $n+r^2$ numbers. 
VeRA additionally ties the $k$-th column of $F$ to the $k$-th column of $ZB$, while FFC keeps $Z=I$. 
In practice for fine-tuning, this shows what the gains provide: a choice of output subspace among the copies $Z\im(B)$ using $n$ rather than $nr$ numbers, but not a choice of an arbitrary output subspace.}
\label{fig:p-outputfactor}
\end{figure}
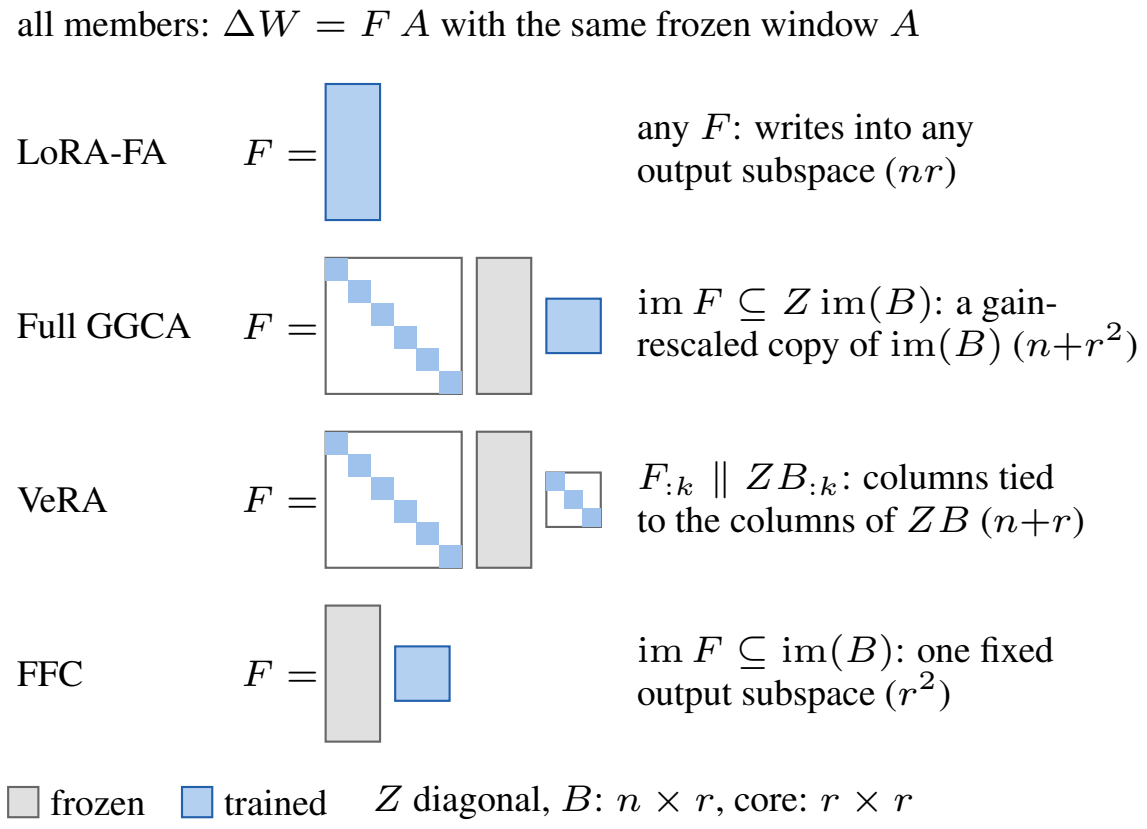

Table~\ref{tab:members} lists the members that appear in this paper. The most useful description of a member is through its output factor. Every update of the family has the form $FA$ with $F=ZBM\in\R^{n\times w}$, so every member lies in the LoRA-FA space $\{FA:F\in\R^{n\times w}\}$ with the same frozen $A$, and it is characterised by the output factors it allows:
\begin{proposition}[Members through their output factor]\label{prop:outputfactor}
For every $B$ and $A$ as above:
\begin{enumerate}[label=(\alph*),leftmargin=2em]
\item LoRA-FA reaches $FA$ for every $F\in\R^{n\times w}$.
\item The full member of GGCA, i.e. $ZBMA$, reaches $FA$ if and only if $\im(F)\subseteq Z\,\im(B)$ for some diagonal matrix $Z$.
\item For $w=r$, VeRA with the factors $B$ and $A$ reaches $FA$ if and only if $F=ZB\Lambda$
with $Z$ diagonal and $\Lambda$ diagonal: the $k$-th column of $F$ is a multiple of the $k$-th column of $ZB$, with the same $Z$ for all columns.
\item FFC reaches $FA$ if and only if $\im(F)\subseteq\im(B)$.
\end{enumerate}
The representation $X=FA$ is unique: $F=XA\T$.
\end{proposition}
\begin{proof}
Uniqueness of the representation: $FA=F'A$ implies $F=F(AA\T)=(FA)A\T=(F'A)A\T=F'(AA\T)=F'$. 
\newline 
(a) Is the definition of LoRA-FA space. 
\newline 
(b) If $F=ZBM$ then $\im(F) = \im(ZBM) \subseteq\im(ZB)=Z\im(B)$. 
Conversely, if $\im(F)\subseteq Z\im(B)=\im(ZB)$, then every column of $F$ is a combination of the columns of $ZB$. Hence there exists some $M\in\R^{r\times w}$ such that $F=ZBM$. 
\newline 
(c) Suppose $F=ZB\Lambda$ with $Z=\diag(d)$ and $\Lambda=\diag(\lambda)$. Then $FA=\diag(d)\,B\,\diag(\lambda)\,A$, which is a VeRA update by definition.
Conversely, suppose $FA$ is reached by VeRA update, so $FA=ZB\Lambda A$ for some $d$ and $\lambda$. Then: 
$$F=FAA\T=ZB\Lambda AA\T=ZB\Lambda I_r=ZB\Lambda$$
To show the column form - for any diagonal $\Lambda=\diag(\lambda)$ and the $k$-th column of $F=ZB\Lambda$ observe that 
$$F_{:k}=(ZB\Lambda)_{:k}=ZB\Lambda e_k=\lambda_k\,ZBe_k=\lambda_k\,(ZB)_{:k}=\lambda_k\,Z B_{:k}.$$
So $F=ZB\Lambda$ means that every column $F_{:k}$ is a multiple ($\lambda_k$) of the $k$-th column of $ZB$, with the same $Z$ in every column.
On the other hand, suppose there is one diagonal $Z$ and numbers $\lambda_1,\dots,\lambda_r$ with $F_{:k}=\lambda_k ZB_{:k}$ for all $k$. Comparing columns by repeating the same argumentation as above gives $F=ZB\,\diag(\lambda)$.
\newline 
(d) follows from (b) with $Z=I_n$.
\end{proof}
\begin{remark}
All members read through the same frozen window $\rowsp(A)$. They differ in what they may write. LoRA-FA may write anything. FFC writes inside the frozen subspace $\im(B)$. \zb{} writes inside \emph{some} rescaled copy $Z\im(B)$ of it. VeRA additionally must keep the $k$-th output direction tied to the $k$-th column of $B$.  
\end{remark}

\subsection{VeRA is the diagonal member}
\begin{figure}[!htbp]
\centering
\begin{tikzpicture}[font=\scriptsize,every node/.style={inner sep=1pt},
  dot/.style={circle,fill=#1,inner sep=1.3pt}]
  \foreach \k in {1,2,3}{
    \node[dot=black!55] (a\k) at (0,{-0.55*\k}) {};
    \node[dot=cZB] (b\k) at (1.3,{-0.55*\k}) {};
    \draw[cZB!80!black,line width=0.7pt] (a\k) -- (b\k);}
  \node at (0.65,0.05) {VeRA on $(B,A)$};
  \node[anchor=east] at (-0.05,-0.55) {$A_{1:}$};
  \node[anchor=east] at (-0.05,-1.65) {$A_{r:}$};
  \node[anchor=west] at (1.35,-0.55) {$d\odot B_{:1}$};
  \node[anchor=west] at (1.35,-1.65) {$d\odot B_{:r}$};
  \node[align=center] at (0.65,-2.3) {$r$ atoms: window $r$,\\no coupling};
  \begin{scope}[xshift=2.95cm]
    \foreach \k in {1,2,3}{
      \node[dot=black!55] (a\k) at (0,{-0.55*\k}) {};
      \node[dot=cZB] (b\k) at (1.3,{-0.55*\k}) {};}
    \foreach \k in {1,2,3}{\foreach \j in {1,2,3}{\draw[cZB!80!black,line width=0.5pt] (a\j) -- (b\k);}}
    \node at (0.65,0.05) {\zb{}: weights $M_{kj}$};
    \node[align=center] at (0.65,-2.3) {$r^2$ atoms: window $r$,\\full coupling};
  \end{scope}
  \begin{scope}[xshift=5.6cm]
    \foreach \k in {1,...,9}{
      \node[dot=black!55,inner sep=1pt] (a\k) at (0,{-0.05-0.175*\k}) {};
      \node[dot=cZB,inner sep=1pt] (b\k) at (1.3,{-0.05-0.175*\k}) {};
      \draw[cZB!80!black,line width=0.5pt] (a\k) -- (b\k);}
    \node at (0.65,0.05) {VeRA, $r_V{=}r^2$};
    \node[align=center] at (0.65,-2.3) {$r^2$ atoms: window $r^2$,\\no coupling};
  \end{scope}
\end{tikzpicture}
\caption{\Cref{prop:vera} (VeRA and \zb{} differ in their atoms). 
An atom pairs a frozen input direction (left) with an output pattern (right) in the update: $\Delta W=\sum_{k,j}M_{kj}(d\odot B_{:k})A_{j:}$. 
(a) With common factors, VeRA is \zb{} with a diagonal core, using only the $r$ pairings $k=j$. 
(c) At the same count \zb{} uses all $r^2$ pairings of $r$ input and $r$ output directions. 
A VeRA with $r_V=r^2$ random atoms instead reads $r^2$ input directions but scales each pairing separately. 
(b) Every VeRA, including one with non-orthogonal or
overcomplete factors, is a restricted member of the family after its factors are orthonormalized. 
The analysis therefore covers the VeRA configurations
used in practice. 
The figure illustrates the family's basic trade-off: a parameter budget can be either spent on an input window width (right) or coupling (middle).}
\label{fig:p-vera}
\end{figure}
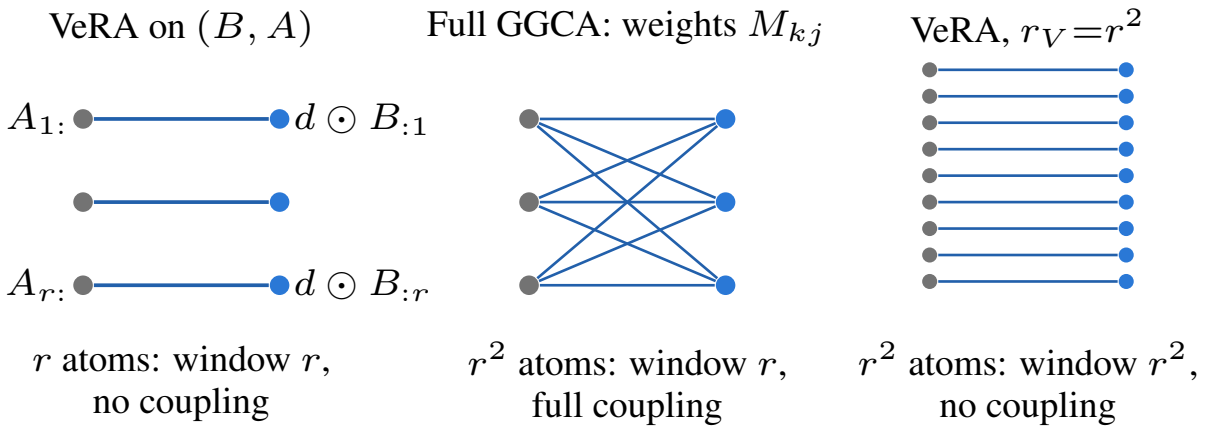

The next proposition makes the relation between VeRA and \zb{} exact, for any factors.
\begin{proposition}[VeRA and \zb{} differ in their atoms]\label{prop:vera}
Let $B\in\R^{n\times r}$ have orthonormal columns and $A\in\R^{r\times m}$ orthonormal rows, let $\Zs$ be the reachable set of \zb{} with these factors, and write $\Vs(B_V,A_V)$ for the set of all VeRA updates~\eqref{eq:vera} with given frozen factors.
\begin{enumerate}[label=(\alph*),leftmargin=2em]
\item \emph{Same factors.} $\Vs(B,A)\subseteq\Zs$: VeRA is \zb{} with the core restricted to diagonal matrices.
\item \emph{Every VeRA can be represented as a restricted \zb{}.} 
Let $p=\rank B_V$ and $q=\rank A_V$; then $p\le\min(n,r_V)$ and $q\le\min(m,r_V)$.
  
Let $Q_B\in\R^{n\times p}$ have orthonormal columns that span $\im(B_V)$ and $Q_A\in\R^{q\times m}$ orthonormal rows that span $\rowsp(A_V)$, and put $R_B=Q_B\T B_V$ and $R_A=A_VQ_A\T$. Then 
\[
\diag(d)\,B_V\diag(\lambda)A_V=\diag(d)\,Q_B\,\big(R_B\diag(\lambda)R_A\big)\,Q_A .
\]
So VeRA is the member of the GGCA family with factors $(Q_B,Q_A)$ whose core space consists of the matrices $R_B\diag(\lambda)R_A$ with $\lambda\in\R^{r_V}$. This core space is a subspace of dimension at most $r_V$ 
inside $\R^{p\times q}$. If additionally $r_V\le\min(n,m)$ and both factors $B_V, A_V$ have full rank, then $p=q=r_V$ and so the core $R_B\diag(\lambda)R_A$ is square.
\item \emph{Every \zb{} is a VeRA of rank $r^2$ with special factors.} Index the numbers $1,\dots,r^2$ by pairs $(k,j)$ with $1\le k,j\le r$, i.e. by bijection $ \varphi : \{(k,j) \ | \ 1\le k,j\le r \} \ni (k,j) \mapsto r(k-1)+j \in \{1,..., r^2\}$. Let $B_\otimes\in\R^{n\times r^2}$ have the column $B_{:k}$ in position $(k,j)$, and let $A_\otimes\in\R^{r^2\times m}$ have the row $A_{j:}$ in position $(k,j)$. Then for every vector $\lambda\in\R^{r^2}$,
\[
B_\otimes\diag(\lambda)A_\otimes=B\Lambda A,\qquad\text{where }\Lambda\in\R^{r\times r},\ \Lambda_{kj}=\lambda_{(k,j)} .
\]
Hence $\Zs=\Vs(B_\otimes,A_\otimes)$, and both train $n+r^2$ numbers. The factors $B_\otimes$ and $A_\otimes$ have $r^2$ columns and rows but only rank $r$.
\end{enumerate}
\end{proposition}
\begin{proof}
(a) Take a diagonal $M$. 
\newline 
(b) By definition of $Q_B$ the matrix $Q_BQ_B\T$ is the orthogonal projector onto $\im(B_V)$, so $B_V=Q_BQ_B\T B_V=Q_BR_B$. In the same way $Q_A\T Q_A$ projects onto $\rowsp(A_V)$, so $A_V=A_VQ_A\T Q_A=R_AQ_A$. Substituting both $B_V, A_V$ gives \[
\diag(d)\,B_V\diag(\lambda)A_V=\diag(d)\,Q_B\,\big(R_B\diag(\lambda)R_A\big)\,Q_A .
\]
(c) The map $\varphi$ is clearly a bijection - its inverse is division with remainder. 
\emph{The identity.} For any $P\in\R^{n\times N}$, $\mu\in\R^N$ and
$Q\in\R^{N\times m}$ we have $P\diag(\mu)Q=\sum_{p=1}^N\mu_p\,P_{:p}Q_{p:}$.
With the bijection $\varphi$ above and $\Lambda_{kj}=\lambda_{(k,j)}$ we have 
\[
B_\otimes\diag(\lambda)A_\otimes
=\sum_{s=1}^{r^2}\lambda_{s}\,B_{\otimes :s}A_{\otimes s:}
=\sum_{k=1}^r\sum_{j=1}^r\lambda_{(k,j)}\,B_{:k}A_{j:}
=\sum_{k=1}^r\sum_{j=1}^r B_{:k}\,\Lambda_{kj}\,A_{j:}
=B\Lambda A
\]
\emph{Equality of the reachable sets.} The mapping $\lambda\mapsto\Lambda$ defined by $\Lambda_{kj}=\lambda_{(k,j)}$ is a linear bijection from $\R^{r^2}$ onto $\R^{r\times r}$. Hence due to equation~\eqref{eq:vera} with $r_V=r^2$, $B_V=B_\otimes$ and $A_V=A_\otimes$, and by the identity established above we have 
\[
\Vs(B_\otimes,A_\otimes)
=\{\diag(d)\,B_\otimes\diag(\lambda)A_\otimes:\ d\in\R^n,\ \lambda\in\R^{r^2}\}
=\{\diag(d)\,B\Lambda A:\ d\in\R^n,\ \Lambda\in\R^{r\times r}\}
=\Zs 
\]
VeRA trains $d\in\R^n$ and $\lambda\in\R^{r^2}$, and \zb{} trains
$d\in\R^n$ and $\Lambda\in\R^{r\times r}$, so both train $n+r^2$ numbers.

\emph{Ranks.} 
With $\otimes$ notation for the Kronecker product, it is easy to see that $B_\otimes=B\otimes\one_r\T$ and $A_\otimes=\one_r\otimes A$, since column
$r(k-1)+j$ of $B\otimes\one_r\T$ is $B_{:k}$ and row $r(k-1)+j$ of
$\one_r\otimes A$ is $A_{j:}$.
Because the rank of a Kronecker product is the product of the
ranks~\cite{horn1991topics} we have that $\rank B_\otimes=\rank(B\otimes\one_r\T)=\rank B\cdot\rank\one_r\T=r$
and $\rank A_\otimes=\rank(\one_r\otimes A)=\rank\one_r\cdot\rank A=r$.

\end{proof}

\subsection{The smallest members}\label{sec:minimal}
\begin{figure}[!htbp]
\centering
\begin{tikzpicture}[font=\scriptsize]
  \foreach \i in {0,...,4}{\pgfmathtruncatemacro{\sh}{18+12*\i}\fill[cZB!\sh] (0,{-0.2*\i}) rectangle ++(1.0,-0.2);}
  \draw[black!50,step=0.2] (0,-1) grid (1,0);
  \node[align=center] at (0.5,-1.35) {any LoRA-FA\\update $X$};
  \node at (1.3,-0.5) {$=$};
  \foreach \xo/\row/\lab in {1.6/0/1, 3.3/1/2, 5.8/4/n}{
    \draw[black!50,fill=white] (\xo,-1) rectangle ++(1,1);
    \fill[cZB!45] (\xo,{-0.2*\row}) rectangle ++(1.0,-0.2);
    \draw[black!50,step=0.2,shift={(\xo,0)}] (0,-1) grid (1,0);
    \node at ({\xo+0.5},-1.2) {$i{=}\lab$};}
  \node at (2.95,-0.5) {$+$};
  \node at (4.95,-0.5) {$+\,\cdots\,+$};
  \node[anchor=north] at (4.2,-1.4) {each term $\diag(e_i)\,B\,M_i\,A$ changes only neuron $i$};
  \node[anchor=north west,align=left] at (0,-1.95) {%
    row $i$ of every update of a member lies in $L_iA$, \ $L_i=\{B_{i:}M:M\in\Mf\}$\\
    span${}={}$LoRA-FA space $\iff L_i=\R^{1\times w}$ for all $i$ \ $\Rightarrow\ \dim\Mf\ge w$\\
    \textcolor{black!65}{FFC, LoRA-XS: span${}=\So$ ($r^2$ dims)}\\
    \textcolor{cZB!85!black}{VeRA, V1--V4, \zb{}: span${}={}$LoRA-FA space ($nr$ dims)}};
\end{tikzpicture}
\caption{\Cref{thm:minimal} (\ggca{} members whose span is the LoRA-FA space). 
The gain $e_i$ isolates one neuron. 
A sum of $n$ updates from a \ggca{} member, each with its own core $M_i$, can therefore fill the rows of any matrix whose rows lie in the sets $L_iA$. 
The span is the whole LoRA-FA space exactly when every row set $L_i$ is full, which requires $\dim\Mf\ge w$. 
VeRA, when $B$ has no zero entries, so VeRA is a member of least size within the \ggca{} family with full span in LoRA-FA space. 
Practical reading for fine-tuning is that, this distinguishes two kinds of limitation: FFC and LoRA-XS are confined to a linear subspace, whereas VeRA and \family1--V4 are not.}
\label{fig:p-minimal}
\end{figure}
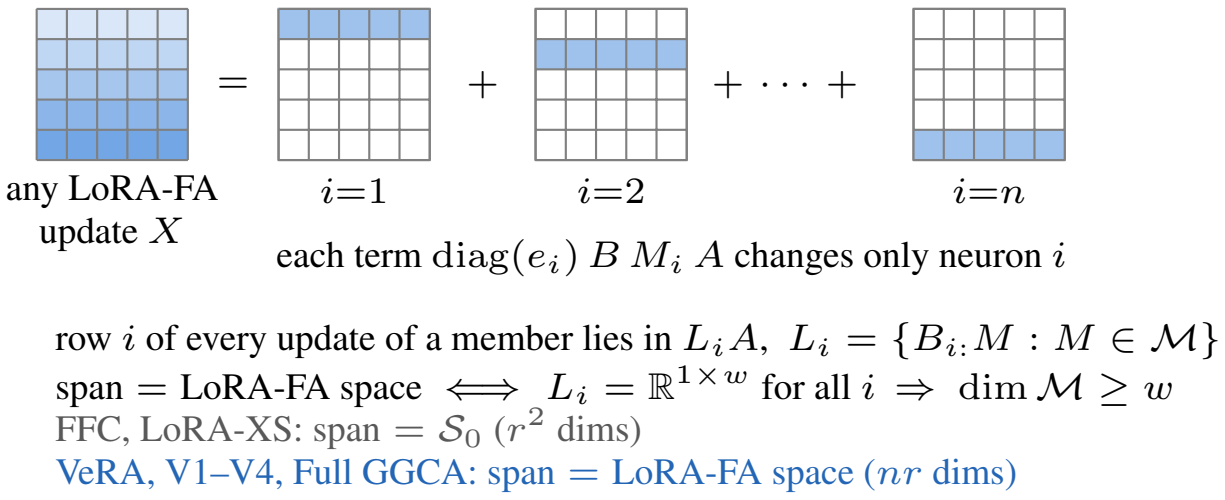

How small can a member be and still reach, through sums of its updates, everything LoRA-FA reaches? The answer is governed by what the core space does to the frozen rows $B_{i:}$.
\begin{theorem}[Characterization of GGCA family members which span the LoRA-FA space]\label{thm:minimal}
Let $\Mf\subseteq\R^{r\times w}$ be a linear space and, for every neuron $i$, let
\[
L_i=\{B_{i:}M:\ M\in\Mf\}\subseteq\R^{1\times w}
\]
be the set of row vectors that the core space can make out of the row $B_{i:}$.
\begin{enumerate}[label=(\alph*),leftmargin=2em]
\item The linear span of $\Zs_{\Mf}$ is the space $\mathcal S = \{X\in\R^{n\times m}:\ X_{i:}\in L_iA\text{ for every }i\}$ of dimension $\sum_i\dim L_i$.
\item The span of $\Zs_{\Mf}$ is the LoRA-FA space if and only if $L_i=\R^{1\times w}$ for every $i$. This requires $\dim\Mf\ge w$.
\item The bound is attained. For $w=r$, the diagonal core space (VeRA) has $L_i=\R^{1\times r}$ if and only if the row $B_{i:}$ has no zero entry. For any $w$ and any $c\in\R^r$, the rank-one core space $\{cq\T:q\in\R^w\}$ has $L_i=\R^{1\times w}$ if and only if $(Bc)_i\neq0$.
\item Consequently, if $B$ has no zero entry, VeRA on the factors $(B,A)$ is a member of least size, $n+r$ trained numbers, among all members whose span is the LoRA-FA space, so is the rank-one core when $Bc$ has no zero entry.
\end{enumerate}
\end{theorem}
\begin{proof}
(a)
Row $i$ of $\diag(d)BMA$ is $B_{i:}(d_i\,MA)\in L_iA$, so $\Zs_{\Mf}$ lies in the linear space $\mathcal S=\{X:X_{i:}\in L_iA\ \forall i\}$, and 
so does its span: $\spn(\Zs_{\Mf})\subseteq\mathcal S$.
 To show the converse inclusion, take $X\in\mathcal S$ and fix $i$. 
By definition of $\mathcal S$ and $L_i$ we have $X_{i:}=B_{i:}M_iA$ for some $M_i\in\Mf$ (one core for each row $i$).
Let $e_i\in\R^n$ be the $i$-th
vector of the canonical basis.
The matrix $\diag(e_i)$ keeps row $i$ of the
matrix it multiplies and sets all other rows to zero, so
$\diag(e_i)B=e_i\,B_{i:}$ and
\[
\diag(e_i)\,B\,M_i\,A=e_i\,(B_{i:}M_iA)=e_i\,X_{i:} ,
\]
the matrix whose row $i$ equals $X_{i:}$ and whose other rows are zero. Every matrix is the sum of
its rows placed in their positions i.e. $X=\sum_{i=1}^n e_i\,X_{i:}$, so
\[
X=\sum_{i=1}^n\diag(e_i)\,B\,M_i\,A
\]
In conclusion $X$ is a sum of $n$ elements of $\Zs_{\Mf}$, thus $X\in\spn\Zs_{\Mf}$. 

\emph{The dimension.} The linear mapping 
\[
\mathcal S \ni X \mapsto (X_{1:},\dots,X_{n:}) \in L_1A\times\dots\times L_nA 
\]
is injective, since a matrix is determined by its rows.
Moreover it is surjective, since the conditions defining $\mathcal S$ constrain each row separately, so any choice of rows $x_i\in L_iA$ gives the matrix
$\sum_ie_ix_i\in\mathcal S$. Hence it is an isomorphism and
$\dim\mathcal S=\sum_{i=1}^n\dim(L_iA)$. 
It suffices to show that $\dim(L_iA)=\dim L_i$. The linear map
$\phi:\R^{1\times w}\to\R^{1\times m}$, $\phi(v)=vA$, is injective:
if $vA=0$, then $v=v\,AA\T=(vA)A\T=0$, because $A$ has orthonormal rows,
$AA\T=I_w$. An injective linear map preserves dimension, so
$\phi$ restricted to $L_i$ is an isomorphism of $L_i$ onto its image $\phi(L_i)=L_iA$. Thus we conclude that $\dim(L_iA) = \dim(\phi(L_i)) =\dim L_i$. Therefore
\[
\dim\spn\Zs_{\Mf}=\dim\mathcal S=\sum_{i=1}^n\dim L_i .
\]
(b) The LoRA-FA space is $\{X:X_{i:}\in\R^{1\times w}A\ \forall i\}$. By (a) and the injectivity of $v\mapsto vA$, the LoRA-FA space and $\mathcal S$ agree if and only if $L_i=\R^{1\times w}$ for every $i$. The space $L_i$ is the image of the linear map $\Mf \ni M\mapsto B_{i:}M \subset \R^{1\times w}$, so $\dim\Mf \geq \dim L_i$. Hence $L_i=\R^{1\times w}$ requires $\dim\Mf\ge w$.
\newline 
(c) For diagonal $M=\diag(\lambda)$, $B_{i:}M=(B_{i1}\lambda_1,\dots,B_{ir}\lambda_r)$, which ranges over all of $\R^{1\times r}$ if and only if every $B_{ij}\neq0$. For $M=cq\T$, $B_{i:}M=(B_{i:}c)\,q\T$, which ranges over $\R^{1\times w}$ if and only if $B_{i:}c=(Bc)_i\neq0$.
\newline 
(d) By (b) every member whose span is the LoRA-FA space trains at least $n+w$ numbers, and by (c) these two members train exactly $n+w$ (with $w=r$ for VeRA).
\end{proof}

\subsection{Parameters, initialisation and cost}
Per layer full core \zb{} trains $n+r^2$ numbers: $d$ and $M$. The factors $B$ and $A$ are frozen. They can be shared by every layer with the same output (for $B$) or input (for $A$) dimension and regenerated from a random seed. Our default initialisation is $d=\one$, $M=0$, so that $\Delta W=0$ and the fine-tuned network starts exactly at the pretrained one. For an input $x$,
\begin{equation}\label{eq:forward}
\Delta W x=d\odot\big(B(M(Ax))\big),
\end{equation}
which costs $O(mr+r^2+nr)$ operations, the same order as LoRA. The backward pass needs only $z_t=Ax_t\in\R^r$ and the output gradients $\frac{\partial L}{\partial y_t}$ 
(see Eq.~\ref{eq:grad} and Proposition~\ref{prop:grad}), so the activation memory that it needs is that of LoRA-FA. After training, $\Delta W$ is added to $W$ and inference costs nothing extra.

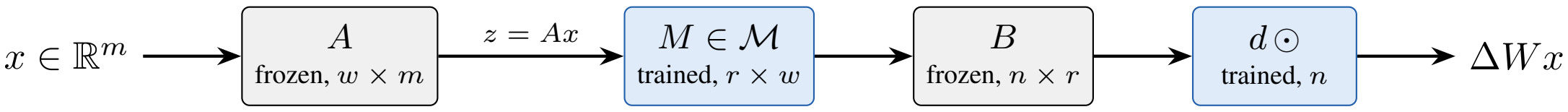
\begin{figure}[t]
\centering
\begin{tikzpicture}[
  node distance=7mm and 9mm,
  box/.style={draw,rounded corners=2pt,minimum height=9mm,minimum width=15mm,align=center,font=\small},
  frozen/.style={box,fill=black!6},
  train/.style={box,fill=cZB!15,draw=cZB!80!black},
  arr/.style={-{Stealth[length=2.2mm]},thick}]
\node (x) {$x\in\R^m$};
\node[frozen,right=of x] (A) {$A$\\[-1pt]{\scriptsize frozen, $w\times m$}};
\node[train,right=17mm of A] (M) {$M\in\Mf$\\[-1pt]{\scriptsize trained, $r\times w$}};
\node[frozen,right=of M] (B) {$B$\\[-1pt]{\scriptsize frozen, $n\times r$}};
\node[train,right=of B] (Z) {$d\,\odot$\\[-1pt]{\scriptsize trained, $n$}};
\node[right=of Z] (y) {$\Delta W x$};
\draw[arr] (x) -- (A);
\draw[arr] (A) -- node[above,font=\scriptsize]{$z=Ax$} (M);
\draw[arr] (M) -- (B);
\draw[arr] (B) -- (Z);
\draw[arr] (Z) -- (y);
\end{tikzpicture}
\caption{A member of the \ggca{} family applied to an input $x$. 
Only the core $M$ and the per-neuron gains $d$ are trained. 
The frozen matrices can be shared across all layers of the same shape, and only $z=Ax$, with $w$ entries, needs to be stored for the backward pass.}
\label{fig:diagram}
\end{figure}
\section{Geometry of the reachable set}
\label{sec:geometry}

Throughout, $B\in\R^{n\times r}$ has orthonormal columns, $A\in\R^{r\times m}$ has orthonormal rows, $\So$ is the FFC subspace (Eq.~\ref{eq:S0}), and
\[
\Zs=\{\diag(d)\,B\,M\,A:\ d\in\R^n,\ M\in\R^{r\times r}\}
\]
is the set of updates \zb{} can reach.

\subsection{Degrees of freedom and redundancy}
We impose additional mild assumption on $B$ that says that $\im(B)$ is not aligned with the coordinate axes. 
\begin{assumption}[Generic position]\label{ass:G}
The only diagonal matrices $\Lambda$ with $\Lambda\im(B)\subseteq\im(B)$ are the multiples of the identity.
\end{assumption}

\begin{lemma}\label{lem:generic}
Let $0<r<n$ and suppose that every $r$ rows of $B$ are linearly independent. Then Assumption~\ref{ass:G} holds. In particular this is the case with probability one for a random orthonormal $B$ obtained by orthonormalizing a Gaussian matrix through Gram-Schmidt or QR orthonormalization. I.e. the probability of generating a Gaussian matrix which violates Generic position assumption after orthonormalization is 0~\cite{mezzadri2007random}. 
\end{lemma}
\begin{proof}
We separately prove cases $n\ge2r$ and $n<2r$. 
\newline 
First let $n\ge2r$ and $V=\im(B)$, and let $\Lambda$ be diagonal but not a multiple of $I$. Without loss of generality group the coordinates into blocks $E_1,\dots,E_k$ ($k\ge2$) on which $\Lambda$ takes the distinct values $\lambda_1,\dots,\lambda_k$. The Lagrange polynomial $p_j(\Lambda)=\prod_{l\neq j}(\Lambda-\lambda_lI)/(\lambda_j-\lambda_l)$ is the diagonal $0/1$ matrix that keeps block $E_j$ and zeroes the others. 
If $V=\im(B)$ is invariant under $\Lambda$, then by induction $\Lambda^\ell V\subseteq V$ for every $\ell\ge0$, and since $V$ is a linear subspace, $\sum_\ell a_\ell\Lambda^\ell v\in V$ for every $v\in V$; that is, $p(\Lambda)V\subseteq V$ for every polynomial $p$. In particular $p_j(\Lambda)V\subseteq V$. Since $\sum_jp_j(\Lambda)=I$, every $v\in V$ splits into the pieces $p_j(\Lambda)v\in V$, each supported on one block.
 
Some block $E_j$ carries a nonzero vector $v=Bc\in V$ (with $c\neq0$). The rows of $B$ outside $E_j$ then satisfy $B_{E_j^c}\,c=0$, so by the assumption that every $r$ rows of B are linearly independent this gives  $|E_j^c|<r$, that is $|E_j|>n-r\ge n/2$. Hence, it is impossible that two different blocks both have more than $n/2$ coordinates. In conclusion only one block carries nonzero vectors of $V$, and $V\subseteq\R^{E_j}$: all rows of $B$ outside $E_j$ (there is at least one, since $k\ge2$) are zero. Any $r$ rows that include a zero row have rank below $r$ - a contradiction with the assumption on linear independence of every $r$ rows of $B$.

Now let $n<2r$ and $V=\im(B)$. A diagonal $\Lambda$ is symmetric, so $\Lambda V\subseteq V$ implies $\Lambda V^\perp\subseteq V^\perp$, i.e. for $x\in V^\perp$ and $v\in V$, $\ip{\Lambda x}{v}=\ip{x}{\Lambda^T v}=\ip{x}{\Lambda v}=0$. 
Let the columns of $B'\in\R^{n\times(n-r)}$ be an orthonormal basis of $V^\perp$, so
$Q=[B\ B']$ is orthogonal (due to $B$ having orthonormal columns). Fix a set $I$ of $r$ rows. After permuting rows so that $I$
comes first (which keeps $Q$ orthogonal), write
$Q=\left(\begin{smallmatrix}P&R\\S&T\end{smallmatrix}\right)$ with $P=B_{I:}$ and
$T=B'_{I^c:}$. The blocks of $QQ\T=I_n$ give $PS\T+RT\T=0$ and $SS\T+TT\T=I_{n-r}$, so
$Q\left(\begin{smallmatrix}I_r&S\T\\0&T\T\end{smallmatrix}\right)
=\left(\begin{smallmatrix}P&0\\S&I_{n-r}\end{smallmatrix}\right)$, and taking
determinants gives $\det B'_{I^c:}=\pm\det B_{I:}$ (which is the Jacobi's complementary minor
identity~\cite{horn2012matrix}). Since every set of $n-r$ rows is the complement of a set of $r$ rows, every
$n-r$ rows of $B'$ are independent, and $n>2(n-r)$. The first case, applied to $B'$, shows that  $\Lambda$ is the multiple of $I$. 
\newline 
For the Gaussian construction, let $G\in\R^{n\times r}$ have i.i.d.\ standard normal entries, and let $B=GM$ with an invertible $M\in\R^{r\times r}$ such that $B\T B=I_r$. Gram--Schmidt and QR orthonormalisation give $M=R^{-1}$, where $G=QR$ with $R$ upper triangular; the symmetric orthonormalisation gives $M=(G\T G)^{-1/2}$. Both exist when $G$ has full column rank. Since $M$ is invertible, for every set $S$ of rows $B_{S:}=G_{S:}M$ and $\operatorname{rank}B_{S:}=\operatorname{rank}G_{S:}$, whichever $M$ is used.
For a fixed $S$ with $|S|=r$, $\det G_{S:}$ is a polynomial in the i.i.d.\ Gaussian
entries of $G_{S:}$ that is not identically zero, so it vanishes with probability zero.
Hence, with probability one every $r$ rows of $G$ (and so of $B$), are linearly independent. In particular $G$ has full column rank, so $B$ is well defined.
\end{proof}

\begin{figure}[!htbp]
\centering
\begin{tikzpicture}[font=\scriptsize]
  \draw[arr,black!60] (0,0) -- (2.9,0) node[below left] {scale of $d$};
  \draw[arr,black!60] (0,0) -- (0,2.1) node[above right] {scale of $M$};
  \draw[cZB!85!black,line width=0.9pt,domain=0.42:2.7,samples=60] plot (\x,{0.8/\x});
  \foreach \px in {0.7,1.25,2.1}{\fill[cZB!85!black] (\px,{0.8/\px}) circle (1.5pt);
    \draw[-{Stealth[length=1.4mm]},black!45] (\px,{0.8/\px}) to[bend left=12] (4.3,1.1);}
  \node[anchor=south west] at (0.72,1.15) {$(d,M)$};
  \node[anchor=north west] at (2.15,0.36) {$(cd,M/c)$};
  \fill (4.3,1.1) circle (1.8pt) node[right,align=left] {one update\\$\Delta W=ZBMA$};
  \def\u{0.15}
  \node[anchor=west] at (0,-0.55) {exact split of the trained numbers (example $n{=}12$, $r{=}3$):};
  \foreach \yy/\lab/\a/\b/\c in {-0.95/{LoRA-FA, $nr$}/27/9/0, -1.35/{\zb{}, $n{+}r^2$}/11/9/1, -1.75/{VeRA, $n{+}r$}/11/3/1}{
    \node[anchor=east] at (1.9,\yy) {\lab};
    \fill[cZB!50] (1.95,{\yy-0.13}) rectangle ++({\a*\u},0.26);
    \fill[cGC!70] ({1.95+\a*\u},{\yy-0.13}) rectangle ++({\b*\u},0.26);
    \fill[black!30] ({1.95+(\a+\b)*\u},{\yy-0.13}) rectangle ++({\c*\u},0.26);}
  \fill[cZB!50] (0,-2.27) rectangle ++(0.25,0.18); \node[anchor=west] at (0.27,-2.18) {subspace motion};
  \fill[cGC!70] (2.2,-2.27) rectangle ++(0.25,0.18); \node[anchor=west] at (2.47,-2.18) {maps};
  \fill[black!30] (3.4,-2.27) rectangle ++(0.25,0.18); \node[anchor=west] at (3.67,-2.18) {redundant};
\end{tikzpicture}
\caption{\Cref{thm:dof} and \cref{cor:member-dof} (degrees of freedom).
Top: at regular points, the only redundancy in \zb{} is the rescaling $(d,M)\mapsto(cd,M/c)$. 
The same update is given only by parameters lying on one such curve. 
\zb{} has $n+r^2-1$ degrees of freedom, a member with core space $\Mf$ has $n+\dim\Mf-1$ and VeRA has $n+r-1$. 
This result assumes generic position, which holds with probability one for random orthonormal factors (\cref{lem:generic}). 
Bottom: using the orbit dimension (\cref{lem:orbitdim}), the trained numbers split exactly into $n-1$ directions of subspace motion and the map dimension. 
LoRA-FA uses $r(n-r)$ numbers on moving freely its subspace in $\Gr(r,n)$ (\cref{lem:grass}). 
Hence, incorporating the gains with frozen factor $B$ is the cheapest way to move a subspace.
}
\label{fig:p-dof}
\end{figure}
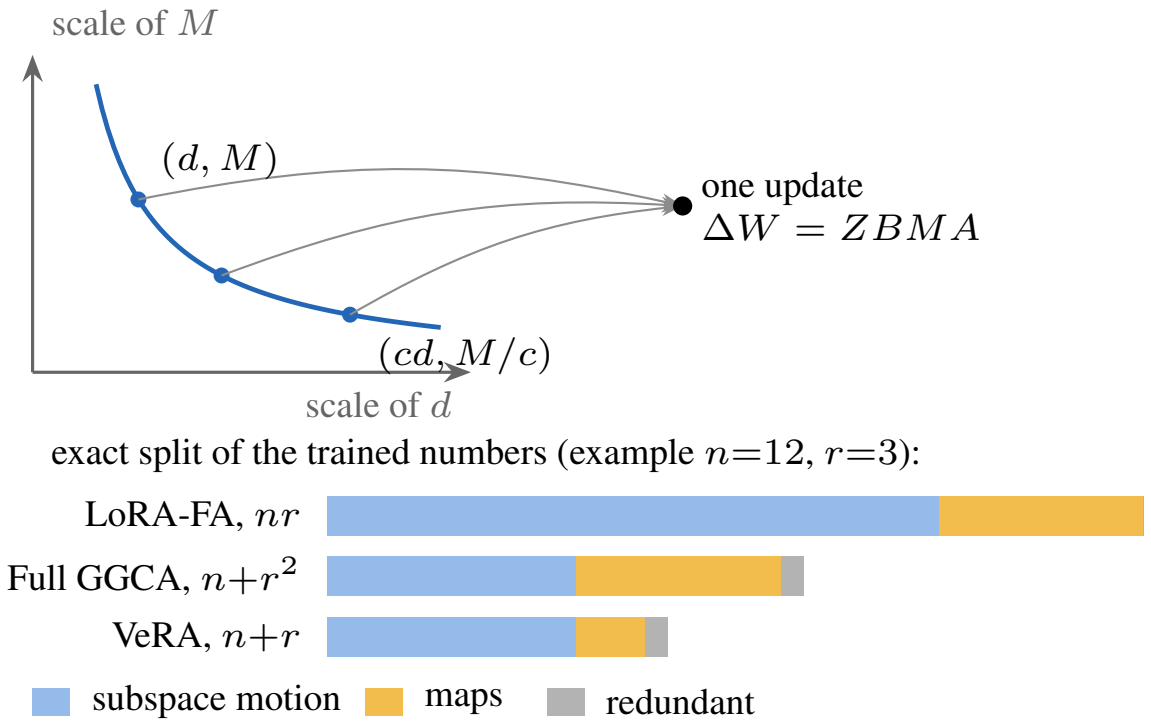

\begin{theorem}[Degrees of freedom]\label{thm:dof}
Suppose Assumption~\ref{ass:G} holds. At every $(d,M)$ with all $d_i\neq0$ and $M$ invertible, the kernel of the Jacobian of $(d,M)\mapsto ZBMA$ is the line $\{t\,(d,-M):t\in\R\}$. Hence \zb{} has $n+r^2-1$ degrees of freedom, and its only redundancy is the rescaling $(d,M)\mapsto(cd,M/c)$. Globally, if $ZBMA=Z'BM'A$ with all $d_i,d'_i\neq0$ and $M,M'$ invertible, then $d'=cd$ and $M'=M/c$ for some $c\neq0$.
\end{theorem}
\begin{proof}
The directional derivative of mapping $(d,M)\mapsto ZBMA$ at $(d,M)$ in the direction of $(d',M')$ is $Z'BMA+ZBM'A$. If $Z'BMA+ZBM'A=0$ then $Z'BMAA^T+ZBM'AA^T=Z'BM+ZBM'=0$, 
so $Z'BM=-ZBM'$, and this implies $(Z^{-1}Z')B=-B(M'M^{-1})$. 
Let $\Lambda=Z^{-1}Z'$, then $\Lambda \im(B) \subseteq \im(B)$. By assumption~\ref{ass:G} we have $\Lambda=tI$, that is $d'=td$. Then $tB=-BM'M^{-1}$ 
and consequently $tM=tB^TBM= B^T(tB)M =B^T(-BM'M^{-1})M= -M'$. Conversely, substituting in the Jacobian one can see that every $t(d,-M)$ is in its kernel. The global statement is proved the same way.
\end{proof}

The same argument counts the degrees of freedom of every member of the family.
\begin{corollary}[Degrees of freedom of a member]\label{cor:member-dof}
Suppose Assumption~\ref{ass:G} holds, let $A\in\R^{w\times m}$ have orthonormal rows, and let $\Mf\subseteq\R^{r\times w}$ be a linear space.
At every $(d,M)$ with all $d_i\neq0$ and $M\in\Mf$ of full row rank $r$, the member $\Zs_{\Mf}$ has exactly $n+\dim\Mf-1$ degrees of freedom, and its only redundancy is $(d,M)\mapsto(cd,M/c)$. 
In particular VeRA on orthonormal factors, at points with all $d_i$ and $\lambda_k$ non-zero, has $n+r-1$.
The rank-one core space $\{cq\T\}$ with $Bc$ free of zero entries is the member with $r=1$ and output factor $Bc/\norm{Bc}$, for which Assumption~\ref{ass:G} holds.
\end{corollary}
\begin{proof}
If $Z'BMA+ZBM'A=0$ with $M'\in\Mf$, multiply on the right by $A\T$ and then by a right inverse $M^+=M\T(MM\T)^{-1}$ of $M$ ($MM^+=I_r$), and on the left by $Z^{-1}$: $(Z^{-1}Z')B=-BM'M^+$. So $Z^{-1}Z'$ maps $\im(B)$ into itself and equals $tI$ by \ref{ass:G}, that is $d'=td$. Then $ZB(tM+M')=0$, and since $ZB$ has independent columns, $M'=-tM$, which lies in $\Mf$. Conversely, every $t(d,-M)$ is in the kernel. So the kernel of the Jacobian is the line $\{t(d,-M):t\in\R\}$, and the member has $n+\dim\Mf-1$ degrees of freedom. For the rank-one core, a diagonal $\Lambda$ with $\Lambda Bc\parallel Bc$ is a multiple of $I$ because $Bc$ has no zero entry, so \ref{ass:G} holds for the one-column factor $Bc/\norm{Bc}$.
\end{proof}

\subsection{Rank-one updates}

\begin{figure}[!htbp]
\centering
\begin{tikzpicture}[font=\scriptsize]
  \def\bw{0.16}\def\bs{0.22}\def\sc{0.72}
  \foreach \xo/\col/\vals in {0/black!40/{0.8,-0.5,0.6,0.35,-0.9,0.7,-0.45,0.5},
                              2.35/cZB!65/{0.6,-1.1,-0.5,1.3,-0.3,-0.8,-1.0,-0.5},
                              4.7/cGP!70/{0.48,0.55,-0.30,0.455,0.27,-0.56,0.45,-0.25}}{
    \draw[black!50] ({\xo-0.05},0) -- ({\xo+1.8},0);
    \foreach \v [count=\i] in \vals {\fill[\col] ({\xo+(\i-1)*\bs},0) rectangle ++(\bw,{\sc*\v});}}
  \node[align=center] at (0.85,1.4) {$Bc$\\frozen, no zero entry};
  \node[align=center] at (3.2,1.4) {$d=u\oslash(Bc)$\\trained gains};
  \node[align=center] at (5.55,1.4) {$u$\\any output vector};
  \node at (2.05,0) {$\odot$};
  \node at (4.4,0) {$=$};
  \node[anchor=north,align=center] at (3.3,-0.95) {$\diag(d)\,B\,(cq\T)\,A=(d\odot Bc)\,(q\T A)=u\,v\T$\\for every $u\in\R^n$ and every $v=A\T q\in\rowsp(A)$};
\end{tikzpicture}
\caption{\Cref{prop:rankone} (the rank-one updates of \zb{} are those of LoRA-FA). 
Consider a rank-one core $cq\T$ such that $Bc$ has no zero entries. 
The core selects any input direction $v=A\T q$ in the window, while the gains rescale the frozen vector $Bc$ coordinate by coordinate to produce any output vector $u$. 
Thus, \zb{} and even the rank-one core member with $n+r$ numbers, contains every rank-one update of LoRA-FA. 
This result applies directly to factual editing: for rank-one updates, the gains turn the frozen output
subspace into a completely free output vector.}
\label{fig:p-rankone}
\end{figure}
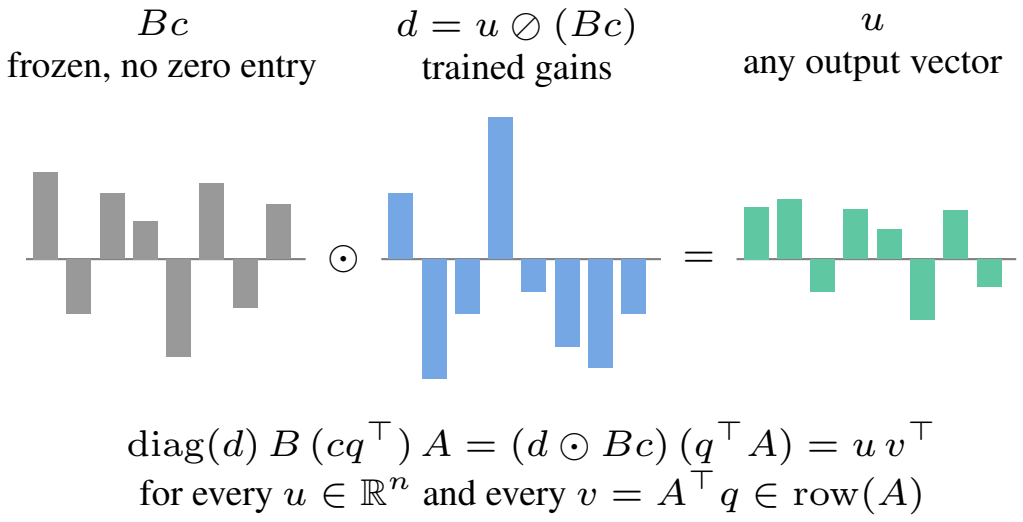

\begin{proposition}[The rank-one updates of \zb{} are those of LoRA-FA]\label{prop:rankone}
Suppose there is $c\in\R^r$ such that $Bc$ has no zero entry (true for almost every $c$ when no row of $B$ is zero). Then for every $u\in\R^n$ and every $q\in\R^r$ the matrix $u\,(q\T A)$, of rank at most one, belongs to $\Zs$, and already to the rank-one core member $\{\diag(d)Bcq\T A\}$. Conversely, every update of $\Zs$ of rank one has this form. So the rank-one updates of \zb{} are exactly the rank-one updates of LoRA-FA, $\{uv\T:0\neq u\in\R^n,\ 0\neq v\in\rowsp(A)\}$.
\end{proposition}
\begin{proof}
Take any $u\in\R^n$, $q\in\R^r$ and let $M=cq\T$, $d=u\oslash(Bc)$, where $\oslash$ is the Hadamard entry-wise division. Then $ZBMA=(d\odot Bc)\,q\T A=u\,q\T A$. Conversely, a rank-one update of $\Zs$ is a rank-one element $FA$ of the LoRA-FA space, so $\rank F=1$, $F=uq\T$ and $FA=u(q\T A)$.
\end{proof}

\paragraph{The role of the core.} For fixed $d$ with $\rank(ZB)=r$, restricting the core to a linear subspace $\mathcal C$ of $r\times r$ matrices allows an update subspace of dimension $\dim\mathcal C$, because $M\mapsto ZBMA$ is injective. A full core provides $r^2$ while a diagonal core $r$ dimensions. A frozen core ($M=I$) allows a single update and no core degrees of freedom. If $\rank(ZB)<r$, the linear image can have smaller dimension. Written as a sum of rank-one pieces,
\begin{equation}\label{eq:blocks}
\Delta W=\sum_{k=1}^{r}\sum_{j=1}^{r}M_{kj}\,(d\odot B_{:k})\,A_{j:},
\end{equation}
the core holds the coefficients of $r^2$ building blocks: it decides which input direction $A_{j:}$ feeds which output pattern $d\odot B_{:k}$. A diagonal core keeps only the $r$ blocks with $k=j$, whose pairing was fixed by the random draw.

\section{The Grassmannian view: perturbing a fixed subspace}
\label{sec:grassmann}

The reachability problem of the main text asks where a perturbed frozen-factor update
can write.  The image of an update is a subspace, so we treat subspaces as
points of a space of their own and describe how the gains of \ggca{} move the
frozen output subspace $\im(B)$.

\subsection{Subspaces as points: Grassmannians}
\begin{definition}[Grassmannian]
$\Gr(k,n)$ is the set of all $k$-dimensional linear subspaces of $\R^n$. A subspace $V$ is represented by any matrix $X\in\R^{n\times k}$ with independent columns and $\im(X)=V$. The matrices $XG$ with $G\in\R^{k\times k}$ invertible represent the same subspace.
\end{definition}

\begin{lemma}[Subspaces near $V$ are graphs]\label{lem:chart}
Let $V\subseteq\R^n$ be a $k$-dimensional subspace and $\Pj_V$ the orthogonal projector onto $V$.
\begin{enumerate}[label=(\alph*),leftmargin=2em]
\item If $W$ is a $k$-dimensional subspace with $W\cap V^\perp=\{0\}$, the restriction $\Pj_V|_W\colon W\to V$ is a bijection. Moreover, $W$ is the \emph{graph} of a linear map from $V$ to $V^\perp$:
\[
W=\{\,v+A_Wv : v\in V\,\},\qquad A_W=(I-\Pj_V)\,(\Pj_V|_W)^{-1}\in\Hom(V,V^\perp),
\]
so that $A_Wv$ is the $V^\perp$-component of the unique $w\in W$ with $\Pj_Vw=v$. No other linear map $A\colon V\to V^\perp$ has graph $W$.
\item Conversely, the graph of every $A\in\Hom(V,V^\perp)$ is a $k$-dimensional subspace that meets $V^\perp$ only in $0$. In particular $A_V=0$ for $A=0$.
\end{enumerate}
\end{lemma}
\begin{proof}
At first we show that $\Pj_V|_W$ is injective. If $w\in W$ and $\Pj_Vw=0$, then $w\in\ker\Pj_V=V^\perp$, so $w\in W\cap V^\perp=\{0\}$. $\Pj_V|_W$ is also bijective as an injective linear map between two spaces of the same dimension $k$, with a linear inverse $(\Pj_V|_W)^{-1}\colon V\to W$.
\newline 
Next we show that $W$ is a graph. For $v\in V$ let $w=(\Pj_V|_W)^{-1}v\in W$, so that $\Pj_Vw=v$. We can rewrite $w$ as $w=\Pj_Vw+(I-\Pj_V)w=v+A_Wv$, where $A_Wv=(I-\Pj_V)w\in V^\perp$. Since $\Pj_V|_W$ is bijective then with $v$ running over $V$, $w$ runs over all of $W$, so $W=\{v+A_Wv:v\in V\}$.
\newline 
In order to show the uniqueness of the graph representation let $A\colon V\to V^\perp$ be linear with graph $W$. For $v\in V$ the point $v+Av$ lies in $W$, and $\Pj_V(v+Av)=v$ because $Av\in V^\perp$. By injectivity of $\Pj_V|_W$ we have $v+A_Wv=v+Av$, so $Av=A_Wv$ for every $v$.
\newline 
Conversely, assume that for $A\in\Hom(V,V^\perp)$ the map $g\colon v\mapsto v+Av$ is linear, and $\Pj_V\,g(v)=v$, so $g$ is injective and its image has dimension $k$. If $g(v)\in V^\perp$, then $v=\Pj_Vg(v)=0$ and $g(v)=0$. For $A=0$ the graph is $V$ itself, so $A_V=0$
\end{proof}

\begin{definition}[Velocity of a moving subspace]\label{def:velocity}
Let $W(t)$ be a curve of $k$-dimensional subspaces of $\R^n$ with $W(0)=V$ and $W(t)\cap V^\perp=\{0\}$ for all sufficiently small $|t|$, and let
 $A(t)=A_{W(t)}$, so that $A(0)=0$.
If $A(t)$ is differentiable at $t=0$, the \emph{velocity} of $W(t)$ at $t=0$ is
$\dot A(0)\in\Hom(V,V^\perp)$.
\end{definition}

Thus $\dot A(0)v$ is the rate at which the point of $W(t)$ lying over $v\in V$ moves
away from $V$. The motion inside $V$ does not change the subspace.
In the language of manifolds, $W\mapsto A_W$ is the standard chart of the
Grassmannian of $k$-dimensional subspaces at $V$~\cite{absil2008optimization,edelman1998geometry}, and $\dot A(0)$ is the tangent
vector of the curve $W(t)$ in this chart.

\begin{lemma}[How a subspace moves]\label{lem:grass}
Let $X(t)$ be a smooth curve of $n\times k$ matrices with independent columns,
$V=\im X(0)$ and $\Pj_V$ the orthogonal projector onto $V$. The velocity
(Definition~\ref{def:velocity}) of $\im X(t)$ at $t=0$ is the linear map
\[
V\to V^\perp,\qquad v\mapsto(I-\Pj_V)\,\dot X\,X^+v ,
\]
where $X=X(0)$, $\dot X=\dot X(0)$ and $X^+=(X\T X)^{-1}X\T$. It does not change
when $X(t)$ is replaced by $X(t)G(t)$ with $G(t)$ a smooth curve of invertible
$k\times k$ matrices. The possible velocities form the space $\Hom(V,V^\perp)$ of
all linear maps from $V$ to $V^\perp$, of dimension $k(n-k)$. A velocity is zero
if and only if the columns of $\dot X$ lie in $V$.
\end{lemma}
\begin{proof}
For simplicity let us write $X=X(0)$, $\dot X=\dot X(0)$ and $V=\im X$. Since $X$ has independent columns, $X\T X$ is invertible and $X^+=(X\T X)^{-1}X\T$ is a well defined pseudoinverse~\cite{karpowiczstrang2026generalized, karpowiczstrang2023pseudoinverse}. To see this, we show that (i) $X^+X=(X\T X)^{-1}X\T X=I_k$, hence $X^+(Xc)=c$ for every $c\in\R^k$. (ii) $XX^+$ is a projector matrix $XX^+=\Pj_V$. The matrix $P=X(X\T X)^{-1}X\T$ is symmetric and idempotent since $P^2=X(X\T X)^{-1}(X\T X)(X\T X)^{-1}X\T=P$, and its image is $V$. The inclusion $\im P\subseteq\im X$ follows from definition of $P$, while $PX=X$ gives $\im X\subseteq\im P$. The conclusion from the fact that a symmetric idempotent matrix is the orthogonal projector onto its image. (iii) $(I-\Pj_V)X=0$ since $(I-\Pj_V)X=X-XX^+X=0$.
\newline 
Now let $C(t)=X^+X(t)\in\R^{k\times k}$. Then $C(0)=I_k$ by (i). The determinant of $C(t)$ is continuous in $t$ and equals $1$ at $t=0$, so by Local Diffeomorphism Theorem~\cite{lee2012smooth} the exists $\delta>0$ such that $C(t)$ is invertible for $|t|<\delta$. Define $\tilde X(t):=X(t)\,C(t)^{-1}$. Its columns are combinations of the columns of $X(t)$ and since $C(t)^{-1}$ is invertible we have $\im\tilde X(t)=\im X(t)$. Then by identity (ii),
\[
\Pj_V\tilde X(t)=XX^+X(t)\,C(t)^{-1}=X\,C(t)\,C(t)^{-1}=X .
\]
Let $E(t)=\tilde X(t)-X$, then $\Pj_VE(t)=X-\Pj_VX=0$, so every column of $E(t)$ lies in $V^\perp$. Define $A(t)\colon V\to V^\perp$ by $A(t)v:=E(t)\,X^+v$. For $v=Xc\in V$, from (i) we have $X^+v=c$ and
\[
\tilde X(t)c=Xc+E(t)c=v+A(t)v .
\]
As $c$ runs over $\R^k$, $v=Xc$ runs over $V$ and $\tilde X(t)c$ runs over $\im\tilde X(t)=\im X(t)$. Therefore $\im X(t)=\{v+A(t)v:v\in V\}$ is the graph of $A(t)$. By \cref{lem:chart}(b) it meets $V^\perp$ only in $0$ and by the uniqueness in \cref{lem:chart}(a), $A(t)=A_{\im X(t)}$. At $t=0$, $\tilde X(0)=X$, so $A(0)=0$. Since $X(t)$ and $C(t)^{-1}$ are smooth in $t$ then $A(t)$ is smooth as well.
\newline 
Differentiating $C(t)\,C(t)^{-1}=I_k$ gives $\dot C(t)C(t)^{-1}+C(t)\frac{d}{dt}(C(t)^{-1})=0$, so $\frac{d}{dt}C(t)^{-1}=-C(t)^{-1}\dot C(t)C(t)^{-1}$; at $t=0$ this is $-\dot C(0)=-X^+\dot X$. By the product rule and (ii) 
\[
\dot{\tilde X}(0)= \frac{d}{dt}(X(t)\,C(t)^{-1})|_{t=0} = \dot X\,C(0)^{-1}+X\big(-X^+\dot X\big)=\dot X-\Pj_V\dot X=(I-\Pj_V)\,\dot X .
\]
Since $\dot E(0)=\dot{\tilde X}(0)$, the velocity of \cref{def:velocity} is
\[
\dot A_{im X(0)}v = \dot A(0)v=\dot E(0)\,X^+v=(I-\Pj_V)\,\dot X\,X^+v\qquad(v\in V).
\]
In conlusion the change of basis $C(t)^{-1}$ removes exactly the part $\Pj_V\dot X=X(X^+\dot X)$ of $\dot X$, which only moves the columns of $X$ inside $V$. So the subspace is moved only by $(I-\Pj_V)\dot X$.
\newline 
In order to show the independence of the basis note that for every $t$ we have $\im\big(X(t)G(t)\big)=\im X(t)$, so both curves define the same curve of subspaces, the same $A(t)$ and by \cref{def:velocity} the same velocity. The formula confirms this. Write $G=G(0)$ and $\dot G=\dot G(0)$. The curve $X(t)G(t)$ has the value $XG$ at $t=0$, whose image is $V$ (so the projector is still $\Pj_V$), and the derivative $\dot XG+X\dot G$. Moreover
\[
(XG)^+=\big(G\T X\T XG\big)^{-1}G\T X\T=G^{-1}(X\T X)^{-1}(G\T)^{-1}G\T X\T=G^{-1}X^+ ,
\]
so, using (iii) we have,
\[
(I-\Pj_V)\,\frac{d}{dt}(XG)\,(XG)^+ = (I-\Pj_V)\,(\dot XG+X\dot G)\,(XG)^+=
\]
\[
=(I-\Pj_V)\,\dot X\,GG^{-1}X^+ +(I-\Pj_V)X\,\dot G\,G^{-1}X^+=(I-\Pj_V)\,\dot X\,X^+ .
\]
\newline
By \cref{def:velocity}, every velocity lies in $\Hom(V,V^\perp)$. Conversely, let $H\in\Hom(V,V^\perp)$, let $HX$ be the $n\times k$ matrix whose columns are the images under $H$ of the columns of $X$, and let $X(t)=X+tHX$. For any $c$ with $Xc\neq0$ we have  $\Pj_VX(t)c=Xc+t\,\Pj_VH(Xc)=Xc\neq0$, because $H(Xc)\in V^\perp$. So $X(t)c\neq0$ as well, which means that the columns of $X(t)$ are independent for every $t$. The image of $X(t)$ is $\{Xc+tH(Xc)\}=\{v+tHv:v\in V\}$, which is the graph of $tH$, so $A(t)=tH$ and the velocity is $H$. Choosing orthonormal bases of $V$ ($k$ vectors) and of $V^\perp$ ($n-k$ vectors) provides identification of $\Hom(V,V^\perp)$ with the $(n-k)\times k$ matrices, so its dimension is $k(n-k)$.
\newline 
For $v=Xc$, from (i) we have that $(I-\Pj_V)\,\dot X\,X^+v=(I-\Pj_V)\,\dot X\,c$ and $v$ runs over $V$ as $c$ runs over $\R^k$. Hence the velocity is $0$ if and only if $(I-\Pj_V)\dot Xc=0$ for all $c$, so $\Pj_V\dot X=\dot X$ - which means that every column of $\dot X$ lies in $V$.
\end{proof}

\begin{remark}[Dimension of a family of subspaces]\label{rem:famdim}
Let a family of subspaces be given by a smooth map $\theta\mapsto V(\theta)=\im X(\theta)$, where $\theta$ runs over an open set $\Theta\subseteq\R^p$ of parameters described by polynomial inequalities (such as the gains $d$ with all $d_i\neq0$) and every $X(\theta)\in\R^{n\times k}$ has independent columns.
A \emph{parameter velocity} at $\theta$ is a direction $\dot\theta\in\R^p$ in which the parameters are changed along the line $t\mapsto\theta+t\dot\theta$. Along this line the representing matrix moves with velocity $\dot X=\frac{d}{dt}X(\theta+t\dot\theta)\big|_{t=0}$ and Lemma~\ref{lem:grass} turns this into the velocity of the subspace,
\[
\Phi_\theta(\dot\theta)=\Big(v\mapsto(I-\Pj_{V(\theta)})\,\dot X\,X(\theta)^+v\Big)\in\Hom\big(V(\theta),V(\theta)^\perp\big),
\]
which depends linearly on $\dot\theta$. The \emph{dimension} of the family is the largest rank of $\Phi_\theta$ over $\theta\in\Theta$: the number of independent directions in which changing the parameters moves the subspace. We note that the map $\Phi_d$ in the proof of Lemma~\ref{lem:orbitdim} is exactly this map for the orbit $d\mapsto ZV$.
\emph{The family of subspaces is a smooth piece of $\Gr(k,n)$ of that dimension.} Let $\rho$ be the largest rank, attained at $\theta_0$. Near $\theta_0$ the rank stays equal to $\rho$. 
A smooth map of constant rank $\rho$ in suitable coordinates can be presented as  $(x_1,\dots,x_p)\mapsto(x_1,\dots,x_\rho,0,\dots,0)$ (see also the rank theorem \citealp[Thm.~4.12]{lee2012smooth}). Hence near $\theta_0$ the family traces out a smooth $\rho$-dimensional surface inside $\Gr(k,n)$. The number does not depend on the parameterization.
\end{remark}

\subsection{The gains act as a torus}
Let $\Dn$ be the linear space of all diagonal $n\times n$ matrices and $\Dn^\times\subset\Dn$ be the group of the invertible ones - the so-called \emph{diagonal torus}. 
An invertible diagonal $Z$ rescales the $n$ coordinate axes by non-zero factors and maps every $k$-dimensional subspace $V$ to a $k$-dimensional subspace $ZV$, so $\Dn^\times$ acts on $\Gr(k,n)$ by $V\mapsto ZV$. The \emph{orbit} of $V$ is the set $\{ZV:\ Z\in\Dn^\times\}$ of all subspaces obtained from $V$ by rescaling the coordinates. The diagonal matrices $\Lambda\in\Dn$ (invertible or not) with $\Lambda V\subseteq V$ form a linear subspace of $\Dn$, which we call the \emph{stabilizer} of $V$. 
The stabilizer collects the rescalings that do not move $V$.
In the language of Lie groups, the set of invertible $Z$ with $ZV=V$ form the stabilizer subgroup of $V$ and our stabilizer of $V$ is its Lie algebra - both have the same dimension. 
For example, if $V$ is spanned by some of the coordinate vectors $e_i$ then every diagonal matrix preserves it and the stabilizer is the whole $\Dn$, while the orbit is the single point - $V$.
If $V$ is the line through vector $\one$ then only the multiples of $I$ preserve it, so its orbit consists of the lines through all vectors without zero entries and form a $(n-1)$-dimensional family. 
This is a classical action of the diagonal torus on a Grassmannian~\cite{ggms1987}.

\begin{lemma}[Dimension of an orbit]\label{lem:orbitdim}
The orbit of $V$ has dimension $n-s$, where $s$ is the dimension of the stabiliser of $V$. In particular it has dimension $n-1$ if the only diagonal matrices $\Lambda$ with $\Lambda V\subseteq V$ are the multiples of $I$.
\end{lemma}
\begin{proof}
Let $X_V\in\R^{n\times k}$ have independent columns with $\im X_V=V$. The orbit is the family $d\mapsto ZV=\im(ZX_V)$, $Z=\diag(d)$ over the open set of all $d\in\R^n$ with every $d_i\neq0$. 
For such $d$ the columns of $ZX_V$ are linearly independent. 
Let $\mathcal D_V=\{\Lambda\in\Dn:\Lambda V\subseteq V\}$ be the stabiliser and $s=\dim\mathcal D_V$. 
\newline 
Fix $d$ and a direction $d'\in\R^n$, $Z'=\diag(d')$  and apply \cref{lem:grass} to $X(t)=(Z+tZ')X_V$, for which $X(0)=ZX_V$ and $\dot X(0)=Z'X_V$. The velocity of the space $ZV$ is the map $ZV \ni v\mapsto(I-\Pj_{ZV})\,Z'X_V\,(ZX_V)^+v$. 
For $v=ZX_Vc$ we have $(ZX_V)^+v=c$ and $X_Vc=Z^{-1}v$, so the velocity is
\[
v\mapsto(I-\Pj_{ZV})\,\Lambda\,v\quad(v\in ZV),\qquad \text{with } \qquad \Lambda=Z'Z^{-1}=\diag(d'_1/d_1,\dots,d'_n/d_n).
\]
The velocity depends linearly on $d'$. We will call this map $\Phi_d\colon \R^n \ni d' \mapsto (v\mapsto(I-\Pj_{ZV})\,\Lambda\,v) \in \Hom\big(ZV,(ZV)^\perp\big)$. 
By \cref{rem:famdim}, the dimension of the orbit is the largest rank of $\Phi_d$ over $d$.
\newline 
By the last statement of \cref{lem:grass}, one has  $\Phi_d(d')=0$ if and only if the columns of $\dot X(0)=Z'X_V=\Lambda ZX_V$ lie in $ZV$, that is $\Lambda(ZV)\subseteq ZV$. 
Since $\Lambda Z=Z\Lambda $ we obtain that $Z\Lambda V\subseteq ZV$ if and only if $\Lambda V\subseteq V$. Hence $\ker\Phi_d=\{d':\diag(d')Z^{-1}\in\mathcal D_V\}$.
\newline 
Now observe that the map $d'\mapsto\diag(d')Z^{-1}$ is a linear bijection from $\R^n$ onto $\Dn$ and  its inverse sends $\Lambda$ to the diagonal of $\Lambda Z$. It maps $\ker\Phi_d$ onto $\mathcal D_V$, so $\dim\ker\Phi_d=s$.
By the rank--nullity theorem (for a linear map, the dimension of the domain equals the dimension of the kernel plus the rank,  see e.g.\ \citealp{horn2012matrix}), $\rank\Phi_d=n-s$: of the $n$ directions in which the gains can change, $s$ leave $V$ in place and the other $n-s$ move it. This is the same number at every $d$, so the orbit has dimension $n-s$. The identity always stabilises $V$, so $s\ge1$. If the multiples of $I$ are the only diagonal matrices with $\Lambda V\subseteq V$, then $s=1$ and the dimension is $n-1$.
\end{proof}

\subsection{\zb{} is a moving FFC subspace}

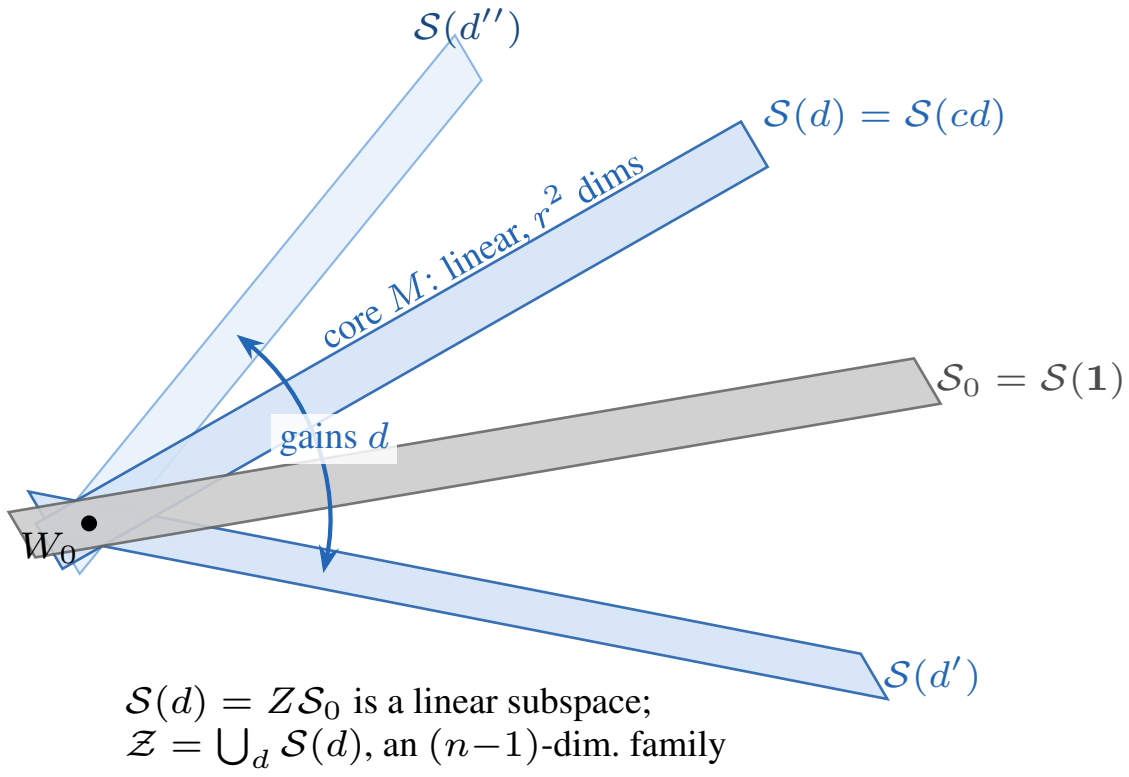
\begin{figure}[!htbp]
\centering
\begin{tikzpicture}[x=0.88cm,y=0.88cm,font=\scriptsize,every node/.style={inner sep=1.5pt}]
  \coordinate (D) at (-0.1,0.17);
  \coordinate (Q0) at (6.3,1.07);
  \coordinate (Q1) at (5.0,2.85);
  \coordinate (Q2) at (5.9,-1.15);
  \coordinate (Q3) at (2.85,3.5);
  \thinplane[fill=cZB!10,draw=cZB!55,line width=0.4pt]{Q3}{-0.06}{1}
  \thinplane[fill=cZB!20,draw=cZB!80!black,line width=0.5pt,opacity=0.9]{Q2}{-0.06}{1}
  \thinplane[fill=cZB!20,draw=cZB!80!black,line width=0.5pt,opacity=0.9]{Q1}{-0.06}{1}
  \thinplane[fill=black!20,draw=black!60,line width=0.5pt,opacity=0.9]{Q0}{-0.08}{1}
  \node[anchor=west,black!70] at (Q0) {$\So=\mathcal S(\one)$};
  \node[anchor=south west,cZB!85!black] at (Q1) {$\mathcal S(d)=\mathcal S(cd)$};
  \node[anchor=west,cZB!85!black] at (Q2) {$\mathcal S(d')$};
  \node[anchor=south,cZB!60!black] at (Q3) {$\mathcal S(d'')$};
  \draw[{Stealth[length=1.8mm]}-{Stealth[length=1.8mm]},cZB!85!black,line width=0.8pt] (-12:1.8) arc[start angle=-12,end angle=52,radius=1.8];
  \node[cZB!85!black,fill=white,fill opacity=0.85,text opacity=1] at (19:1.95) {gains $d$};
  \node[cZB!85!black,rotate=29.7,anchor=south] at ($(0,0)!0.62!(Q1)+(-0.05,0.12)$) {core $M$: linear, $r^2$ dims};
  \fill (0,0) circle (1.5pt) node[below left] {$W_0$};
  \node[anchor=north west,align=left] at (0.2,-1.15) {$\mathcal S(d)=Z\So$ is a linear subspace;\\$\Zs=\bigcup_d\mathcal S(d)$, an $(n{-}1)$-dim.\ family};
\end{tikzpicture}
\caption{\Cref{prop:moving} (\zb{} is a moving FFC subspace). 
For fixed gains, the updates of \zb{} form the linear $r^2$-dimensional subspace $\mathcal S(d)=Z\So$ within which the core acts linearly, as in FFC. 
Setting $d=\one$ gives $\So$, while $d$ and $cd$ give the same subspace. 
The gains select the subspace: in generic position, the family $d\mapsto Z\So$ has dimension $n-1$ (~\cref{rem:moving}, by \cref{lem:orbitdim}). 
In practice for fine-tuning, training \zb{} therefore combines a linear fit within a subspace with a search over $n-1$ directions in which the subspace can move.}
\label{fig:p-moving}
\end{figure}

Recall that we have already defined 
\[
\Zs=\{\diag(d)\,B\,M\,A:\ d\in\R^n,\ M\in\R^{r\times r}\} \qquad \text{and} \qquad 
\So=\{BMA:\ M\in\R^{r\times r}\}.
\]

\begin{proposition}[\zb{} is a moving FFC subspace]\label{prop:moving}
For fixed $d$, the set $\mathcal S(d)=\{ZBMA: M\in\R^{r\times r}\}=Z\,\So$ is a linear subspace of $\R^{n\times m}$. If $ZB$ has full column rank, then $\dim\mathcal S(d)=r^2$. Moreover $\mathcal S(1)=\So$, $\mathcal S(cd)=\mathcal S(d)$ for every $c\neq0$, and $\Zs=\bigcup_{d}\mathcal S(d)$.
\end{proposition}
\begin{proof}
$\mathcal S(d)$ is the image of the linear map $\mathcal L_d\colon M\mapsto ZBMA$ on $\R^{r\times r}$, hence a linear subspace of $\R^{n\times m}$. Every element of $\So$ is of the form $BMA$, so $\mathcal S(d)=\{ZX:X\in\So\}=Z\,\So$.
\newline 
Let $ZB$ have full column rank and suppose $ZBMA=0$. Multiplying on the right by $A\T$ and using $AA\T=I$ gives $ZBM=0$. Since the columns of $ZB$ are independent then $M_{:j}=0$ for every $j$ which shows that $M=0$. Thus $\mathcal L_d$ is injective and $\dim\mathcal S(d)=\dim\R^{r\times r}=r^2$.
\newline 
For $d=\one$ we have $Z=I$ and $\mathcal S(\one)=\{BMA\}=\So$. For $c\neq0$, $\diag(cd)=cZ$ and $(cZ)BMA=ZB(cM)A$ hence $\mathcal S(cd)=\mathcal S(d)$. Finally $\Zs=\{ZBMA:d\in\R^n,\ M\in\R^{r\times r}\}=\bigcup_d\{ZBMA:M\in\R^{r\times r}\}=\bigcup_d\mathcal S(d)$.
\end{proof}
\begin{remark}
For $d$ with all $d_i\neq0$, $\mathcal S(d)=Z\So$ is a point of the Grassmannian of $r^2$-dimensional subspaces of $\R^{n\times m}\cong\R^{nm}$. The gains act on $\R^{n\times m}$ by $X\mapsto ZX$, which multiplies the entry $X_{ij}$ by $d_i$. 
This is a diagonal matrix that depends linearly and injectively on $d$. 
The proof of \cref{lem:orbitdim} uses only the fact that the acting matrices are diagonal, commute, and depend linearly and injectively on the parameters. It therefore shows that the family $d\mapsto Z\So$ has dimension $n-s'$, with $s'=\dim\{\Lambda\in\Dn:\Lambda\So\subseteq\So\}$. 
Observe that $\Lambda\So\subseteq\So$ if and only if $\Lambda\im(B)\subseteq\im(B)$. Indeed, if $\Lambda\im(B)\subseteq\im(B)$ then $\Lambda B=BK$ for some $K$ and in consequence $\Lambda BMA=B(KM)A\in\So$ for every $M$. Conversely, if $\Lambda BA\in\So$, then $\Lambda BA=BM'A$ for some $M'$ and multiplying on the right by $A\T$ gives $\Lambda B=BM'$ which is equivalent to $\Lambda\im(B)\subseteq\im(B)$. 
So $s'=\dim\{\Lambda\in\Dn:\Lambda\im(B)\subseteq\im(B)\}$, i.e. it is the dimension of the stabiliser of $\im(B)$. It equals $1$ under Assumption~\ref{ass:G} 
and then the family of maps $d \mapsto \mathcal S (d) $ has dimension $n-1$. Without the assumption the dimension is $n-s'\le n-1$.
\end{remark}
\begin{remark}\label{rem:moving}
For fixed gains with $\rank(ZB)=r$, \zb{} is exactly as simple as FFC: a linear update inside an $r^2$-dimensional subspace. The gains choose \emph{which} subspace. 
For non-zero gains, their common rescaling leaves at most $n-1$ independent subspace directions. The dimension is exactly $n-1$ under Assumption~\ref{ass:G}, by Lemma~\ref{lem:orbitdim}. This makes precise the idea of "learning the subspace" in which a linear method such as FFC trains.    
\end{remark}

\subsection{What is controlled by the gains and the core}
\begin{figure}[!htbp]
\centering
\begin{tikzpicture}[font=\scriptsize,x={(-0.6cm,-0.46cm)},y={(1.45cm,0cm)},z={(0cm,1.05cm)},
  every node/.style={inner sep=1.5pt}]
  \draw[black!45,-{Stealth[length=1.5mm]}] (0,0,0) -- (1.8,0,0) node[anchor=north east] {$e_1$};
  \draw[black!45,-{Stealth[length=1.5mm]}] (0,0,0) -- (0,1.8,0) node[anchor=west] {$e_2$};
  \draw[black!45,-{Stealth[length=1.5mm]}] (0,0,0) -- (0,0,2.25) node[anchor=south] {$e_3$};
  \fill[black!15,draw=black!55,line width=0.4pt,opacity=0.9] (-0.8,-0.8,-0.56) -- (1.2,-0.8,0.24) -- (1.2,1.2,0.84) -- (-0.8,1.2,0.04) -- cycle;
  \fill[cZB!18,draw=cZB!80!black,line width=0.5pt,opacity=0.75] (-0.8,-0.8,-1.232) -- (1.2,-0.8,0.528) -- (1.2,1.2,1.848) -- (-0.8,1.2,0.088) -- cycle;
  \draw[arr,cZB!85!black] (0,0,0) -- (1,0,0.88);
  \draw[arr,cZB!85!black] (0,0,0) -- (0,1,0.66);
  \draw[arr,cXS!90!black,densely dashed] (0,0,0) -- (0.8,0.6,1.1);
  \draw[arr,cXS!90!black,densely dashed] (0,0,0) -- (-0.5,0.9,0.154);
  \draw[cZB!85!black,line width=0.8pt,-{Stealth[length=1.6mm]}] (0,-0.25,0.95) -- (0,-0.25,1.85);
  \node[cZB!85!black,anchor=east] at (0,-0.27,1.45) {stretch $\times d_3$};
  \node[black!65,anchor=north] at (-0.8,-0.8,-0.56) {$\im(B)$};
  \node[cZB!85!black,anchor=south west] at (1.2,1.2,1.848) {$Z\im(B)$};
  \fill (0,0,0) circle (1.3pt);
  \node[anchor=north,align=left] at ([yshift=-3pt]current bounding box.south) {%
    \textcolor{cZB!85!black}{gains $d$: move the plane $\im(B)\to Z\im(B)$ (\emph{where})}\\
    \textcolor{cXS!90!black}{core $M$: a new basis $ZBM$ inside the same plane (\emph{what})}\\
    $Z\im(B)=\im(B)$ only for $d\propto\one$ (generic $B$)};
\end{tikzpicture}
\caption{\Cref{prop:image} and \cref{lem:CB} (the output subspace is set by the gains alone). 
The gains stretch the coordinate axes of $\R^n$, moving the frozen subspace $\im(B)$ (grey) to $Z\im(B)$ (blue). An invertible core changes only the basis within the moved subspace (dashed), as does the factor $I_n+BKB\T$ of the perturbation operator. 
Thus, $\im(\Delta W)=Z\im(B)$ and $\rowsp(\Delta W)=\rowsp(A)$. 
In generic position, the subspace stays fixed only when $d\propto\one$, so every non-uniform gain vector moves it. For fine-tuning, this illustrates the division of labour in \ggca{}: the gains choose where to write and the core chooses what to write.}
\label{fig:p-image}
\end{figure}
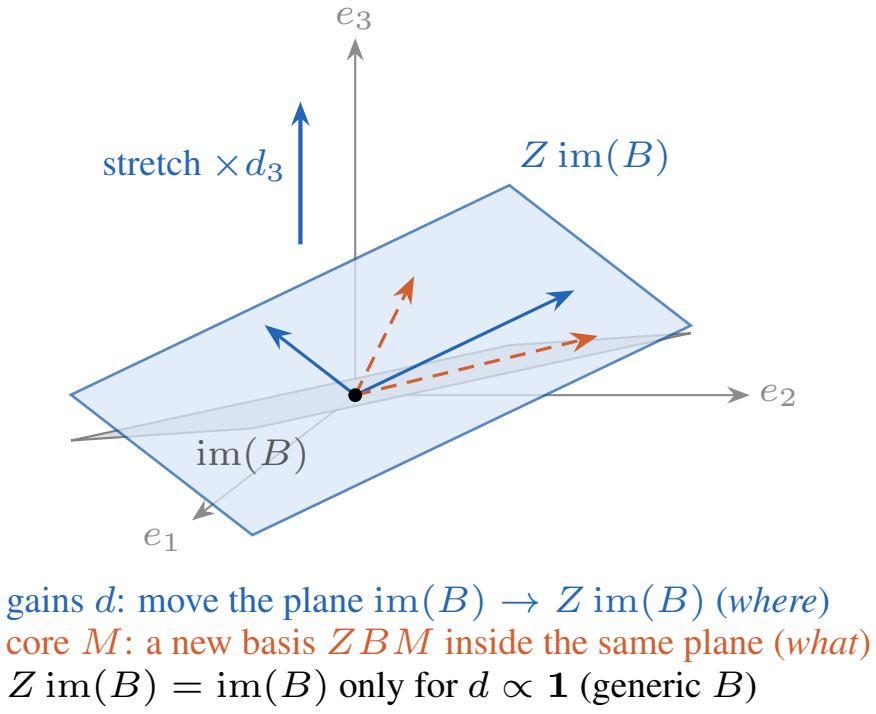

\begin{proposition}[The output subspace is set by the gains alone]\label{prop:image}
If $M$ is invertible then $\im(\Delta W)=Z\,\im(B)$. If also $\rank(ZB)=r$, then $\rowsp(\Delta W)=\rowsp(A)$. Under Assumption~\ref{ass:G}, for invertible $Z$ we have $Z\im(B)=\im(B)$ if and only if $d$ is a multiple of $\one$.
\end{proposition}
\begin{proof}
At first we show that a right factor with independent rows does not change the image. 
For this, let $P$ have linearly independent rows, so that $PP\T$ is invertible. For example set $P=A$ (mind that we assume $AA\T=I$) or $P=M$ - an invertible square matrix. 
Then $\im(XP)=\im(X)$ for every $X$ with as many columns as $P$ has rows. To see that $\im X\subseteq\im(XP)$ take any $c$, then  $Xc=XP\,\big(P\T(PP\T)^{-1}c\big)\in\im(XP)$. In particular $\rank(XP)=\rank X$.
\newline 
Taking $P=A$ and then $P=M$ for invertible $M$, shows that $\im(ZBMA)=\im(ZBM)=\im(ZB)=Z\im(B)$.
\newline 
Now, for every matrix $X$ we have that  $\rowsp(X)=\ker(X)^\perp$, because $Xv=0$ means that $v$ is orthogonal to every row of $X$. 
If $ZB$ has full column rank, it is injective, so $ZBMAv=0$ if and only if $MAv=0$. Hence $\ker(ZBMA)=\ker(MA)$ and $\rowsp(ZBMA)=\rowsp(MA)$. If $M$ is invertible, $MAv=0$ if and only if $Av=0$, so $\rowsp(MA)=\rowsp(A)$.
\newline 
Finally, let $Z$ be invertible. 
Then $Z\im(B)$ has dimension $r=\dim\im(B)$, so $Z\im(B)=\im(B)$ if and only if $Z\im(B)\subseteq\im(B)$. By Assumption~\ref{ass:G} this holds if and only if $Z=cI$, that is $d=c\one$, with $c\neq0$ because $Z$ is invertible.
\end{proof}

For sets of matrices $\mathcal X$, $\mathcal S$ and $\mathcal Y$ we write $\mathcal X\cdot\mathcal S\cdot\mathcal Y=\{XSY:X\in\mathcal X,S\in\mathcal S,Y\in\mathcal Y\}$.

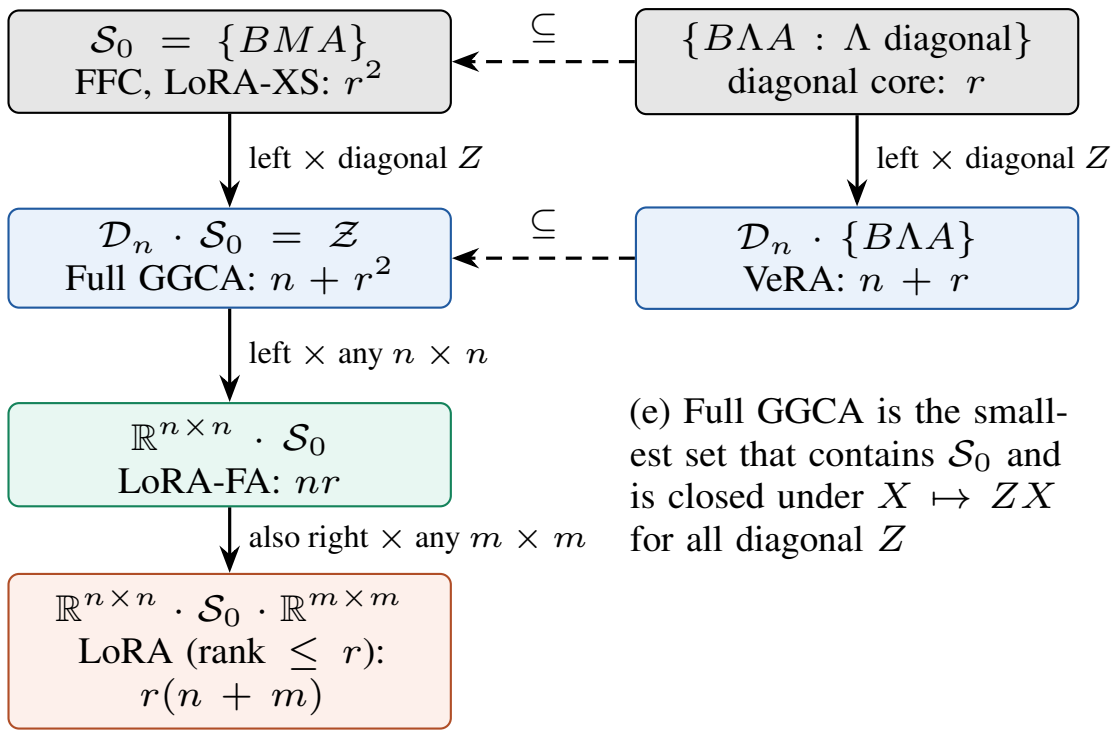
\begin{figure}[!htbp]
\centering
\begin{tikzpicture}[font=\scriptsize,
  bx/.style={draw=#1!75!black,fill=#1!10,rounded corners=2pt,align=center,text width=2.75cm,inner sep=2.5pt},
  lab/.style={font=\tiny,align=left}]
  \node[bx=black] (s0) at (0,0) {$\So=\{BMA\}$\\FFC, LoRA-XS: $r^2$};
  \node[bx=cZB] (zb) at (0,-1.3) {$\Dn\cdot\So=\Zs$\\\zb{}: $n+r^2$};
  \node[bx=cGP] (fa) at (0,-2.6) {$\R^{n\times n}\cdot\So$\\LoRA-FA: $nr$};
  \node[bx=cXS] (lo) at (0,-3.9) {$\R^{n\times n}\cdot\So\cdot\R^{m\times m}$\\LoRA (rank${}\le r$): $r(n+m)$};
  \node[bx=black] (dg) at (4.15,0) {$\{B\Lambda A:\Lambda\text{ diagonal}\}$\\diagonal core: $r$};
  \node[bx=cZB] (ve) at (4.15,-1.3) {$\Dn\cdot\{B\Lambda A\}$\\VeRA: $n+r$};
  \draw[arr] (s0) -- node[right,lab] {left $\times$ diagonal $Z$} (zb);
  \draw[arr] (zb) -- node[right,lab] {left $\times$ any $n\times n$} (fa);
  \draw[arr] (fa) -- node[right,lab] {also right $\times$ any $m\times m$} (lo);
  \draw[arr] (dg) -- node[right,lab] {left $\times$ diagonal $Z$} (ve);
  \draw[arr,densely dashed] (ve) -- node[above,lab] {$\subseteq$} (zb);
  \draw[arr,densely dashed] (dg) -- node[above,lab] {$\subseteq$} (s0);
  \node[align=left,text width=3.0cm,anchor=north] at (4.15,-2.1) {(e) \zb{} is the smallest set that contains $\So$ and is closed under $X\mapsto ZX$ for all diagonal $Z$};
\end{tikzpicture}
\caption{\Cref{prop:orbits} (orbits). 
The compared adapters form orbits of the same frozen subspace $\So$ under different groups acting on it. 
I.e. per-neuron gains lead to \zb{}. 
Arbitrary left factors give the LoRA-FA space.
Trainable left and right factors $B$, $A$ give the matrices of rank at most $r$ that LoRA reaches.
Gains acting on diagonal cores give VeRA. 
Each step down the ladder allows more subspace motion and costs more trainable parameters. 
In practice for fine-tuning, \zb{} is the cheapest way to let the FFC subspace move: no smaller set containing $\So$ is closed under per-neuron rescaling.}
\label{fig:p-orbits}
\end{figure}

\begin{proposition}[Orbits]\label{prop:orbits}
With frozen $B,A$ as above:
\begin{enumerate}[label=(\alph*),leftmargin=2em]
  \item $\Zs=\Dn\cdot\So$
  \item the LoRA-FA set with frozen $A$ is $\{FA:F\in\R^{n\times r}\}=\R^{n\times n}\cdot\So$
  \item the LoRA set is $\{X: \ X \in \R^{n\times m},\  \rank X\le r\} = \R^{n\times n}\cdot\So\cdot\R^{m\times m}$
  \item the VeRA set is $\Dn\cdot\{B\Lambda A:\Lambda\in\R^{r\times r}\text{ diagonal}\}$
  \item $\Zs$ is the smallest set of matrices that contains $\So$ and is closed under group action $X\mapsto ZX$ for every diagonal $Z$.
\end{enumerate}
\end{proposition}
\begin{proof}
(a) By definition, $\Dn\cdot\So=\{Z\,(BMA):Z\in\Dn,\ M\in\R^{r\times r}\}$, which is $\Zs$.

(b) The inclusion \emph{$\supseteq$.} For $X\in\R^{n\times n}$, $XBMA=(XBM)A$ with $XBM\in\R^{n\times r}$. 
\newline 
Converse inclusion \emph{$\subseteq$.} For $F\in\R^{n\times r}$ take $X=FB\T\in\R^{n\times n}$ and $M=I_r$. Then $FA=FB\T BA=XBMA \in \R^{n\times n}\cdot\So$, because $B\T B=I_r$.

(c) \emph{$\subseteq$.} The rank of a product is at most the rank of each factor, so $\rank(XBMAY)\le\rank B=r$. \emph{$\supseteq$.} A matrix $X$ of rank at most $r$ can be written $X=UV$ with $U\in\R^{n\times r}$ and $V\in\R^{r\times m}$: keep the $r$ largest terms of a singular value decomposition, some of which may be zero. Then $(UB\T)\,B\,I_r\,A\,(A\T V)=U(B\T B)(AA\T)V=UV$.

(d) VeRA with the factors $B$ and $A$ is the set $\{\diag(d)\,B\diag(\lambda)A\}$, which is $\Dn\cdot\{B\Lambda A:\Lambda\text{ diagonal}\}$ by definition.

(e) Taking $Z=I$ shows that \emph{$\Zs$ contains $\So$:}. \emph{$\Zs$ is closed} under group action because if $X=ZBMA\in\Zs$ and $Z'$ is diagonal, then $Z'X=(Z'Z)BMA\in\Zs$, because $Z'Z$ is diagonal. To see that \emph{$\Zs$ is the smallest such set} let a set $\mathcal Y$ contains $\So$ and is closed under $X\mapsto ZX$ for every diagonal $Z$, then for all $d$ and $M$, if $BMA\in\mathcal Y$ then $ZBMA\in\mathcal Y$, so $\Zs\subseteq\mathcal Y$.
\end{proof}
\begin{remark}
In conclusion, all these methods start from the same frozen subspace $\So$ and differ only in what they allow to act on it. FFC does not allow anything. \zb{} allows one gain per neuron. LoRA-FA allows any mixing of neurons while LoRA allows any mixing on both sides. VeRA allows gains too, but only on a smaller, basis-dependent core.
\end{remark}

\section{Input windows}
\label{sec:wide}

The output side of \zb{} is flexible, because the gains move $\im(B)$ and give a free output vector to rank-one updates. The input side has no such freedom. This section shows that the frozen input window is the bottleneck of every member of the family, and how a rectangular core widens it.

\subsection{The input bottleneck}\label{sec:bottleneck}

\begin{figure}[!htbp]
\centering
\begin{tikzpicture}[font=\scriptsize,x={(1cm,0cm)},y={(0.5cm,0.33cm)},z={(0cm,1cm)},
  every node/.style={inner sep=1.5pt}]
  \fill[cZB!12,draw=cZB!70!black,line width=0.5pt] (-0.4,-0.9,0) -- (3.9,-0.9,0) -- (3.9,1.9,0) -- (-0.4,1.9,0) -- cycle;
  \coordinate (O) at (0,0,0);
  \coordinate (t) at (2.6,1.0,1.5);
  \coordinate (p) at (2.6,1.0,0);
  \coordinate (q) at (1.4,-0.2,0);
  \draw[black!45] (q) -- (t);
  \draw[densely dotted,cZB!85!black,line width=0.8pt] (q) -- (p);
  \draw[densely dashed,cXS,line width=0.9pt] (t) -- (p);
  \draw[black!70,line width=0.4pt] ($(p)!0.2cm!(q)$) -- ($($(p)!0.2cm!(q)$)+($(p)!0.2cm!(t)$)-(p)$) -- ($(p)!0.2cm!(t)$);
  \draw[arr,black] (O) -- (t);
  \node[anchor=south east] at (t) {row $t$ of a target $T$};
  \draw[arr,cZB!85!black] (O) -- (q);
  \fill[cZB!85!black] (q) circle (1.5pt) node[anchor=north,cZB!85!black] {row of $ZBMA$};
  \fill[black] (p) circle (1.4pt) node[anchor=north west] {$tA\T A$};
  \fill (O) circle (1.4pt);
  \node[cXS!85!black,anchor=west,align=left] at (2.68,1.0,0.75) {$t(I-A\T A)$: no gain\\or core reduces it};
  \node[anchor=north west,align=left] at (-0.4,-0.9,0) {plane: the frozen window $\rowsp(A)\subset\R^m$\\a random window of width $w$ keeps on average\\only the fraction $w/m$ of $\norm{T}_F^2$};
\end{tikzpicture}
\caption{\Cref{prop:bottleneck} (the input bottleneck). 
Every row of every update in the \ggca{} family and in LoRA-FA lies in the frozen input window. 
The error therefore splits orthogonally into the part of the target outside the window (dashed), which is independent of the gains and core, and an in-window part that the gains and core can reduce (dotted). 
In practice for fine-tuning, this floor explains the failure of narrow frozen windows. 
Since $\E[A\T A]=\tfrac wm I_m$ for a random window $A$, then LoRA-FA with $r=2$ on a $768$-dimensional input retains, on average, only $2/768$ of a target unrelated to its window. 
In some cases (see ~\cref{sec:main-experiments}) a frozen window must be wide, as in VeRA and \family1--V4, or the window must be trained, as in LoRA.}
\label{fig:p-bottleneck}
\end{figure}
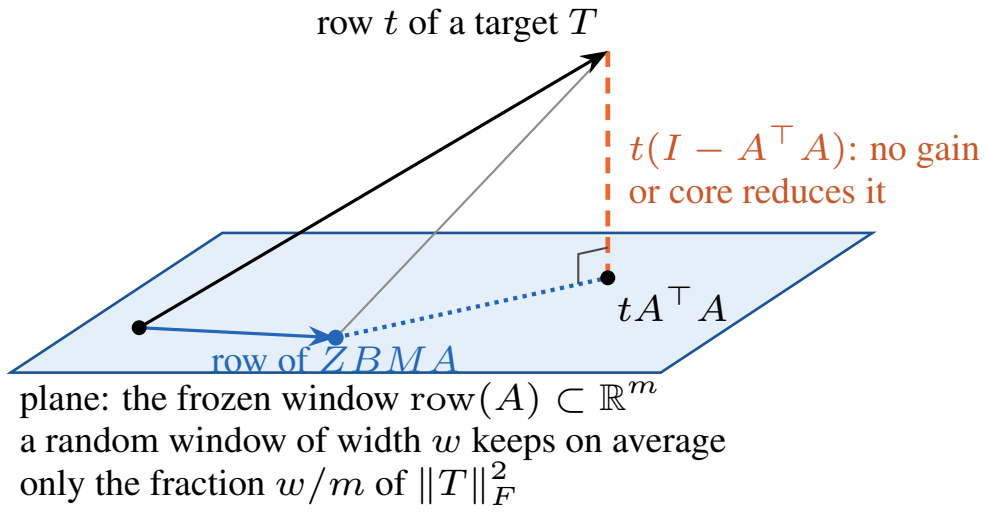

\begin{proposition}\label{prop:bottleneck}
For all $d$ and $M$, every row of $\Delta W=ZBMA$ lies in $\rowsp(A)$, and for every target $T$,
\[
\norm{T-ZBMA}^2\ \ge\ \norm{T(I-A\T A)}^2 .
\]
Neither the gains nor the core can reduce the right-hand side.
\end{proposition}
\begin{proof}
At first we show that each row of $ZBMA$ lies in $\rowsp(A)$. 
Indeed, the row $i$ of $ZBMA$ is $d_i(B_{i:}M)A$, i.e. is a linear combination of the rows of $A$ with the coefficients $d_i(B_{i:}M)$. So it lies in linear space $\rowsp(A)$.
\newline 
Now let $P=A\T A$. It is symmetric and idempotent since $P^2=A\T(AA\T)A=A\T A=P$  and its image is the column space of $A\T$, which is exactly the space $\rowsp(A)$. So $P$ is the orthogonal projector onto $\rowsp(A)$. Moreover $AP=(AA\T)A=A$, so $A(I-P)=0$.
\newline
By definition of $P$ we have $TP=YA$, where $Y=TA\T$, so
\[
T-ZBMA=T(I-P)+(TP-ZBMA)=T(I-P)+(Y-ZBM)A .
\]
\newline 
By cyclicity of the trace, and from $A(I-P)=0$, we get that the latter two parts are orthogonal ($\ip{\cdot}{\cdot}$ is the standard Frobenius inner product)
\[
\ip{T(I-P)}{(Y-ZBM)A}=\tr\big((I-P)T\T(Y-ZBM)A\big)=\tr\big(T\T(Y-ZBM)A(I-P)\big)=0 .
\]
In the same way, using $AA\T=I$, we show that: $\norm{(Y-ZBM)A}^2=\tr\big(A\T(Y-ZBM)\T(Y-ZBM)A\big)=\tr\big((Y-ZBM)\T(Y-ZBM)AA\T\big)=\tr\big((Y-ZBM)\T(Y-ZBM)I\big)=\norm{Y-ZBM}^2$.
\newline 
In conclusion, for all $d$ and $M$ we have: 
\[
\norm{T-ZBMA}^2=\norm{T(I-A\T A)}^2+ 2 \ip{T(I-P)}{(Y-ZBM)A} + \norm{Y-ZBM}^2\ \ge\ \norm{T(I-A\T A)}^2 .
\]
Since the latter term $\norm{T(I-A\T A)}^2$ contains neither $d$ nor $M$, then no choice of gains $d$ or core $M$ can reduce it.
\end{proof}

\subsection{A rectangular core}
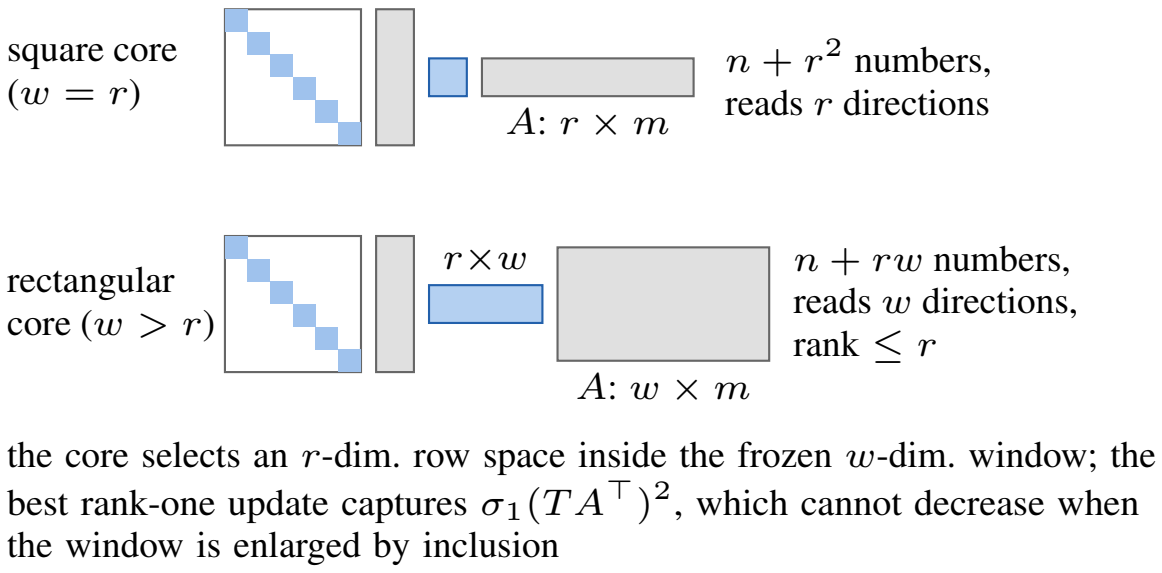
\begin{figure}[!htbp]
\centering
\begin{tikzpicture}[font=\scriptsize,every node/.style={inner sep=1.5pt}]
  \node[anchor=west,align=left] at (0,0) {square core\\($w=r$)};
  \gainmat{1.5}{-0.45}
  \draw[frz] (2.5,-0.45) rectangle (2.75,0.45);
  \draw[trn] (2.85,-0.125) rectangle (3.1,0.125);
  \draw[frz] (3.2,-0.125) rectangle (4.6,0.125);
  \node[anchor=north] at (3.9,-0.15) {$A$: $r\times m$};
  \node[anchor=west,align=left] at (4.75,0) {$n+r^2$ numbers,\\reads $r$ directions};
  \node[anchor=west,align=left] at (0,-1.5) {rectangular\\core ($w>r$)};
  \gainmat{1.5}{-1.95}
  \draw[frz] (2.5,-1.95) rectangle (2.75,-1.05);
  \draw[trn] (2.85,-1.625) rectangle (3.6,-1.375);
  \draw[frz] (3.7,-1.875) rectangle (5.1,-1.125);
  \node[anchor=south] at (3.225,-1.36) {$r{\times}w$};
  \node[anchor=north] at (4.4,-1.9) {$A$: $w\times m$};
  \node[anchor=west,align=left] at (5.2,-1.5) {$n+rw$ numbers,\\reads $w$ directions,\\rank${}\le r$};
  \node[anchor=north west,align=left,text width=7.6cm] at (0,-2.35) {the core selects an $r$-dim.\ row space inside the frozen $w$-dim.\ window; the best rank-one update captures $\sigma_1(TA\T)^2$, which cannot decrease when the window is enlarged by inclusion};
\end{tikzpicture}
\caption{\Cref{prop:rect} (a rectangular core). 
Widening the frozen input factor to $w\ge r$ rows and the core to $r\times w$ keeps the update rank at most $r$. 
It leads to $n+rw$ trainable parameters (with $n+rw-1$ degrees of freedom) and $w$ stored numbers per token, while keeping every in-window rank-one update reachable and retaining the projection step at the start of training. 
In practice for fine-tuning, this provides a another way to widen the window of \zb{}, at a cost that is linear rather than quadratic in the width.}
\label{fig:p-rect}
\end{figure}

The window can be widened without raising the rank of the update, by a rectangular core.
\begin{definition}[\zb{} with window width $w$]
Take $A\in\R^{w\times m}$ with orthonormal rows, $w\ge r$, and a core $M\in\R^{r\times w}$:
\[
\Delta W=\diag(d)\,B\,M\,A,\qquad B\in\R^{n\times r},\ M\in\R^{r\times w},\ A\in\R^{w\times m}.
\]
\end{definition}

\begin{proposition}\label{prop:rect}
We prove several properties of GGCA with rectangular core:
\begin{enumerate}[label=(\alph*),leftmargin=2em]
\item $\rank\Delta W\le r$: the update stays low-rank, independently of $w$.
\item If $ZB$ has full column rank, then $\rowsp(\Delta W)=\rowsp(MA)$. When $M$ has full row rank this is an $r$-dimensional subspace that the core $M$ \emph{selects} inside the frozen $w$-dimensional window.
\item The GGCA with rectangular core trains $n+rw$ numbers and needs $w$ numbers per token for the backward pass.
\item Under Assumption~\ref{ass:G}, at points with all $d_i\neq0$ and $M$ of full row rank, it has $n+rw-1$ degrees of freedom.
\item If $B$ has no zero row, equivalently if $Bc$ has no zero entry for some $c\in\R^r$, it contains every update of rank at most one with row space in $\rowsp(A)$. 
For a target $T$, the part of $\norm{T}^2$ \emph{captured} by these updates is
\[
\mathrm{cap}_A(T)=\norm{T}^2-\min\big\{\norm{T-X}^2:\ \rank X\le1,\ \rowsp(X)\subseteq\rowsp(A)\big\},
\]
that is, how much of the squared size of the target the best such update explains, so that $\norm{T}^2=\mathrm{cap}_A(T)+{}$(the error that remains). It equals $\sigma_1(TA\T)^2$, the square of the largest singular value of $TA\T$, the target restricted to the window: the best rank-one update keeps the single strongest direction of the target inside the window. The capture cannot decrease when the window is enlarged by inclusion. Increasing $w$ alone does not order unrelated windows: for $T=uv\T$, a window of width one that contains $v$ captures all of $\norm{T}^2$, whereas a window of any width orthogonal to $v$ captures nothing.

\item Its first step from $d=\one$, $M=0$ is $\Delta W_1=-\eta BB\T GA\T A$, that is $-\eta$ times the orthogonal projection of $G$ onto $\{BMA:M\in\R^{r\times w}\}$.
\end{enumerate}
\end{proposition}
\begin{proof}
(a) The rank of a product is at most the rank of each factor. As $B$ has $r$ columns, then $\rank(ZBMA)\le\rank B\le r$.

(b) If $ZB$ has independent columns then it is injective, so $ZBMAv=0$ if and only if $MAv=0$: $\Delta W$ and $MA$ have the same kernel. Hence $\rowsp(\Delta W)= ker(\Delta W)^{\perp} = ker(MA)^{\perp} =\rowsp(MA)$. 
The rows of $MA$ are combinations of the rows of $A$, so $\rowsp(MA)\subseteq\rowsp(A)$.  
If $M$ has full row rank $r$, then $(MA)A\T=M$ because $AA\T=I_w$. 
So $r=\rank M\le\rank((MA)A^T)\le\rank(MA)\le\rank M$. 
Hence $\rowsp(MA)$ is an $r$-dimensional subspace of the window $\rowsp(A)$ and it depends on $M$ - the core, which selects the subspace.

(c) The gains have $n$ entries and the core has $rw$. By \cref{prop:grad}, whose proof does not use that $M$ is a square matrix, $\nabla_ML=\sum_t\big(B\T(d\odot\delta_t)\big)z_t\T$ and $\nabla_dL=\sum_t\delta_t\odot(BMz_t)$ with $z_t=Ax_t\in\R^w$. Apart from the output gradients $\delta_t$, which every method needs, only $z_t$ (comprising $w$ numbers) has to be stored for backward pass. 

(d) By the product rule, the derivative of $(d,M)\mapsto ZBMA$ at $(d,M)$ in the direction $(d',M')$ is $Z'BMA+ZBM'A$, with $Z'=\diag(d')$.
Suppose $Z'BMA+ZBM'A=0$. Multiplying on the right by $A\T$ gives $Z'BM+ZBM'=0$. Now, since $M\in\R^{r\times w}$ has full row rank $r$, the matrix $MM\T$ is invertible and $M^+=M\T(MM\T)^{-1}$ satisfies $MM^+=I_r$. Multiplying on the right by $M^+$ gives $Z'B+ZBM'M^+=0$. 
\newline 
By assumption: all $d_i\neq0$, so $Z$ is invertible.  Multiplying on the left by $Z^{-1}$ gives $\Lambda B=-B(M'M^+)$ with the diagonal matrix $\Lambda=Z^{-1}Z'$. Every column of $\Lambda B$ therefore lies in $\im(B)$: $\Lambda\im(B)\subseteq\im(B)$. By \ref{ass:G}, $\Lambda=tI$ for a number $t$, so $Z'=tZ$, that is $d'=td$. Substituting this into $Z'B+ZBM'M^+=0$ gives $ZB(tM+M')=0$. Since, the columns of $ZB$ are independent ($Z$ is invertible and $B\T B=I$), so $tM+M'=0$, that is $M'=-tM$. 
\newline 
Conversely, for $(d',M')=t(d,-M)$ the derivative is $tZBMA-tZBMA=0$. So the kernel of the Jacobian is the line spanned by $(d,-M)$, which is non-zero because $d\neq0$, and by Rank--Nullity Theorem the Jacobian has rank $n+rw-1$ on the $n+rw$ parameters.

(e)
If row $i$ of $B$ is zero, then $(Bc)_i=0$ for every $c$. Conversely, if no row of $B$ is zero, then each set $H_i=\{c:B_{i:}c=0\}$ is a proper non-trivial subspace of $\R^r$. A finite number of proper subspaces does not sum up (as a union) to $\R^r$ because it has Lebesgue measure zero. So some $c$ lies in no $H_i$ which means $Bc$ has no zero entry. 
\newline 
Now let $X$ have rank at most one and $\rowsp(X)\subseteq\rowsp(A)$. If $X=0$, the thesis is satisfied with $d=0$. Otherwise let $X=uv\T$ with $u\neq0$ and $v\in\rowsp(A)$. For $q=Av\in\R^w$ we have $q\T A=v\T A\T A=v\T$, because $A\T A$ is the projector onto $\rowsp(A)$ (proved in the Proposition~\cref{prop:bottleneck}). Choose $M=cq\T$ and $d_i=u_i/(Bc)_i$, which gives $ZBMA=Z(Bc)(q\T A)=(d\odot Bc)\,v\T=uv\T$. 
\newline 
A matrix $X$ of rank at most one with rows in the window satisfies $X=XA\T A=FA$ with $F=XA\T$ of rank at most one. The identity of \cref{prop:bottleneck}, with $ZBM$ replaced by $F$, gives $\norm{T-FA}^2=\norm{T(I-A\T A)}^2+\norm{Y-F}^2$ with $Y=TA\T$. By the Eckart--Young theorem~\cite{eckart1936approximation}, the minimum value of norm $\norm{Y-F}^2$ over $\rank F\le1$ is $\norm Y^2-\sigma_1(Y)^2$ attained by the top singular pair of $Y$. Since $\norm T^2=\norm{T(I-A\T A)}^2+\norm{TA\T A}^2$ and $\norm{TA\T A}^2=\tr(TA\T AA\T AT\T)=\tr(TA\T AT\T)=\ip{TA\T}{AT\T} = 
\norm{TA\T}^2=\norm Y^2$. 
In conclusion the captured part defined in (e), $\mathrm{cap}_A(T)=\norm T^2-\min\norm{T-FA}^2$, equals $\sigma_1(TA\T)^2$.
\newline 
If $\rowsp(A)\subseteq\rowsp(A')$, then every candidate for rank-one  update for $A$ is a candidate for $A'$ as well. So the minimal error for $A'$ is not larger and the captured part not smaller. On the other hand row spaces $\rowsp(A)$, $\rowsp(A')$ that are not nested cannot be compared by this argument whatever their widths are.

(f) At $M=0$ we have $X=BMA=0$, so $\nabla_dL=0$ by \cref{prop:grad}, which means that the gains stay at $d=\one$ after first step. 
At $d=\one$, $\nabla_ML=B\T GA\T$, so the core matrix $M$ after one step is $M_1=-\eta B\T GA\T\in\R^{r\times w}$. Then the update after first step is $\Delta W_1=BM_1A=-\eta BB\T GA\T A$. 
The map $X\mapsto BB\T XA\T A$ is the orthogonal projector onto $\{BMA:M\in\R^{r\times w}\}$, by the argument in the proof of \cref{prop:first} with $AA\T=I_w$.
\end{proof}
\begin{remark}
A wide window is to the input side what the gains are to the output side. The gains let the update write to many output directions by moving a small frozen subspace. A wide window lets it read from many input directions, because the core picks the $r$ directions it needs from a larger frozen set. 
\end{remark}

\section{Four GGCA family members sitting between VeRA and \zb{}}
\label{sec:family_members}

VeRA is a minimal member of the family (Theorem~\ref{thm:minimal}). A natural question is whether between VeRA and \zb{} there are other GGCA family members which are on par or superior to VeRA and \zb{}, while reducing significantly the number of trainable parameters with respect to \zb{} while allowing to use much wider window than \zb{}. 
An obvious choice would be to take a core matrix $M=\Lambda+S$ and update $\Delta W=Z\,B(\Lambda+S)\,A$ with $\Lambda=\diag(\lambda)$ and to ask which kind of extra term $S$ improves the performance and why? 

This section analyses four choices of $S$ with the tools of the previous sections. Throughout, $B\in\R^{n\times r}$ has orthonormal columns, $A\in\R^{r\times m}$ has orthonormal rows, $W_B=\im(B)$. 
The counts of degrees of freedom and maps refer to the regular updates, those whose gains are all non-zero. These four family members GGCA\,V1--V4 are also compared experimentally in \cref{sec:main-experiments}.

\subsection{The four extensions}
\begin{definition}[GGCA family members]\label{def:family_members}
Let $\mathcal O=\{(k,j):k\neq j\}$ be the $N'=r(r-1)$ off-diagonal positions of an $r\times r$ matrix, and let $E_{kj}=e_ke_j\T$ be the matrix with a single one at position $(k,j)$.
\begin{enumerate}[label=(V\arabic*),leftmargin=2.6em]
\item \emph{Tied couplings.} Partition $\mathcal O$ into $P$ groups $G_1,\dots,G_P$ and put $E_p=|G_p|^{-1/2}\sum_{(k,j)\in G_p}E_{kj}$. The core space is $\Mf_1=\{\diag(\lambda)+\sum_p\theta_pE_p\}$, with $r+P$ trained numbers in the core. The partition is fixed before training. A random partition into groups of equal size is the parameter tying of~\citet{unilora, renduchintala2024tiedlora}.
\item \emph{Sparse couplings, in the style of LoRI~\cite{zhang2025lori, lingam2024svft}.} Choose a support $\Omega\subseteq\mathcal O$ of $K$ positions before training, and let $\Omega_k=\{j:(k,j)\in\Omega\}$ be its positions in row $k$. The core space is $\Mf_2=\{\diag(\lambda)+\sum_{(k,j)\in\Omega}s_{kj}E_{kj}\}$, with $r+K$ numbers. LoRI chooses the support by the magnitude of the entries of a dense core trained first. 
\item \emph{A rank-one term with a fixed output factor.} Fix $c_0\in\R^r$ and train $q\in\R^r$: the core space is then  $\Mf_3(c_0)=\{\diag(\lambda)+c_0q\T\}$, with $2r$ trainable  parameters.
\item \emph{A rank-one term with both factors trained.} The core space is $\Mf_4=\{\diag(\lambda)+cq\T:\lambda,c,q\in\R^r\}$, with $3r$ trainable parameters. For $r\ge3$ this set is not a linear space. It is in fact the union $\Mf_4 = \bigcup_{c\in\R^r} \Mf_3(c)$.
\end{enumerate}
\end{definition}
V1--V3 are members of the family, and V4 is a union of members with the same factors. The matrices $E_p$ have disjoint supports and unit norm. The maps $\theta\mapsto\sum_p\theta_pE_p$, $s\mapsto\sum_\Omega s_{kj}E_{kj}$ and $q\mapsto c_0q\T$ (iff $\norm{c_0}=1$) are isometries. In table~\ref{tab:family_members} we collect the results of this section.

\begin{table}[t]
\centering
\caption{The GGCA family for one layer, using the same frozen factors (Section~\ref{sec:family_members}). 
``Maps'' is the dimension of the family of maps at full rank. 
The degrees of freedom and map dimensions hold at generic points under Assumption~\ref{ass:G}.
For \family3 they also require $c_0$ to have at least two non-zero entries and for \family4 they require $r\ge3$. 
The rank-one reach is the set of input directions $v$ for which the member contains $uv\T$ for every $u\in\R^n$ (Proposition~\ref{prop:ext-rankone}, with $B$ having no zero entries. For \family1 and \family3, $B\one$ and $Bc_0$, respectively, must also have no zero entries. 
Extra compute is counted in multiply-adds per token beyond those of VeRA with the same factors.}
\label{tab:family_members}
\small
\setlength{\tabcolsep}{4pt}
\begin{tabular}{@{}lccccc@{}}
\toprule
GGCA member
 & Trained & \begin{tabular}[b]{@{}c@{}}Degrees\\of freedom\end{tabular} & Maps & Rank-one reach & \begin{tabular}[b]{@{}c@{}}Extra compute\\per token\end{tabular} \\
\midrule
VeRA & $n+r$ & $n+r-1$ & $r$ & the $r$ atoms $A_{j:}$ & -- \\
V1 (tied) & $n+r+P$ & $n+r+P-1$ & $r+P$ & contains the atoms and $\one\T A$ & $r^2-r$ \\
V2 (sparse) & $n+r+K$ & $n+r+K-1$ & $r+K$ & $\bigcup_k\spn\{A_{j:}:j\in\{k\}\cup\Omega_k\}$ & $K$ \\
V3 ($c_0q\T$) & $n+2r$ & $n+2r-1$ & $2r$ & all of $\rowsp(A)$ & $2r$ \\
V4 ($cq\T$) & $n+3r$ & $n+3r-2$ & $3r-1$ & all of $\rowsp(A)$ & $2r$ \\
\zb{} & $n+r^2$ & $n+r^2-1$ & $r^2$ & all of $\rowsp(A)$ & $r^2-r$ \\
\bottomrule
\end{tabular}
\end{table}

\subsection{Structure: span, degrees of freedom and maps of GGCA family members}
Before proceeding we prove lemma about sums of two rank-one matrices, which will be used in the following propositions.
\begin{lemma}\label{lem:tworankone}
Let $r\ge3$, and let $c,y\in\R^r$ have no zero entry. If the matrix $xy\T+cz\T$ is diagonal for some $x,z\in\R^r$, then $x=\alpha c$ and $z=-\alpha y$ for some $\alpha\in\R$, and $xy\T+cz\T=0$.
\end{lemma}
\begin{proof}
Entry $(k,j)$ of matrix $xy\T+cz\T$ is $x_ky_j+c_kz_j$. 
If the matrix is diagonal, then $x_ky_j+c_kz_j=0$ for all $k\neq j$.
Dividing by $c_ky_j$ which is by assumption non-zero gives 
\[
a_k=b_j\quad\text{for all }k\neq j,\qquad\text{where } a_k=x_k/c_k\ \text{ and }\ b_j=-z_j/y_j .
\]
Because $r\ge3$ by assumption, there is an index $k$ different from any distinct $j\neq j'$ such that $b_j=a_k=b_{j'}$. 
Then $b_j=\alpha$ for all $j$, which means $z_j=-\alpha y_j$ for every $j$ and in consequence $z=-\alpha y$.
\newline 
Now for any $k$ choose some $j\neq k$. Then $a_k=b_j=\alpha$, so $x=\alpha c$. Which leads to $xy\T+cz\T=\alpha cy\T-\alpha cy\T=0$.
\end{proof}
\begin{remark}
For $r=2$ the lemma fails. E.g. take $x=e_1$ and $z=-(y_2/c_1)\,e_2$, that is $xy\T+cz\T=\diag(y_1,\,-c_2y_2/c_1)$, which is diagonal and non-zero although $x$ is not a multiple of $c$. And indeed the set $\Mf_4$ is then all of $\R^{2\times2}$: the matrix $\left(\begin{smallmatrix}a&b\\ e&f\end{smallmatrix}\right)$ equals $\diag(a-1,\ f-eb)+cq\T$ with $c=(1,e)\T$ and $q=(1,b)\T$.    
\end{remark}

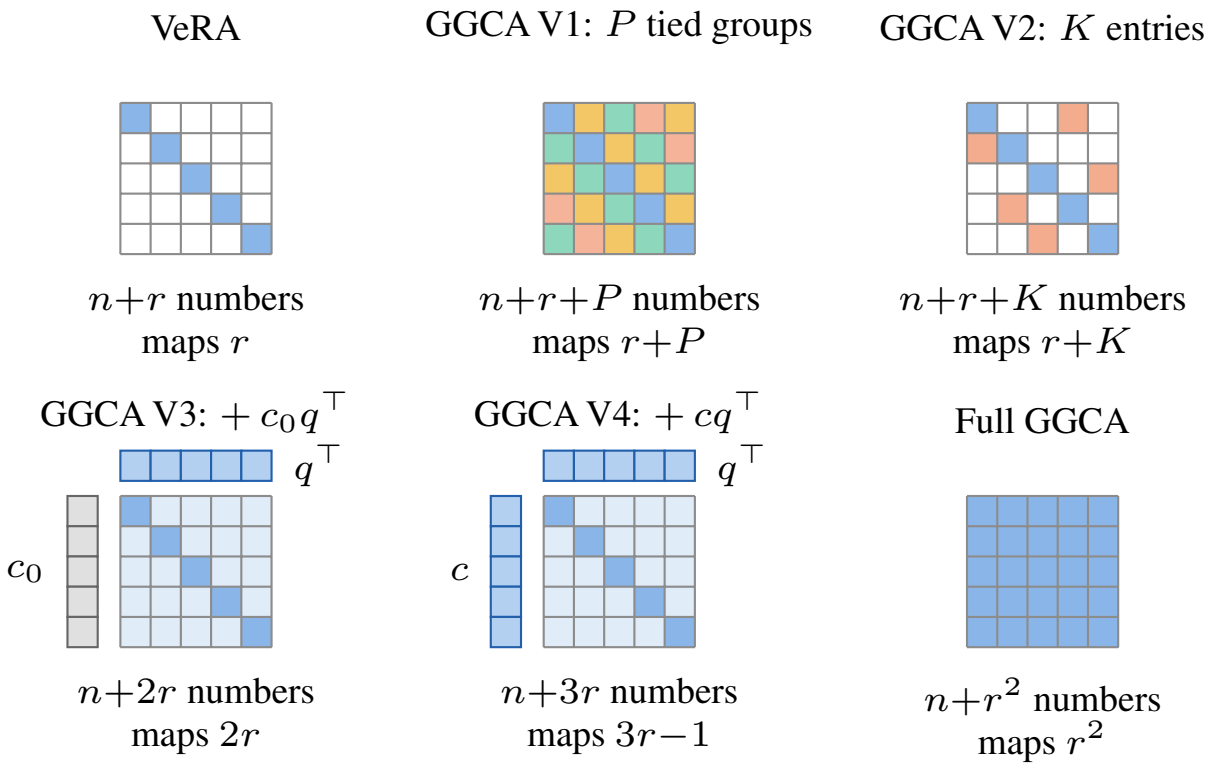
\begin{figure}[!htbp]
\centering
\begin{tikzpicture}[font=\scriptsize]
  \begin{scope}[shift={(0,0)}]
    \foreach \k in {0,...,4}{\fill[cZB!55] ({0.2*\k},{0.8-0.2*\k}) rectangle ++(0.2,0.2);}
    \draw[black!45,step=0.2] (0,0) grid (1,1);
    \node at (0.5,1.5) {VeRA};
    \node[anchor=north,align=center] at (0.5,-0.08) {$n{+}r$ numbers\\maps $r$};
  \end{scope}
  \begin{scope}[shift={(2.8,0)}]
    \foreach \k in {0,...,4}{\foreach \j in {0,...,4}{
      \pgfmathtruncatemacro{\g}{mod(\k+2*\j,3)}
      \ifnum\k=\j \fill[cZB!55] ({0.2*\j},{0.8-0.2*\k}) rectangle ++(0.2,0.2);
      \else\ifcase\g \fill[cXS!50] ({0.2*\j},{0.8-0.2*\k}) rectangle ++(0.2,0.2);
      \or \fill[cGP!50] ({0.2*\j},{0.8-0.2*\k}) rectangle ++(0.2,0.2);
      \or \fill[cGC!60] ({0.2*\j},{0.8-0.2*\k}) rectangle ++(0.2,0.2);\fi\fi}}
    \draw[black!45,step=0.2] (0,0) grid (1,1);
    \node at (0.5,1.5) {\family1: $P$ tied groups};
    \node[anchor=north,align=center] at (0.5,-0.08) {$n{+}r{+}P$ numbers\\maps $r{+}P$};
  \end{scope}
  \begin{scope}[shift={(5.6,0)}]
    \foreach \k in {0,...,4}{\fill[cZB!55] ({0.2*\k},{0.8-0.2*\k}) rectangle ++(0.2,0.2);}
    \foreach \k/\j in {0/3,1/0,2/4,3/1,4/2}{\fill[cXS!55] ({0.2*\j},{0.8-0.2*\k}) rectangle ++(0.2,0.2);}
    \draw[black!45,step=0.2] (0,0) grid (1,1);
    \node at (0.5,1.5) {\family2: $K$ entries};
    \node[anchor=north,align=center] at (0.5,-0.08) {$n{+}r{+}K$ numbers\\maps $r{+}K$};
  \end{scope}
  \begin{scope}[shift={(0,-2.6)}]
    \fill[cZB!14] (0,0) rectangle (1,1);
    \foreach \k in {0,...,4}{\fill[cZB!55] ({0.2*\k},{0.8-0.2*\k}) rectangle ++(0.2,0.2);}
    \draw[black!45,step=0.2] (0,0) grid (1,1);
    \foreach \k in {0,...,4}{\draw[frz] (-0.35,{0.8-0.2*\k}) rectangle ++(0.2,0.2);}
    \foreach \j in {0,...,4}{\draw[trn] ({0.2*\j},1.1) rectangle ++(0.2,0.2);}
    \node[anchor=east] at (-0.37,0.5) {$c_0$};
    \node[anchor=west] at (1.02,1.2) {$q\T$};
    \node at (0.5,1.55) {\family3: $+\,c_0q\T$};
    \node[anchor=north,align=center] at (0.5,-0.08) {$n{+}2r$ numbers\\maps $2r$};
  \end{scope}
  \begin{scope}[shift={(2.8,-2.6)}]
    \fill[cZB!14] (0,0) rectangle (1,1);
    \foreach \k in {0,...,4}{\fill[cZB!55] ({0.2*\k},{0.8-0.2*\k}) rectangle ++(0.2,0.2);}
    \draw[black!45,step=0.2] (0,0) grid (1,1);
    \foreach \k in {0,...,4}{\draw[trn] (-0.35,{0.8-0.2*\k}) rectangle ++(0.2,0.2);}
    \foreach \j in {0,...,4}{\draw[trn] ({0.2*\j},1.1) rectangle ++(0.2,0.2);}
    \node[anchor=east] at (-0.37,0.5) {$c$};
    \node[anchor=west] at (1.02,1.2) {$q\T$};
    \node at (0.5,1.55) {\family4: $+\,cq\T$};
    \node[anchor=north,align=center] at (0.5,-0.08) {$n{+}3r$ numbers\\maps $3r{-}1$};
  \end{scope}
  \begin{scope}[shift={(5.6,-2.6)}]
    \fill[cZB!55] (0,0) rectangle (1,1);
    \draw[black!45,step=0.2] (0,0) grid (1,1);
    \node at (0.5,1.5) {\zb{}};
    \node[anchor=north,align=center] at (0.5,-0.08) {$n{+}r^2$ numbers\\maps $r^2$};
  \end{scope}
\end{tikzpicture}
\caption{\Cref{prop:ext-structure} (structure of \family1--V4). 
The cores of the members are shown on example rank $r=5$: dark blue entries are the trained diagonal. 
Colours indicate different tied groups in V1 and the prescribed support in V2. 
Light entries indicate the rank-one term in V3 and V4. 
Grey $c_0$ is the frozen factor. 
VeRA is contained in every member, V3 is contained in V4, and all are contained in \zb{}. 
Every member spans the LoRA-FA space when $B$ has no zero entries. 
All members write into the same full-rank images $Z\im(B)$. 
Extra core parameters add only map dimensions: one per number for \family1--V3 and one fewer for \family4 - whose factors can be rescaled against each other (\cref{lem:tworankone}). 
In practice for fine-tuning, a structured core adds coupling within the window while keeping its cost linear in $r$, allowing a wide window without the necessity to train all core parameters independently.}
\label{fig:p-ext-structure}
\end{figure}

\begin{proposition}\label{prop:ext-structure}
The GGCA family members V1-V4 have the following structure:
\begin{enumerate}[label=(\alph*),leftmargin=2em]
\item $\Mf_1$, $\Mf_2$ and $\Mf_3(c_0)$ are linear spaces of dimensions $r+P$, $r+K$ and, if $c_0$ has at least two non-zero entries, $2r$. With the same factors, VeRA is contained in every GGCA family member, V3 is contained in V4, and every family member in full \zb{}. V3 contains the rank-one core member of Proposition~\ref{prop:rankone}, and V4 contains it for every $c$.
\item If $B$ has no zero entry, every family member spans the LoRA-FA space, as VeRA does. None of the members has the least size in the sense of Theorem~\ref{thm:minimal}(d).
\item Under Assumption~\ref{ass:G}, at points with all $d_i\neq0$ and an invertible core, V1, V2 and V3 have repsectively $n+r+P-1$, $n+r+K-1$ (and if $c_0$ has at least two non-zero entries) $n+2r-1$ degrees of freedom. If moreover $r\ge3$ and $c$ and $q$ have no zero entry, V4 has $n+3r-2$ degrees of freedom, the redundant directions are  $(d,M)\mapsto(td,M/t)$ and $(c,q)\mapsto(\alpha c,q/\alpha)$.
\item The regular updates of rank $r$ of every family member have the same images as those of VeRA and \zb{}, the subspaces $ZB$ with $Z$ invertible diagonal. 
Under Assumption~\ref{ass:G}, for each such image, the extension realises a family of maps of dimension $r+P$, $r+K$, $2r$ (if $c_0$ has at least two non-zero entries) and, for $r\ge3$, $3r-1$, against $r$ for VeRA and $r^2$ for \zb{}.
\end{enumerate}
\end{proposition}
\begin{proof}
$\Mf_1$ and $\Mf_2$ are linear spaces since these are the sets of all linear combinations of fixed matrices. Moreover $\Mf_3(c_0)$ is a linear space as the sum of the linear space of diagonal matrices and the linear space $\{c_0q\T:q\in\R^r\}$. Setting $S$ parameters to $0$ show that each contains the diagonal matrices.
\newline 
To show that $\dim\Mf_1=r+P$ observe that the matrices: $E_{kk}$ ($k=1,\dots,r$) and $E_p$ ($p=1,\dots,P$) are by assumption non-zero and have pairwise disjoint supports: the $E_{kk}$ matrices are diagonal, the $E_p$ off-diagonal. Moreover different $E_p$ matrices have disjoint supports. 
Since a linear combination of non-zero matrices with disjoint supports vanishes only if every coefficient does, then these matrices are linearly independent which means that $\dim\Mf_1=r+P$. 
In the same way we prove that $\dim\Mf_2=r+K$.
\newline 
Note that the mapping $(\lambda,q)\mapsto\diag(\lambda)+c_0q\T$ from $\R^{r} \times \R^{r}$ onto $\Mf_3(c_0)$ is a linear and moreover injective when $c_0$ has two non-zero entries $c_{0,k}$ and $c_{0,l}$ for some $k\neq l$. Indeed, if $\diag(\lambda)+c_0q\T=0$, then $c_0q\T=-\diag(\lambda)$ is diagonal, so $c_{0,i}q_j=0$ for all $i\neq j$. With $i=k$ this gives $q_j=0$ for every $j\neq k$ and with $i=l$, $j=k$ it gives $q_k=0$. So in consequence $q=0$ which means $\lambda=0$. Hence $\dim\Mf_3(c_0)=dim(\R^{r} \times \R^{r})=2r$.
\newline 
Observe that every core space contains the diagonal matrices, so VeRA (diagonal cores) is contained in every extension with the same factors. 
Taking $c=c_0$ shows $\Mf_3(c_0)\subseteq\mathcal \Mf_4$, so V3 is contained in V4. 
Every core is an $r\times r$ matrix, so every GGCA family member is contained in \zb{}. 
With $\lambda=0$, V3 (and hence V4) contains the rank-one core member 
$\{\diag(d)Bc_0q\T A\}$ (\cref{tab:members}). 

\textbf{(b)} 
Every GGCA family member is contained in the LoRA-FA space $\{FA:F\in\R^{n\times r}\}$, i.e. take $ZBMA=FA$ with $F=ZBM$. Since this is a linear space, then the span of every member is contained in it.  By (a) every family member contains VeRA, so its span contains the span of VeRA. If $B$ has no zero entry, the span of VeRA, and in consequence of every family member, is the LoRA-FA space by (\cref{thm:minimal}(b),(c) with $w=r$). 
\newline 
By theorem \cref{thm:minimal}(d) with $w=r$ - the least size of a GGCA family member whose span is the LoRA-FA space is $n+r$. The family members train $n+r+P$, $n+r+K$, $n+2r$ and $n+3r$ numbers, respectively, all larger than $n+r$ because $P,K,r\ge1$.

\textbf{(c)} 
In general - take the core $M(p)=\sum_{l=1}^Dp_lE_l$ with linearly independent $E_l$, so that $p\mapsto M(p)$ is injective. 
For V1, V2 and V3 satisfy this assumption by (a) and the respective dimensions of linear spaces are $D=r+P$, $r+K$ and $2r$. 
The parameters of $ZBM(p)A$ are $(d,p)\in\R^{n+D}$ and the directional derivative at $(d,p)$ in the direction of $(d',p')$ is $Z'BM(p)A+ZBM(p')A$, because $M$ is linear in $p$.
Suppose this derivative is zero $Z'BM(p)A+ZBM(p')A=0$, at a point with all $d_i\neq0$ and with $M=M(p)$ invertible. Multiply on the right by $A\T$, then by $M^{-1}$ and then on the left by $Z^{-1}$. This gives $Z^{-1}Z'B=-B\,M(p')M^{-1}$. So the diagonal matrix $\Lambda=Z^{-1}Z'$ maps $W_B$ into itself so $\Lambda=tI$ by \ref{ass:G} which means that $d'=td$. 
Substitute this into derivative, then $ZB\big(tM(p)+M(p')\big)A=0$. Multiply on the right by $A\T$ and using that $ZB$ has independent columns gives $tM(p)+M(p')=0$, i.e. $M(p'+tp)=0$. By injectivity of $M$ we have $p'=-tp$.
Conversely, in the direction of $t(d,-p)$ we have $tZBMA-tZBMA=0$. So the kernel of the Jacobian is the line spanned by $(d,-p)\neq0$, and the Jacobian has rank $n+D-1$, i.e. $n+r+P-1$, $n+r+K-1$ and $n+2r-1$ degrees of freedom, for V1, V2, V3 respectively. 
\newline 
For V4 the parameters are $(d,\lambda,c,q)\in\R^{n+3r}$, and $M=\Lambda+cq\T$ with $\Lambda=\diag(\lambda)$. The derivative in the direction $(d',\lambda', c', q')$ is $ Z'BMA+ZB(\Lambda'+ c'q\T+c q' {\T})A$. If it is zero, the similar computation to those above lead to $d'=td$, and then we conclude that $\Lambda'+ c'q\T+c q' {\T}=-tM=-t\Lambda-tcq\T$, that is
\[
\Lambda'+t\Lambda=-\big(( c'+tc)q \T+c q' {\T} \big).
\]
Note that the left-hand side is diagonal, so $( c'+tc)q \T+c q' {\T}$ is diagonal. \Cref{lem:tworankone} with $x= c'+tc$, $y=q$ and $z= q'$ (by assumption $r\ge3$ and both $c$, $q$ have no zero entries) leads to $ c'+tc=\alpha c$ and $ q'=-\alpha q$ for some $\alpha$. This means that $( c'+tc)q\T+c q' {\T}=0$ and in consequence $\Lambda'=-t\Lambda$.
In conclusion every vector of derivative's kernel has the form
\[
( d',\lambda', c', q')=(td,\,-t\lambda,\,(\alpha-t)c,\,-\alpha q)=t\,(d,-\lambda,-c,0)+\alpha\,(0,0,c,-q).
\]
Conversely, both vectors $(d,-\lambda,-c,0), (0,0,c,-q)$ lie in the kernel. The first is the derivative at $s=1$ of $s\mapsto(sd,\lambda/s,c/s,q)$, the second is the derivative at $s=0$ of $s\mapsto(d,\lambda,e^sc,e^{-s}q)$ while both curves do not change $ZBMA$ form. Note that the two vectors are linearly independent: the first has the non-zero $d$-block $d$, the second has a zero $d$-block and the non-zero $c$-block $c$. So the kernel of derivative is two-dimensional and the Jacobian has rank $n+3r-2$.

\textbf{(d)} 
For a regular update, i.e. $Z$ being invertible, $\rank(ZBMA)=\rank(BMA)$. Note that $\rank(BMA) \leq \rank M$ as the rank of a product of matrices is not greater than rank of each matrix. On the other hand $B\T(BMA)A\T=M$ so $\rank M = \rank(B\T(BMA)A\T) \leq \rank(BMA) $ which shows that $\rank(BMA) = \rank M$. So a regular update has rank $r$ if and only if its core has full rank, so if it is invertible.
\newline 
Now, for an invertible core $M$, we have $\im(ZBMA)=\im(ZB)$ by \cref{prop:image}. The core $I$ belongs to every core set (it is diagonal), so every $ZB$ with $Z$ invertible is the image of a regular update of rank $r$ of every GGCA family member and of VeRA and \zb{}
Let us fix we have  an invertible diagonal matrix $Z$. If a regular update $Z'BM'A$ of rank $r$ has the image $\im(ZB)$, then $\im(Z'B)=\im(ZB)$, so $Z^{-1}Z'$ maps $\im(B)$ onto itself so by \ref{ass:G} we have and $Z'=sZ$ with $s\neq0$. The update equals $ZB(sM')A$, and $sM'$ is again an invertible element of the core set, which is closed under multiplication by numbers. 
Conversely, every $ZBMA$ with invertible core $M \in \mathcal C$ has the image $\im(ZB)$. So the updates $\Delta W$ with image $\im(ZB)$ form the set $\{ZBMA:M\in\mathcal C_{\mathrm{inv}}\}$, where $\mathcal C_{\mathrm{inv}}$ is the set of invertible elements of $\mathcal C$. Recall that the linear map $M\mapsto ZBMA$ is linear and injective (see the proof of \cref{prop:moving}), so the set $\{ZBMA:M\in\mathcal C_{\mathrm{inv}}\}$ has the dimension of $\mathcal C_{\mathrm{inv}}$.
\newline 
Consider the case where $\mathcal C=\Mf$ is a linear space of square matrices (cases V1,V2,V3), then  $\mathcal C_{\mathrm{inv}}=\{M\in\Mf:\det M\neq0\}$ is non-empty and open in $\Mf$ (with Euclidean topology induced from $\R^{r \times r}$), so it has dimensions $\dim\Mf$ for V1,V2,V3: $r+P$, $r+K$, $2r$, respectively, and $r$ for VeRA, $r^2$ for \zb{}.
\newline 
For V4: without lost of generality every element of $\mathcal C_4$ can be written as  $\Lambda+cq\T$ with $\norm c=1$. So $\mathcal C_4$ is the image of the $(3r-1)$-dimensional manifold $\R^r\times\mathbb S^{r-1}\times\R^r$ under the polynomial $(\lambda,c,q)\mapsto\Lambda+cq\T$. A polynomial (in general a semialgebraic map) does not increase dimension of its image so $\dim\mathcal C_4\le3r-1$.
\newline 
To see that $\dim\mathcal C_4=3r-1$, let $c$ and $q$ have no zero entry. If $\Lambda'+ c'q\T+c q' {\T}=0$, then $ c'q\T+c q' {\T}=-\Lambda'$ is diagonal. Lemma \cref{lem:tworankone} (with $x= c'$, $y=q$, $z= q'$) shows that $ c'=\alpha c$, $ q'=-\alpha q$ and $\Lambda'=0$. So the kernel of the derivative of $(\lambda,c,q)\mapsto\Lambda+cq\T$ is the one-dimensional subspace spanned by vector $(0,c,-q)$. 
Note that near $\lambda=\one$, with sufficiently small $c$ and $q$ without zero entries, the core matrix $\Lambda+cq\T$ is close to $I$ and hence invertible, and so the rank of perturbation is $3r-1$. Indeed, it cannot be larger, because $(0,c,-q)\neq0$ is always in the kernel. On the other hand it cannot be smaller nearby, because a non-zero minor stays non-zero for small perturbations. 
From the Constant-Rank Level Set Theorem~\cite{lee2012smooth} the invertible elements of $\mathcal C_4$ near such a point form a manifold of dimension $3r-1$. This shows that $\mathcal C_{4,\mathrm{inv}}$ has dimension $3r-1$.
\end{proof}
In conclusion: none of the GGCA family members widens the window or the span and none of them changes the full-rank images. 
All of the family members add maps: one per trained number for V1--V3, and one per trained number minus one for V4 (due to rescaling $c$ and $q$).

\subsection{Rank-one reach}\label{sec:ext-rankone}
Let $\mathcal C\subseteq\R^{r\times r}$ be a set of cores that is closed under multiplication by scalars and consider the GGCA member $\{\diag(d)BMA:d\in\R^n,\ M\in\mathcal C\}$. We say that this family member \emph{reaches} a non-zero input direction $v\in\R^m$ if for all $d\in\R^n,\ M\in\mathcal C$ the update $\Delta W = \diag(d)BMA$ contains $uv\T$ for every output vector $u\in\R^n$. We call the set of such vectors $v$ its \emph{rank-one reach}.
\begin{lemma}[Rank-one reach of a set of cores]\label{lem:reach}
The rank-one reach is the set
\[
\{y\T A:\ xy\T\in\mathcal C\ \text{for some $x$ such that $Bx$ has no zero entry}\}\setminus\{0\}.
\]
\end{lemma}
\begin{proof}
Assume that $v\neq0$ can be reached. Choose some vector $u$ without zero entries, for example $u=\one$. Then by definition there exist some $d$ and some $M\in\mathcal C$ such that $uv\T=ZBMA$.
At first we show that $d$ has no zero entries. 
Indeed, every column of $ZBMA$ lies in $\im(Z)=\spn\{e_i:d_i\neq0\}$. 
Since $u=uv\T\,(v/\norm v^2)$ lies in the column space of $uv\T$, then we conclude that $u_i=0$ iff $d_i=0$. 
However $u$ is chosen not to have has no zero entry so all $d_i\neq0$ and in consequence $Z$ is invertible.
\newline 
For invertible $Z$ we have $\rank(ZBMA)=\rank M$ (see the proof of \cref{prop:ext-structure}(d)). Since $\rank(uv\T)=1$, $M$ has rank one there exists $x,y\neq0$ such that $M=xy\T$.
This means that $(ZBx)(y\T A)=uv\T$. Apply $v$ to both on the right hand sides to get $(ZBx)\,(y\T Av)=u\,\norm v^2\neq 0$ and in consequence $y\T Av\neq0$ and $ZBx=\beta u$ with $\beta=\norm v^2/(y\T Av)\neq0$. 
Then $\beta\,u\,(y\T A)=\,u\,(y\T A) \norm v^2/(y\T Av)=\,u\,(y\T A) \,v \,v\T /(y\T Av) = uv\T $ and since $u\neq0$, $v\T=(\beta y)\T A$.
\newline 
From $ZBx=\beta u$ we get $Bx=\beta Z^{-1}u$ which has no zero entry, because $u$ has no zero entries and $\beta Z^{-1}$ is an invertible diagonal matrix. 
\newline 
Moreover $x(\beta y)\T=\beta\,xy\T = \beta M \in\mathcal C$ by assumption on the core set $\mathcal C$. 
\newline 
Conversely, let $v\T=y\T A\neq0$ with $xy\T\in\mathcal C$ and $Bx$ without zero entries. 
Take any $u\in\R^n$ and choose $d=u\oslash(Bx)$, then $ZB(xy\T)A=(d\odot Bx)(y\T A)=uv\T$.
\end{proof}

\begin{figure}[!htbp]
\centering
\begin{tikzpicture}[font=\scriptsize]
  \tikzset{ax/.style={black!35,line width=0.4pt},hi/.style={cZB!85!black,line width=1.3pt}}
  \begin{scope}[shift={(0.9,0)},x={(0.8cm,0cm)},y={(0.38cm,0.3cm)},z={(0cm,0.8cm)}]
    \draw[hi] (-0.9,0,0) -- (1,0,0) node[right,black] {$A_{1:}$};
    \draw[hi] (0,-0.9,0) -- (0,1.1,0) node[above right,black] {$A_{2:}$};
    \draw[hi] (0,0,-0.9) -- (0,0,1) node[above,black] {$A_{3:}$};
  \end{scope}
  \node[align=center,text width=3.5cm,anchor=north] at (0.9,-1.05) {VeRA: only the $r$ atoms $A_{j:}$};
  \begin{scope}[shift={(5.0,0)},x={(0.8cm,0cm)},y={(0.38cm,0.3cm)},z={(0cm,0.8cm)}]
    \fill[cZB!30,draw=cZB!80!black,line width=0.4pt] (-0.8,-0.8,0) -- (0.9,-0.8,0) -- (0.9,0.9,0) -- (-0.8,0.9,0) -- cycle;
    \draw[hi] (0,0,-0.9) -- (0,0,1) node[above,black] {$A_{3:}$};
    \draw[ax] (-0.9,0,0) -- (1,0,0) node[right,black] {$A_{1:}$};
    \draw[ax] (0,-0.9,0) -- (0,1.1,0) node[above right,black] {$A_{2:}$};
  \end{scope}
  \node[align=center,text width=3.5cm,anchor=north] at (5.0,-1.05) {\family2: a union of coordinate\\subspaces (here $\Omega_1=\{2\}$)};
  \begin{scope}[shift={(0.9,-3.15)},x={(0.8cm,0cm)},y={(0.38cm,0.3cm)},z={(0cm,0.8cm)}]
    \draw[hi] (-0.9,0,0) -- (1,0,0) node[right,black] {$A_{1:}$};
    \draw[hi] (0,-0.9,0) -- (0,1.1,0) node[above right,black] {$A_{2:}$};
    \draw[hi] (0,0,-0.9) -- (0,0,1) node[above,black] {$A_{3:}$};
    \draw[cXS!90!black,line width=1.3pt] (-0.55,-0.55,-0.55) node[below left,inner sep=0.5pt] {$\one\T A$} -- (0.65,0.65,0.65);
  \end{scope}
  \node[align=center,text width=3.5cm,anchor=north] at (0.9,-4.2) {\family1: the atoms and $\one\T A$};
  \begin{scope}[shift={(5.0,-3.15)},x={(0.8cm,0cm)},y={(0.38cm,0.3cm)},z={(0cm,0.8cm)}]
    \shade[ball color=cZB!45,opacity=0.75] (0,0,0) circle (0.85cm);
    \draw[ax] (-0.9,0,0) -- (1,0,0) node[right,black] {$A_{1:}$};
    \draw[ax] (0,-0.9,0) -- (0,1.1,0) node[above right,black] {$A_{2:}$};
    \draw[ax] (0,0,-0.9) -- (0,0,1) node[above,black] {$A_{3:}$};
  \end{scope}
  \node[align=center,text width=3.5cm,anchor=north] at (5.0,-4.2) {\family3, \family4, \zb{}: all of $\rowsp(A)$};
\end{tikzpicture}
\caption{\Cref{prop:ext-rankone} and \cref{lem:reach} (rank-one reach, here example with $r=3$). 
A member's rank-one reach is the set of input directions $v$ in the window for which it contains $uv\T$ for every output vector $u$. 
This reach is determined by the rank-one matrices $xy\T$ in the core set for which $Bx$ has no zero entries. 
VeRA reaches only its atoms. 
\family2 reaches a union of coordinate subspaces determined by its support.  
\family1 reaches the atoms and the uniform direction.
Finally \family3--V4 and \zb{} reach the whole input window. }
\label{fig:p-ext-rankone}
\end{figure}
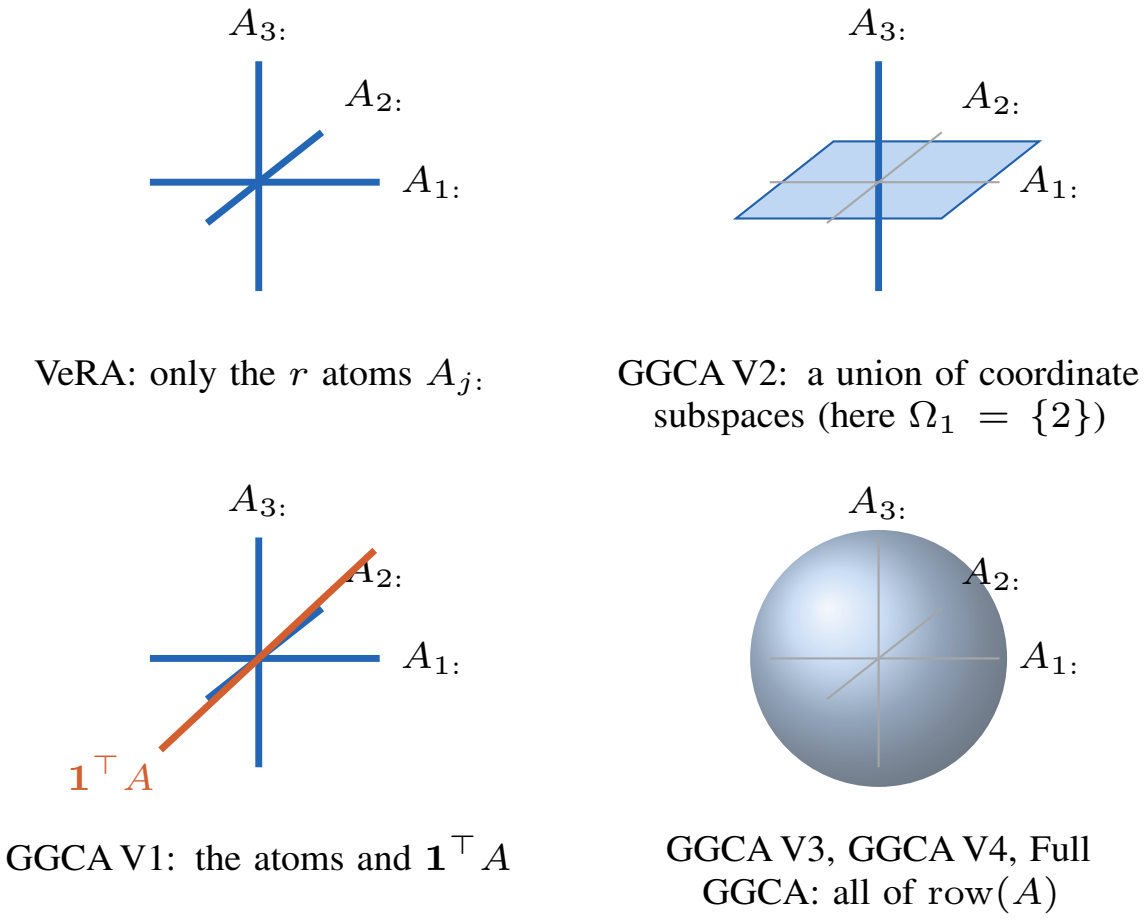

\begin{proposition}[Rank-one reach of the extensions]\label{prop:ext-rankone}
Let $B$ have no zero entry.
\begin{enumerate}[label=(\alph*),leftmargin=2em]
\item VeRA reaches exactly the directions of its $r$ atoms, i.e.  $A_{j:}$.
\item GGCA-V2 reaches exactly the union over $k$ of the subspaces $\spn\{A_{j:}:\ j\in\{k\}\cup\Omega_k\}$. This set is all of $\rowsp(A)$ iff $\Omega$ contains the whole off-diagonal part of some row $k$. Then, in such case, $\Mf_2$ contains $\Mf_3(e_k)$.
\item The rank-one reach of GGCA-V1 contains the atoms. It contains also the uniform direction $\one\T A$ if $B\one$ has no zero entry  because $\one\one\T= I+\sum_p|G_p|^{1/2}E_p\in\Mf_1$.
\item GGCA-V3 reaches every direction of $\rowsp(A)$ when $Bc_0$ has no zero entry. GGCA-V4 reaches every direction of $\rowsp(A)$.
\end{enumerate}
\end{proposition}
\begin{proof}
Proofs of all of these claims use \cref{lem:reach}. 
Since $B$ has no zero entry, $Be_k=B_{:k}$ has no zero entry for every $k$.

\textbf{(a)} 
Assume at first that for $x,y\neq 0$ the product $xy\T$ is a diagonal and non-zero matrix. 
If $x$ had two non-zero entries $x_k$ and $x_l$, the off-diagonal entries $x_ky_j$ ($j\neq k$) and $x_ly_k$ would vanish, meaning that $y_j=0$ for $j\neq k$ and $y_k=0$, i.e. $y=0$, a contradiction. Hence $x=ae_k$ for one $k$ and some $a\neq0$. But this means that $x_ky_j=0$ for $j\neq k$, i.e.  $y=be_k$. 
\newline 
For $x=ae_k$, $Bx=aB_{:k}$ has no zero entry by assumption. Also  $y\T A=bA_{k:}$. Applying \cref{lem:reach} shows that the rank-one reach set consists of the non-zero multiples of the atoms $A_{k:}$, and morevoer every atom is reached when $x=y=e_k$.

\textbf{(b)} 
The entry $(k,j)$ of matrix $xy\T$ is $x_ky_j$, so the support of $xy\T$ is $\supp(x)\times\supp(y)$. 
On the other hand - the core space $\Mf_2$ consists exactly of the matrices supported on the diagonal together with $\Omega$. 
\newline 
Now take $xy\T\in\Mf_2$ with $Bx$ having no zero entries, so $x\neq0$, and take any $k\in\supp(x)$. For every $j\in\supp(y)$ the position $(k,j)$ is in the support $\supp(x)\times\supp(y)$, so $j=k$ or $(k,j)\in\Omega$, that is $j\in\{k\}\cup\Omega_k$. Hence $y\T A\in\spn\{A_{j:}:j\in\{k\}\cup\Omega_k\}$. 
\newline 
Conversely, take any $k$ and any $y$ supported on $\{k\}\cup\Omega_k$. The matrix $e_ky\T$ is supported in row $k$ on positions in the diagonal or in $\Omega$, so it lies in $\Mf_2$. Additionally $Be_k$ has no zero entry by assumption. 
Note that every vector belonging to the linear space $\spn\{A_{j:}:j\in\{k\}\cup\Omega_k\}$ is of the form $y\T A$. By \cref{lem:reach} the reach is the union of these subspaces over $k$, without vector $0$. 
\newline 
What remains is establishing when the rank-one reach set is the whole $\rowsp(A)$. 
Since a real vector space cannot be a finite union of proper linear subspaces, hence the rank-one reach set equals $\rowsp(A)$ only if one of the subspaces does. 
By assumption on $A$, the rows $A_{j:}$ are linearly independent, so $\spn\{A_{j:}:j\in\{k\}\cup\Omega_k\}=\rowsp(A)$ iff $\{k\}\cup\Omega_k$ contains every row index $j$. This means that $\Omega$ contains the whole off-diagonal part of row $k$. 
Conversely, if every $e_kq\T$ is supported in row $k$, it lies in $\Mf_2$ and $\Mf_3(e_k)=\{\diag(\lambda)+e_kq\T\}\subseteq\Mf_2$.

\textbf{(c)} 
By assumption - the groups $G_p$ partition the off-diagonal positions, so $\sum_p|G_p|^{1/2}E_p=\sum_p\sum_{(k,j)\in G_p}E_{kj}=\sum_{(k,j)\in\mathcal O}E_{kj}$. 
Hence $I+\sum_p|G_p|^{1/2}E_p=\one\one\T$ which is the matrix of ones and it lies in $\Mf_1$ (take $\lambda=\one$ and weights  $\theta_p=|G_p|^{1/2}$). 
With $x=y=\one$, \cref{lem:reach} shows that $\one\T A$ is reached when $B\one$ has no zero entry. 
Finally $\Mf_1$ contains the diagonal matrices, so the atoms are reached by (a).

\textbf{(d)} 
For V3, let $\lambda=0$, $c_0q\T\in\Mf_3(c_0)$ for every $q$. 
If $Bc_0$ has no zero entry, \cref{lem:reach} with $x=c_0$ shows that every non-zero $q\T A$ belongs to rank-one reach set and every $v\in\rowsp(A)$ equals $q\T A$ with $q=Av\T$. 
\newline 
For V4, for any $q$ we have $e_1q\T\in\Mf_3(e_1)\subseteq \Mf_4$ and $Be_1=B_{:1}$ which has no zero entry. 
As assumed in the main text - $B$ has no zero \emph{row}, then for  some $c$ the vector $Bc$ has no zero entries (see the proof of \cref{prop:rect}(e)) and $cq\T\in \Mf_4$ for every $q$. The same conclusions hold also for \zb{} whose core space contains every matrix of the form $cq\T$.
\end{proof}

\begin{figure}[!htbp]
\centering
\begin{tikzpicture}[font=\scriptsize]
  \foreach \xo/\rows/\cols/\lab in {0/{0,1,3,4}/{2}/{$|S|=1$: one atom,\\many neurons: rank $1$},
                                    2.75/{2}/{0,1,3}/{$|J|=1$: one neuron,\\many atoms: rank $1$},
                                    5.5/{1,4}/{0,2}/{$|J|,|S|\ge2$: a non-zero\\$2{\times}2$ minor: rank${}\ge2$}}{
    \begin{scope}[shift={(\xo,0)}]
      \foreach \i in \rows {\fill[cXS!25] (0,{-0.24*(\i+1)}) rectangle ++(0.96,0.24);}
      \foreach \j in \cols {\fill[cZB!25] ({0.24*\j},-1.44) rectangle ++(0.24,1.44);}
      \foreach \i in \rows {\foreach \j in \cols {\fill[black!60] ({0.24*\j},{-0.24*(\i+1)}) rectangle ++(0.24,0.24);}}
      \draw[black!40,step=0.24] (0,-1.44) grid (0.96,0);
      \node[align=center] at (0.48,-1.88) {\lab};
    \end{scope}}
  \node[rotate=90,cXS!85!black] at (-0.25,-0.72) {rows $J$: neurons};
  \node[cZB!85!black] at (0.48,0.18) {columns $S$: atoms};
  \node at (3.23,0.18) {matrix $B$};
  \node at (5.98,0.18) {$B_{J,S}$ dark};
\end{tikzpicture}
\caption{\Cref{prop:vera-rankone} (the rank-one updates of VeRA). 
Let $J$ be the neurons with non-zero gains and $S$ the atoms with non-zero core entries.
If $B$ has no zero entries and no vanishing $2\times2$ minors, then $\rank\Delta W=\rank B_{J,S}$. These conditions hold with probability one for random factors, whether they are orthonormal or not. 
A rank-one VeRA update therefore either changes a single neuron or reads along a single frozen atom.
It cannot combine a free output vector with a free input direction, which \family3--V4 and \zb{} can do. 
In practice for fine-tuning, this restriction is consistent with VeRA's more local CounterFact edits, which have a higher neighbourhood score $NS$ and lower paraphrase success $PS$.}
\label{fig:p-vera-rankone}
\end{figure}
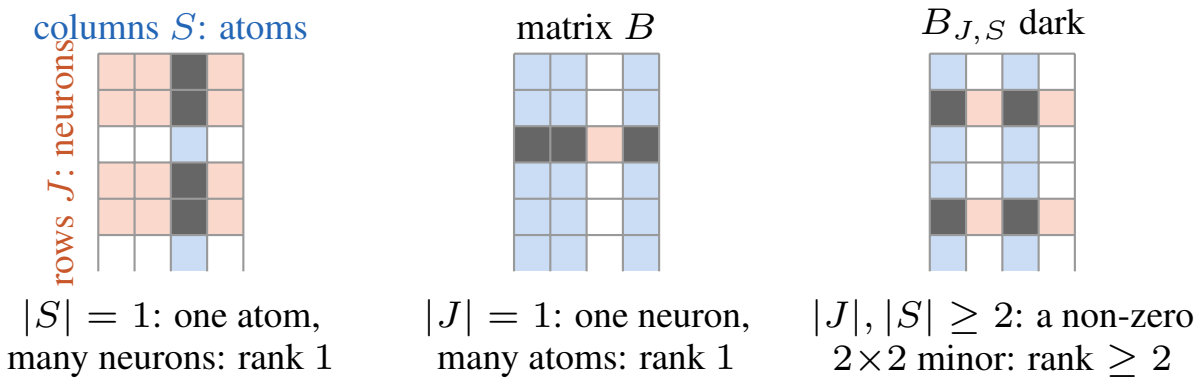

The next proposition proves that, for generic factors  
rank-one VeRA update that changes more than one output neuron must read along one frozen atom. The result holds for orthonormal and for non-orthonormal factors $A,B$.
\begin{proposition}[The rank-one updates of VeRA]\label{prop:vera-rankone}
Assume $A\in\R^{r\times m}$ has linearly independent rows and  $B\in\R^{n\times r}$ has no zero entry and additionally all $2\times2$ minors non-zero. 
For $d\in\R^n$ and $\lambda\in\R^r$ let $J:=\{i:d_i\neq0\}$, $S:=\{j:\lambda_j\neq0\}$ and $\Delta W=\diag(d)\,B\diag(\lambda)A$.
\begin{enumerate}[label=(\alph*),leftmargin=2em]
\item If $S\neq\emptyset$ then the non-zero rows of $\Delta W$ are exactly the rows with indices $i\in J$. I.e. the update changes neurons in $J$.
\item $\rank\Delta W=\rank B_{J,S}$, where $B_{J,S}$ is the submatrix of $B$ with the rows in $J$ and the columns in $S$. In particular $\rank\Delta W=1$ if and only if $J$ and $S$ are non-empty and $\min(|J|,|S|)=1$.
\item In consequence - a rank-one VeRA update that changes at least two neurons reads along a single atom: $\Delta W=\lambda_j\,(d\odot B_{:j})\,A_{j:}$ for one $j$.
\end{enumerate}
\end{proposition}
\begin{proof}
At first let us expand the update  $\Delta W=\sum_{j\in S}(d\odot B_{:j})\,\lambda_j\,A_{j:}$. 
The row $i$ of the update is $\sum_{j\in S}d_iB_{ij}\lambda_jA_{j:}$.

\emph{(a)} 
If $i\notin J$ then row $i$ of the update is zero. 
If $i\in J$ and $S\neq\emptyset$ then the coefficients $d_i\lambda_jB_{ij}$, for all $j\in S$, are non-zero and the rows $A_{j:}$ are linearly independent, which means that row $i$ is non-zero.

\emph{(b)} 
We can write the update in the form $\Delta W=(ZB_{:S})\,\diag(\lambda_S)\,A_{S:}$, where $B_{:S}$ is the submatrix of $B$ that keeps the columns of $B$ in $S$ and $A_{S:}$ keeps the rows of $A$ in $S$. 
Note that the matrix $\diag(\lambda_S)A_{S:}$ has linearly independent rows, so multiplying any matrix on the right by $\diag(\lambda_S)A_{S:}$ does not change the rank (see also the proof of \cref{prop:image}). 
Hence $\rank\Delta W=\rank(ZB_{:S})$. 
The rows of $ZB_{:S}$ outside $J$ are zero by definition of $J$ and those in $J$ are the rows of $B_{J,S}$ which are multiplied by the non-zero numbers $d_i$. Since, deleting zero rows and rescaling rows does not change the rank we conclude that $\rank\Delta W=\rank B_{J,S}$. 
\newline 
By definition of $J$ and $S$ -  if $J$ or $S$ is empty, $\Delta W=0$.
\newline 
If $|J|\ge2$ and $|S|\ge2$, then $B_{J,S}$ contains a $2\times2$ submatrix whose determinant is a $2\times2$ minor of $B$ and hence non-zero, so the rank is at least $2$. 
\newline 
If $|J|=1$ or $|S|=1$ and neither set is empty then $B_{J,S}$ is a single row or column without zero entries, so a vector of rank $1$.

\emph{(c)} 
If $\Delta W$ has rank one and changes at least two neurons then from (a) we conclude that $|J|\ge2$, so from (b) we obtain $|S|=1$. 
With $S=\{j\}$, the update can be rewritten as $\Delta W=\lambda_j(d\odot B_{:j})A_{j:}$.
\end{proof}

\begin{remark}
From the proposition above we conclude that for generic factors a rank-one VeRA update either changes a single neuron, that is a single row of $\Delta W$ or reads along a single frozen atom. 
Unlike \zb{}, GGCA-V3 and GGCA-V4 (\cref{prop:ext-rankone}), it cannot combine a free output vector with a free input direction. 
The conditions on $B$ hold with probability one for the random factors used here. 
For factors with independent uniform or Gaussian entries, every entry and every $2\times2$ minor is a non-zero polynomial in these entries. 
For a Haar-distributed orthonormal $B$ with $r<n$, each of them is a real-analytic function (that is not identically zero) on the connected set of $n\times r$ matrices with orthonormal columns, so it vanishes with probability zero~\cite{mityagin2020zero, mezzadri2007random}.    
\end{remark}

\section{Gradients and the first step.}\label{app:gradients_first_step}
\begin{lemma}[Moving factors across an inner product]\label{lem:trace}
For any matrices $X\in\R^{a\times b}$, $U\in\R^{a\times c}$, $Y\in\R^{c\times e}$ and $V\in\R^{e\times b}$ one has
$\ip{X}{UYV}=\ip{U\T XV\T}{Y}$, where $\ip{\cdot}{\cdot}$ is the standard Frobenius inner product.
\end{lemma}

\begin{proof}
By the definition of the inner product: $\ip{X}{UYV}=\tr(X\T UYV)$. 
\newline
From the trace cyclicity formula: $\tr(PQ)=\tr(QP)$, with $P=X\T UY$ and $Q=V$, we obtain $\tr(X\T UYV)=\tr(VX\T UY)$. 
Finally $\tr(VX\T UY)=\tr\big((U\T XV\T)\T Y\big)=\ip{U\T XV\T}{Y}$.
\end{proof}

\begin{figure}[!htbp]
\centering
\begin{tikzpicture}[font=\scriptsize,
  op/.style={draw=black!60,rounded corners=1.5pt,minimum height=0.5cm,minimum width=0.55cm,inner sep=2pt},
  fz/.style={op,fill=black!10}, tr/.style={op,fill=cZB!25,draw=cZB!80!black},
  st/.style={op,fill=cGC!35,draw=cGC!80!black}]
  \node (x) at (0,0) {$x_t$};
  \node[fz] (A) at (0.85,0) {$A$};
  \node[st] (z) at (1.85,0) {$z_t$};
  \node[tr] (M) at (2.85,0) {$M$};
  \node[fz] (B) at (3.75,0) {$B$};
  \node[tr] (d) at (4.7,0) {$d\,\odot$};
  \node (y) at (5.9,0) {$\Delta W x_t$};
  \foreach \a/\b in {x/A,A/z,z/M,M/B,B/d,d/y}{\draw[arr] (\a) -- (\b);}
  \node[above=1pt,cGC!70!black] at (z.north) {stored};
  \node (dl) at (5.9,-1.1) {$\delta_t$};
  \node[tr] (d2) at (4.7,-1.1) {$d\,\odot$};
  \node[fz] (BT) at (3.75,-1.1) {$B\T$};
  \node[op] (ot) at (2.85,-1.1) {$(\cdot)\,z_t\T$};
  \node (gM) at (1.55,-1.1) {$\nabla_ML$};
  \foreach \a/\b in {dl/d2,d2/BT,BT/ot,ot/gM}{\draw[arr,cXS!85!black] (\a) -- (\b);}
  \draw[arr,densely dashed,cGC!80!black] (z.south) to[bend right=20] (ot.north west);
  \node[anchor=north west,align=left] at (-0.1,-1.5) {$\nabla_dL=\sum_t\delta_t\odot(BMz_t)$, \quad $\partial L/\partial d_i=\ip{G_{i:}}{X_{i:}}$\\only $z_t$ ($w$ numbers per token) is stored, as in LoRA-FA;\\LoRA must store $x_t$ ($m$ numbers per token)};
\end{tikzpicture}
\caption{\Cref{prop:grad} (gradients of \zb{}). 
The figure shows the forward pass (top) and the backward pass for the core (bottom). 
Both gradients require only the window coordinates $z_t=Ax_t$ and the output gradients $\delta_t$, so activation memory is the same as for LoRA-FA. 
The gain gradient $\partial L/\partial d_i$ is the inner product of the $i$-th row of the full-weight gradient and the $i$-th row of the current update. 
Therefore, the gain $d$ moves in proportion to how well its neuron's gradient aligns with what the neuron already writes.}
\label{fig:p-grad}
\end{figure}
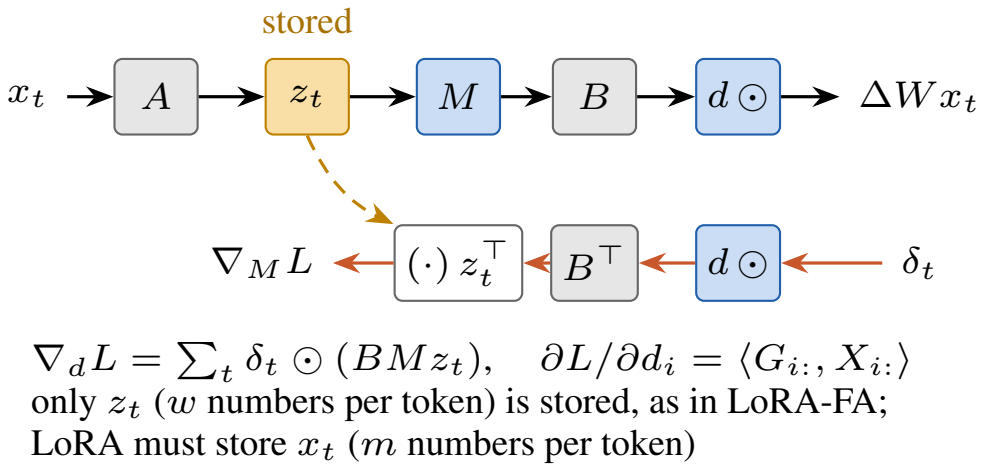

\begin{proposition}[Gradients of \zb{}]\label{prop:grad}
Let $G=\nabla_WL$ and $X=BMA$. Then
\[
\nabla_ML=B\T ZGA\T,\qquad \frac{\partial L}{\partial d_i}=\ip{G_{i:}}{X_{i:}}=\sum_j G_{ij}X_{ij}.
\]

In terms of tokens, $\nabla_ML=\sum_t\big(B\T(d\odot\delta_t)\big)z_t\T$ and $\nabla_dL=\sum_t\delta_t\odot(BMz_t)$ with $z_t=Ax_t$ and $\delta_t=\partial L/\partial y_t$.

\end{proposition}

\begin{proof}
For \zb{} adapter the adapted weight is $W=W_0+ZBMA$, and $G=\nabla_WL$ at the current $W$, so that $L(W+E)=L(W)+\ip GE+o(\norm E)$.
\newline 
Changing $M$ to $M+E$ changes the update by exactly $ZBEA$. Since $\norm{ZBEA}\le\norm{Z}_2\norm E$ the loss changes by $\ip{G}{ZBEA}+o(\norm E)$.
\newline 
Applying \Cref{lem:trace} with $U=ZB$, $Y=E$ and $V=A$ shows that $\ip{G}{ZBEA}=\ip{(ZB)\T GA\T}{E}=\ip{B\T ZGA\T}{E}$, because $Z\T=Z$. By the definition of the gradient $\nabla_ML=B\T ZGA\T$.
\newline 
For $\frac{\partial L}{\partial d_i}$ note that 
changing $d_i$ to $d_i+t$ changes $Z$ by $t\,e_ie_i\T$ and the update by $t\,e_ie_i\T BMA=t\,e_iX_{i:}$, which is a matrix whose row $i$ is $tX_{i:}$ and whose other rows are zero. 
So the loss change is $\ip{G}{te_iX_{i:}}+o(t)=t\sum_jG_{ij}X_{ij}+o(t)$, which means that $\partial L/\partial d_i=\ip{G}{e_iX_{i:}}=\ip{e_i\T G}{X_{i:}}=\ip{G_{i:}}{X_{i:}}$.
\newline 
Finally be equation~\eqref{eq:grad} we have that  $G=\sum_t\delta_tx_t\T$ with $\delta_t=\partial L/\partial y_t$. Then $\nabla_ML=B\T ZGA\T=\sum_tB\T Z\delta_t\,x_t\T A\T=\sum_t\big(B\T(d\odot\delta_t)\big)(Ax_t)\T$, because $Z\delta_t=d\odot\delta_t$. 
While for partial derivative with respect to gains 
$\frac{\partial L}{\partial d_i}=\sum_jG_{ij}X_{ij}=\sum_t\delta_{t,i}\sum_jX_{ij}x_{t,j}=\sum_t\delta_{t,i}(Xx_t)_i$ where $Xx_t=BMAx_t=BMz_t$. 
In conclusion $\nabla_dL=\sum_t\delta_t\odot(BMz_t)$.
\end{proof}

\begin{figure}[!htbp]
\centering
\begin{tikzpicture}[font=\scriptsize,x={(1cm,0cm)},y={(0.5cm,0.33cm)},z={(0cm,1cm)},
  every node/.style={inner sep=1.5pt}]
  \fill[black!13,draw=black!55,line width=0.5pt] (-0.6,-0.8,0) -- (4.4,-0.8,0) -- (4.4,1.8,0) -- (-0.6,1.8,0) -- cycle;
  \node[black!65,anchor=north west] at (-0.6,-0.8,0) {$\So$ (the subspace of FFC)};
  \coordinate (O) at (0,0,0);
  \coordinate (g) at (2.0,0.5,1.45);
  \coordinate (p) at (2.0,0.5,0);
  \draw[densely dashed,black!60] (g) -- (p);
  \draw[arr,black!70] (O) -- (g) node[above] {$-\eta G$};
  \draw[arr,cZB!85!black,line width=0.9pt] (O) -- (p);
  \node[cZB!85!black,anchor=north] at (1.25,0.05,0) {$\Delta W_1=-\eta\,\Pj_{\So}G$};
  \draw[arr,black!55,densely dashed] (p) -- (2.9,0.7,0);
  \draw[arr,black!55,densely dashed] (2.9,0.7,0) -- (3.6,0.75,0);
  \node[black!60,anchor=north,yshift=-3pt] at (3.6,0.75,0) {FFC: stays in $\So$};
  \draw[arr,cZB!85!black,line width=0.9pt] (p) -- (2.8,0.9,0.35);
  \draw[arr,cZB!85!black,line width=0.9pt] (2.8,0.9,0.35) -- (3.35,1.1,0.8);
  \draw[arr,cZB!85!black,line width=0.9pt] (3.35,1.1,0.8) -- (3.75,1.2,1.25);
  \node[cZB!85!black,anchor=west,align=left] at (3.85,1.2,1.25) {\ggca{}, steps $2,3,\dots$:\\the gains move and\\the subspace tilts};
  \fill (O) circle (1.4pt) node[left] {$W_0$};
\end{tikzpicture}
\caption{\Cref{prop:first} (the first step is an orthogonal projection). 
At the initialization $d=\one$, $M=0$, the gains receive no gradient. 
The first step is therefore $-\eta$ times the orthogonal projection of the gradient onto $\So$: exactly the FFC step (see \cref{prop:rect}(f) for rectangular cores). 
Once the core is non-zero, the gains start to move and the subspace leaves $\So$, while FFC, LoRA-FB, LoRA-XS remain in it
throughout training. 
In practice for fine-tuning, \ggca{} thus starts as a fixed-subspace method and then becomes a subspace search. 
The alternative initialization $d=0$, $M=I$ reverses the order in which the gains and core move.}
\label{fig:p-first}
\end{figure}
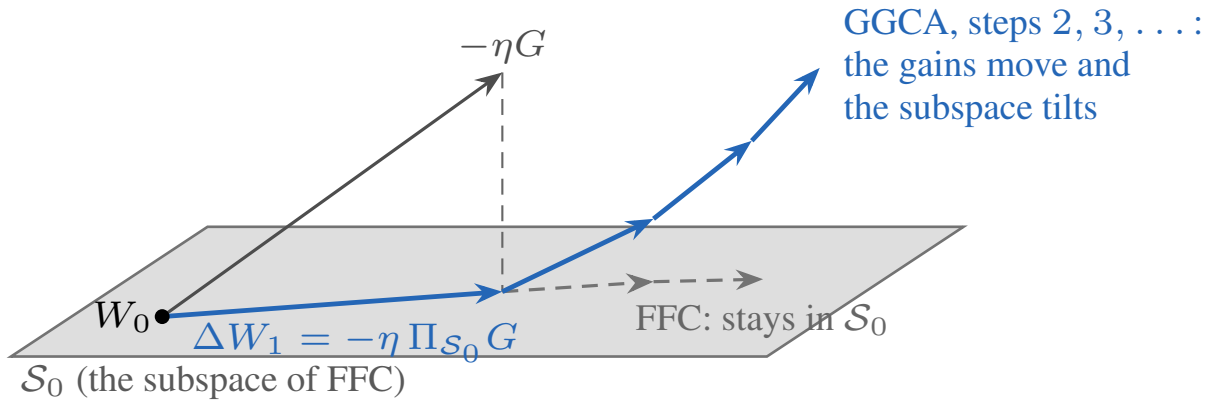

\begin{proposition}[The first step is an orthogonal projection]\label{prop:first}
At the initialization of GGCA we take $d=\one$, $M=0$. 
Then $\nabla_dL=0$ and one step of gradient descent with learning rate $\eta$ results in an update 
\[
\Delta W_1=-\eta\,BB\T GA\T A ,
\]
which is $-\eta$ times the orthogonal projection of $G$ onto $\So$.
\end{proposition}

\begin{proof}
From  \cref{prop:grad} we get that at $M=0$, $X=B\,0\,A=0$, so $\partial L/\partial d_i=\ip{G_{i:}}{X_{i:}}=0$ for every $i$. So after one step of gradient desc the gains are still $d=\one$.
\newline 
At $d=\one$ we have $Z=I$ and $\nabla_ML=B\T GA\T$ from \cref{prop:grad}, so after one step $M_1=M_0-\eta B\T GA\T= -\eta B\T GA\T$. Hence $\Delta W_1=\diag(\one)\,BM_1A=-\eta\,BB\T GA\T A$.
\newline 
To see that $\,BB\T GA\T A$ is an orthogonal projector onto $\So$ let $\mathcal P(X):=BB\T XA\T A$. It is linear and idempotent because:  $\mathcal P(\mathcal P(X))=B(B\T B)B\T XA\T(AA\T)A=\mathcal P(X)$, since $B\T B=I$ and $AA\T=I$. 
Furthermore $\mathcal P$ is self adjoint as $\ip{\mathcal P(X)}{X'}=\tr(A\T AX\T BB\T X')=\tr(X\T BB\T X'A\T A)=\ip{X}{\mathcal P(X')}$, from the cyclicity of the trace. 
Finally the image of $\mathcal P$ is $\So$ because $\mathcal P(X)=B(B\T XA\T)A\in\So$ and $\mathcal P(BMA)=BMA$. 
In conclusion: a linear map that is idempotent and self-adjoint is the orthogonal projector onto its image, thus $\Delta W_1=-\eta\,\Pj_{\So}G$.
\end{proof}

The gains $d$ are fixed at the start and move only after the core has moved beforehand from $0$. 
The alternative initialization scheme is $d=0$, $M=I$ which also results in $\Delta W=0$ but then the core is fixed at first.

\end{document}